\documentclass[10pt]{article}
\usepackage{hyperref}
\usepackage{color}
\usepackage[usenames,dvipsnames]{xcolor}

\hypersetup{
    colorlinks,
    linkcolor={RoyalBlue!55!black},
    citecolor={RoyalBlue!55!black},
    urlcolor={RoyalBlue!55!black}
}

\usepackage{bm}

\usepackage{enumitem}
\usepackage{graphicx}
\usepackage{tikz}
\DeclareRobustCommand{\actionlegendarrow}[1]{%
    \tikz[baseline=-.5ex, >=stealth]{\draw[#1] (0,0) -- (.4,0);}}
\DeclareRobustCommand{\actionlegendbox}[1]{%
    \tikz[baseline=-.5ex]{\node[#1, inner sep=0pt,
        minimum width=1.2em, minimum height=.8em, rounded corners=1.5pt] {};}}
\usepackage{varwidth}%
\usepackage{mathrsfs}
\usepackage{mathtools}
\usepackage[font=small,labelfont=bf]{caption}
\usepackage{subcaption}
\usepackage{placeins}
\usepackage{wrapfig}
\usepackage{overpic}
\usepackage{multirow}
\usepackage{booktabs,tabularx,longtable}
\usepackage{euscript}

\usepackage[numbers,square,sort&compress]{natbib}

\usepackage{tcolorbox}
\usepackage[normalem]{ulem}
\usepackage{xfrac}
\usepackage[margin=1in]{geometry}
\usepackage{authblk}
\usepackage{amsmath,amsthm,amssymb,colonequals,etoolbox}
\usepackage{thm-restate}
\usepackage{thmtools}
\usepackage{url}
\usepackage{cleveref}
\usepackage{algorithm}
\usepackage{algpseudocode}
\usepackage{MnSymbol}
\usepackage[framemethod=tikz]{mdframed}
\usepackage{cancel}

\newtcolorbox{contributionbox}{
    colback=gray!7,
    colframe=black!65,
    boxrule=0.5pt,
    sharp corners,
    boxsep=0pt,
    left=6pt, right=6pt, top=3pt, bottom=3pt,
    before upper={%
        \setlength{\abovedisplayskip}{0pt}%
        \setlength{\abovedisplayshortskip}{0pt}%
    }
}

\newtcolorbox{goalbox}{
    colback=RoyalBlue!5,
    colframe=RoyalBlue!55!black,
    boxrule=0.5pt,
    sharp corners,
    boxsep=0pt,
    left=8pt, right=8pt, top=6pt, bottom=6pt
}

\allowdisplaybreaks

\algrenewcommand\algorithmicrequire{\textbf{Input:}}
\algrenewcommand\algorithmicensure{\textbf{Output:}}

\renewcommand{\geq}{\geqslant}

\renewcommand{\leq}{\leqslant}

\renewcommand{\succeq}{\succcurlyeq}

\newtheorem{thm}{Theorem}[section]

\newtheorem{mydef}[thm]{Definition}
\newtheorem{myprop}[thm]{Proposition}
\newtheorem{mylemma}[thm]{Lemma}
\newtheorem{mycorollary}[thm]{Corollary}
\newtheorem{myfact}[thm]{Fact}

\newtheorem{assmp}[thm]{Assumption}

\newtheorem{rmk}[thm]{Remark}

\theoremstyle{definition}
\newtheorem{ex}[thm]{Example}

\mdfdefinestyle{theoremstyle}{%
linecolor=black,linewidth=0.5pt,%
frametitlerule=true,%
backgroundcolor=Peach!10,%
innertopmargin=0em,%
innerbottommargin=0.4em,%
nobreak=false,%
splittopskip=12pt,%
firstextra={\draw[black!45,line width=0.4pt,dash pattern=on 3pt off 2pt]
  (O) -- (P|-O);},%
middleextra={\draw[black!45,line width=0.4pt,dash pattern=on 3pt off 2pt]
  (O|-P) -- (P) (O) -- (P|-O);},%
secondextra={\draw[black!45,line width=0.4pt,dash pattern=on 3pt off 2pt]
  (O|-P) -- (P);},%
}
\newenvironment{myex}
  {\begin{mdframed}[style=theoremstyle]\begin{ex}}
  {\end{ex}\end{mdframed}}

\DeclareMathOperator*{\sgn}{sgn}

\DeclareMathOperator*{\rank}{rank}

\DeclareMathOperator*{\diag}{diag}
\DeclareMathOperator*{\Tr}{\mathrm{tr}}

\newcommand{\calV}{\mathcal{V}}

\newcommand{\calA}{\mathcal{A}}

\newcommand{\R}{\ensuremath{\mathbb{R}}}

\newcommand{\N}{\ensuremath{\mathbb{N}}}

\newcommand{\Unif}{\mathrm{Unif}}

\newcommand{\norm}[1]{\lVert #1 \rVert}

\newcommand{\ip}[2]{\ensuremath{\langle #1, #2 \rangle}}

\newcommand{\Var}{\mathrm{Var}}
\newcommand{\E}{\mathbb{E}}
\newcommand{\abs}[1]{\ensuremath{| #1 |}}

\newcommand{\floor}[1]{\lfloor #1 \rfloor}
\newcommand{\ceil}[1]{\lceil #1 \rceil}

\newcommand{\ind}{\mathbf{1}}

\renewcommand{\Pr}{\mathbb{P}}
\newcommand{\T}{\mathsf{T}}

\newcommand{\calB}{\mathcal{B}}
\newcommand{\calC}{\mathcal{C}}
\newcommand{\euC}{\EuScript{C}}
\newcommand{\euO}{\EuScript{O}}
\newcommand{\euT}{\EuScript{T}}

\newcommand{\calF}{\mathcal{F}}

\newcommand{\calW}{\mathcal{W}}

\newcommand{\Cov}{\mathrm{Cov}}

\newcommand{\bmattwo}[4]{\begin{bmatrix} #1 & #2 \\ #3 & #4 \end{bmatrix}}

\newcommand{\cvectwo}[2]{\begin{bmatrix} #1 \\ #2 \end{bmatrix}}

\newcommand{\mkmat}[1]{\begin{bmatrix} #1 \end{bmatrix}}

\numberwithin{equation}{section}

\newcommand{\calY}{\mathcal{Y}}

\newcommand{\sfP}{\mathsf{P}}

\newcommand{\sfX}{\mathsf{X}}
\newcommand{\sfY}{\mathsf{Y}}
\newcommand{\sfZ}{\mathsf{Z}}
\DeclarePairedDelimiterX{\infdivx}[2]{(}{)}{%
  #1\;\delimsize\|\;#2%
}
\newcommand{\KL}{\mathrm{KL}\infdivx}

\newcommand{\opnorm}[1]{\norm{#1}_{\mathrm{op}}}

\newcommand{\tvnorm}[1]{\norm{#1}_{\mathrm{TV}}}

\newcommand{\e}{\varepsilon}

\newcommand{\rmd}{\mathrm{d}}

\newcommand{\sfR}{\mathsf{R}}
\newcommand{\sfF}{\mathsf{F}}
\newcommand{\sfA}{\mathsf{A}}
\newcommand{\sfS}{\mathsf{S}}
\newcommand{\sfO}{\mathsf{O}}
\newcommand{\sfN}{\mathsf{N}}
\newcommand{\sfG}{\mathsf{G}}

\newcommand{\wh}{\widehat}

\newcommand{\calS}{\mathcal{S}}
\newcommand{\calZ}{\mathcal{Z}}

\newcommand{\Law}{\mathrm{Law}}

\ExplSyntaxOn
\NewDocumentCommand{\breakableset}{m}
  {\ensuremath{\{\clist_use:nn {#1} {,\allowbreak}\}}}
\ExplSyntaxOff

\allowdisplaybreaks

\title{Short-Context Prediction in Continuous-State Dynamical Systems}
\author{Sungje Park}
\author{Stephen Tu}
\affil{Ming Hsieh Department of Electrical and Computer Engineering,\\
University of Southern California}
\date{December 14, 2026}
\begin{document}
\maketitle

\begin{abstract}
Motivated by computational trade-offs in modern sequence model architectures, we study the cost of restricting prediction context to the most recent $k$ observations, measured by the average KL divergence from the full-history predictor over a fixed evaluation horizon. 
For hidden Markov models with non-linear continuous-state dynamics, we establish capacity-based bounds scaling as $H/k$ for $H$-step prediction. Our main assumptions are sub-linear capacity growth over time and some degree of non-degeneracy in the process noise; crucially neither condition requires mixing, ergodicity, or stability of the underlying dynamics.
For control systems, we derive analogous action-prediction bounds when the context also includes past actions, and construct examples in which omitting past actions incurs constant risk.
Finally, for time-varying linear Gaussian systems that are uniformly observable and controllable, we prove that prediction risk decays exponentially with context length $k$, even under unstable dynamics.
Experiments demonstrate the sharpness of inverse context length scaling, while also illustrating exponential decay of prediction risk in several non-linear systems.
They also show that action conditioning improves action prediction, though these gains translate to improved closed-loop control only in some settings tested.
Together, these findings motivate future study extending our time-varying linear systems results based on uniform observability and controllability to non-linear systems, and developing a deeper understanding of the closed-loop benefits of action conditioning.

\end{abstract}

\section{Introduction}
\label{sec:introduction}

Many sequential prediction problems conceptually rely on a predictor that conditions on the entire history of observed information. In practice, however, computational constraints often make it desirable to restrict the predictor to a short window of recent observations, or to a compressed version
of the history,
potentially at the cost of predictive accuracy.
Indeed, modern transformer architectures~\citep{vaswani2017attention} provide a concrete and practically relevant illustration of this computation--accuracy trade-off: the computational cost of standard self-attention scales quadratically with context length,
which places practical limits on the amount of context that can be processed,
especially if real-time latency constraints are present.
This tension motivates a fundamental and timely approximation-theoretic question:
\begin{center}
\emph{Q: How much predictive power is lost by discarding the distant past?}
\end{center}

In this work, towards developing a theoretical foundation for this question,
we conduct an in-depth study on the simplest summarization strategy---\emph{last-$k$ truncation}---where only the last $k$
observations are utilized to make predictions regarding future observations.
Despite its simplicity, last-$k$ truncation is widely used in practice,
including in 
latent dynamics and world models~\cite{ha2018worldmodels,hafner2019learning,zhou2025dinowm,assran2025vjepa2},
vision-language-action (VLA) policies~\cite{zitkovich2023rt2,kim2025openvla,black2025pi0},
deep reinforcement learning (RL) in partially observed settings~\cite{mnih2015human,hessel2018rainbow,yarats2021image},
time-series forecasting~\cite{nie2023time,ansari2025chronos2},
and modern auto-regressive language models~\cite{brown2020language,dubey2024llama,deepseekai2024deepseekv3}.
Our main questions of interest are both in revealing the underlying 
structure of the data generating process under which last-$k$ truncation
is provably competitive with the full-history predictor,
and understanding where some of its limitations lie.

\begin{figure}[t]
\centering
\begin{tikzpicture}[
    x=1cm, y=1cm, >=stealth,
    font=\small,
    context/.style={draw=RoyalBlue!60!black, fill=RoyalBlue!9,
        rounded corners=2pt, minimum height=8mm, inner sep=3pt},
    past/.style={draw=black!35, fill=black!6,
        rounded corners=2pt, minimum height=8mm, inner sep=3pt},
    prediction/.style={draw=orange!75!black, fill=orange!10,
        rounded corners=2pt, minimum height=8mm, inner sep=3pt},
    axis/.style={->, black!65, line width=0.5pt}
]
    \path[use as bounding box] (0,-4.5) rectangle (16.4,5.05);
    \node[anchor=west, font=\small\bfseries] at (0,4.8)
        {(a) Discarding the distant past};
    \node[anchor=west, font=\small\bfseries] at (8.65,4.8)
        {(b) Low prediction risk without stability};
    \draw[black!15] (8.25,0.25) -- (8.25,5.0);

    \node[anchor=west, font=\scriptsize] at (0.05,4.15) {Full history predictor};
    \node[font=\scriptsize, text=orange!75!black] at (6.8,4.15)
        {Predict $O_{t+1:t+H}$};
    \node[past, minimum width=2.1cm] at (1.1,3.55) {$O_{0:t-k}$};
    \node[context, minimum width=2.35cm] at (3.5,3.55) {$O_{t-k+1:t}$};
    \draw[->, thick, black!65] (4.8,3.55) -- (5.4,3.55);
    \node[prediction, minimum width=2.65cm] at (6.8,3.55) {$\sfP(\cdot \mid O_{0:t})$};

    \node[anchor=west, font=\scriptsize] at (0.05,2.55) {Last-$k$ predictor};
    \node[past, dashed, fill=white, text=black!45, minimum width=2.1cm]
        at (1.1,1.95) {discarded};
    \node[context, minimum width=2.35cm] at (3.5,1.95) {$O_{t-k+1:t}$};
    \draw[->, thick, black!65] (4.8,1.95) -- (5.4,1.95);
    \node[prediction, minimum width=2.65cm] at (6.8,1.95) {$\sfP(\cdot \mid O_{t-k+1:t})$};
    \draw[<->, orange!75!black] (6.8,3.07) -- (6.8,2.43)
        node[midway, right, font=\scriptsize] {KL};
    \draw[RoyalBlue!60!black] (2.325,1.35) -- (2.325,1.22)
        -- (4.675,1.22) -- (4.675,1.35);
    \node[font=\scriptsize, text=RoyalBlue!60!black] at (3.5,0.95)
        {$k$ observations retained};
    \node[font=\small] at (4.0,0.3)
        {Average prediction loss: $R_{T,k}$};

    \node[font=\small] at (12.5,4.15)
        {$S_{t+1}=S_t+\tanh(S_t)+W_t,\quad O_t=S_t+V_t$};
    \node[font=\scriptsize] at (10.45,3.48) {State variance};
    \node[font=\scriptsize] at (14.45,3.48) {Prediction-risk bound};
    \begin{scope}[shift={(8.95,1.2)}]
        \draw[axis] (0,0) -- (3.05,0) node[right, font=\scriptsize] {$t$};
        \draw[axis] (0,0) -- (0,2.05);
        \draw[orange!80!black, line width=1.1pt, domain=0:2.85, samples=60]
            plot (\x,{0.22*\x^2});
        \node[anchor=west, font=\scriptsize, text=orange!80!black]
            at (0.1,1.75) {$\Var(S_t)\asymp t^2$};
    \end{scope}
    \begin{scope}[shift={(12.95,1.2)}]
        \draw[axis] (0,0) -- (3.05,0) node[right, font=\scriptsize] {$k$};
        \draw[axis] (0,0) -- (0,2.05);
        \draw[RoyalBlue!75!black, line width=1.1pt, domain=0.35:2.85, samples=60]
            plot (\x,{0.62/\x});
        \node[anchor=west, font=\scriptsize, text=RoyalBlue!75!black]
            at (0.6,1.75) {$R_{T,k}\lesssim\frac{H\log{T}}{k}$};
    \end{scope}
    \node[font=\scriptsize, text=black!65] at (10.45,0.75) {$\Var(S_t)\to\infty$};
    \node[font=\scriptsize, text=black!65] at (14.45,0.75)
        {Fixed $H,T$};
    \node[font=\small] at (12.5,0.3)
        {Growing state uncertainty, vanishing truncation loss};

    \draw[black!15] (0,-0.15) -- (16.4,-0.15);
    \node[anchor=west, font=\small\bfseries] at (0,-0.55)
        {(c) Conditioning action prediction with previous actions};
    \draw[rounded corners=2pt, draw=black!30, fill=black!2]
        (0.15,-1.175) rectangle (5.9,-2.125);
    \draw[rounded corners=2pt, draw=black!30, fill=black!2]
        (0.15,-2.775) rectangle (5.9,-3.725);
    \begin{scope}[
        obs token/.style={circle, draw=RoyalBlue!60!black, fill=RoyalBlue!9,
            minimum size=8.5mm, inner sep=1pt, font=\scriptsize},
        action token/.style={circle, draw=ForestGreen!70!black, fill=ForestGreen!8,
            minimum size=8.5mm, inner sep=1pt, font=\scriptsize}
    ]
        \node[anchor=west, font=\scriptsize, text=black] at (0.05,-1.0)
            {Observations only};
        \draw[black!20] (0.7,-1.65) -- (5.9,-1.65);
        \node[fill=black!2, inner xsep=4pt, inner ysep=2pt] at (0.7,-1.65) {$\vphantom{+}\cdots$};
        \node[obs token] at (2.85,-1.65) {$O_{t-1}$};
        \node[obs token] at (5.25,-1.65) {$O_t$};

        \node[anchor=west, font=\scriptsize, text=black] at (0.05,-2.6)
            {Observations + \textcolor{black}{{previous actions}}};
        \draw[black!20] (0.7,-3.25) -- (5.9,-3.25);
        \node[fill=black!2, inner xsep=4pt, inner ysep=2pt] at (0.7,-3.25) {$\vphantom{+}\cdots$};
        \node[action token] at (1.65,-3.25) {$A_{t-2}$};
        \node[obs token] at (2.85,-3.25) {$O_{t-1}$};
        \node[action token] at (4.05,-3.25) {$A_{t-1}$};
        \node[obs token] at (5.25,-3.25) {$O_t$};
    \end{scope}
    \draw[black!55] (0.15,-3.88) -- (0.15,-4.0)
        -- (5.9,-4.0) -- (5.9,-3.88);
    \node[font=\scriptsize, text=black!65] at (3.025,-4.27)
        {$k$ contexts retained};
    \draw[->, thick, black!55] (5.95,-1.65) -- (6.65,-1.65);
    \draw[->, thick, orange!75!black] (5.95,-3.25) -- (6.65,-3.25);
    \node[prediction, draw=black!55, fill=black!5,
        minimum width=2.8cm, font=\scriptsize] at (8.1,-1.65)
        {$\sfP(\cdot\mid O_{t-k+1:t})$};
    \node[prediction, draw=orange!75!black, fill=orange!10,
        minimum width=2.8cm, font=\scriptsize] at (8.1,-3.25)
        {$\sfP(\cdot\mid O^{\mathrm{ctrl}}_{t-k+1:t})$};
    \node[font=\scriptsize, text=black!65] at (8.1,-1.05)
        {Predict $A_{t:t+H-1}$};

    \node[font=\scriptsize] at (13.0,-1.0) {Prediction risk};
    \begin{scope}[shift={(10.1,-2.95)}]
        \draw[axis] (0,0) -- (5.85,0) node[right, font=\scriptsize] {$k$};
        \draw[axis] (0,0) -- (0,1.8);
        \draw[black!55, dashed, line width=0.9pt] (0.3,1.25) -- (5.6,1.25);
        \node[font=\scriptsize, text=black!65] at (3.0,1.57)
            {$R_{T,k}(\bm A_H;\bm O)\gtrsim 1$};
        \draw[orange!75!black, line width=1.1pt, domain=0.55:5.6, samples=60]
            plot (\x,{0.55/\x});
        \node[font=\scriptsize, text=orange!75!black] at (3.25,0.65)
            {$R_{T,k}(\bm A_H;\bm O^{\mathrm{ctrl}})\asymp H/k$};
    \end{scope}
    \node[font=\scriptsize, text=black!65] at (13.0,-3.4)
        {Fixed $H,T$};
    \node[anchor=north, align=center, text width=5.8cm,
        font=\small, text=black] at (13.0,-3.85)
        {Worst-case separation};
\end{tikzpicture}
\caption{\textbf{Short-context prediction.}
(a) The full history and last-$k$ predictors use the same recent observations
to predict the next $H$ observations, but only the former retains the distant past.
Their predictive distributions, $\sfP(\cdot \mid O_{0:t})$ and $\sfP(\cdot \mid O_{t-k+1:t})$, are compared using
KL divergence, averaged over histories and prediction times.
(b) Low prediction risk does not require stable dynamics.
For the stated hidden Markov model (HMM), take $S_0=0$ and independent Gaussian
noise sequences $W_t,V_t$. Here, 
the state variance grows quadratically,
i.e., $\Var(S_t)\asymp t^2$.
Our \Cref{thm:HMM_continuous} specialized 
to this HMM instance states that the prediction risk
$R_{T,k}\lesssim H\log(T)/k$, decreasing inversely with context length $k$ for fixed $H,T$.
Furthermore, when the underlying HMM is an
observable and controllable linear dynamical system (LDS),
\Cref{thm:LDS_avg_risk} shows that
$R_{T,k}$ can be upgraded to an \emph{exponential} rate of convergence, even when the underlying LDS
is unstable.
(c) For action prediction, 
we consider the case when the conditioning context
includes both the last-$k$
observations and the last-$k$ actions.
Here \Cref{thm:action_prediction_diffeo}
provides $H/k$ action prediction risk rates
under broad settings.
Furthermore, we also construct a lower bound
(\Cref{thm:action_prediction_lower_bound}) which
yields $\Omega(1)$ action prediction risk
when the previous actions are \emph{omitted}
from the conditioning, thus establishing a formal
separation.
}
\label{fig:intro_context_prediction}
\end{figure}
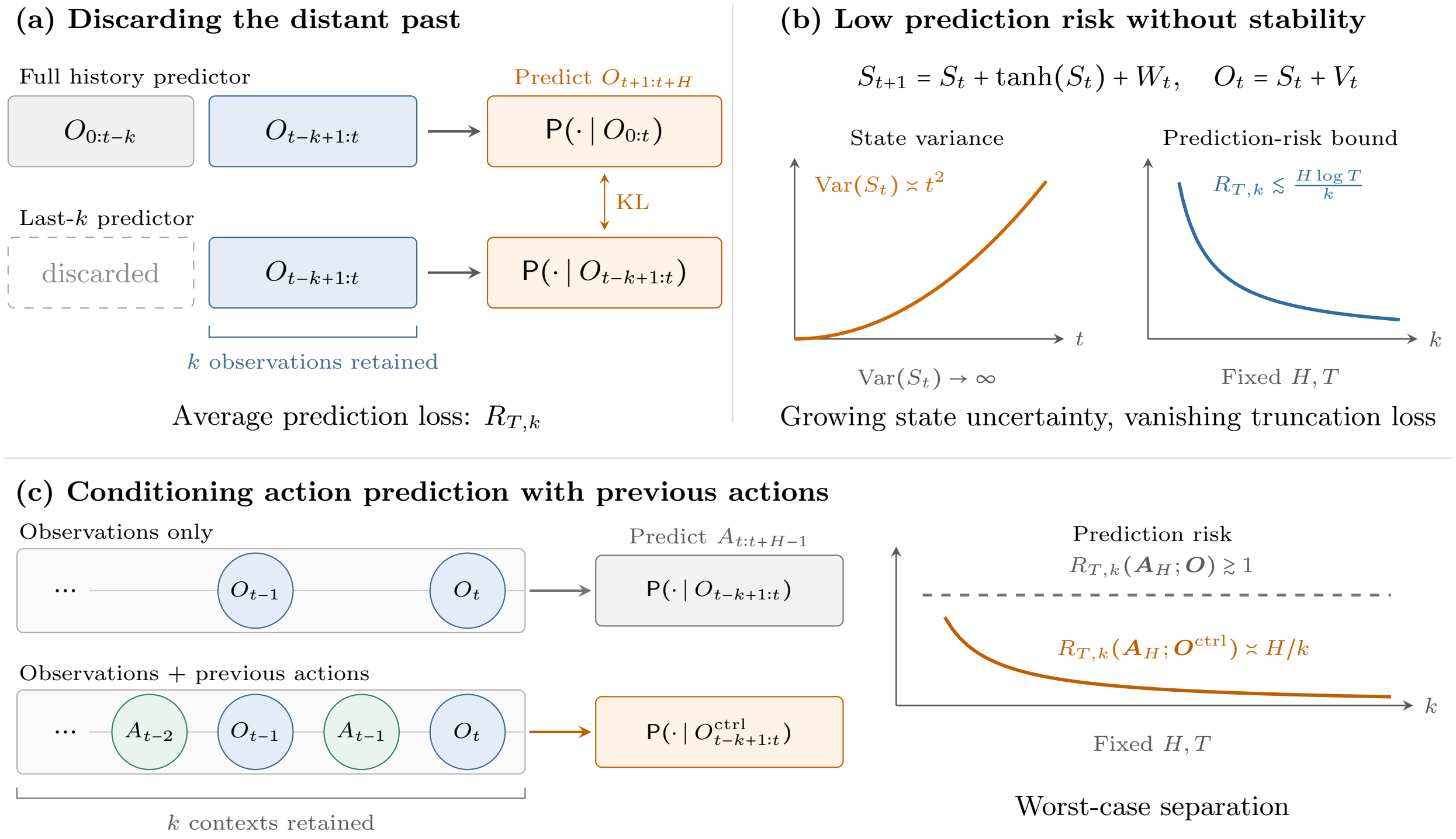

Our work draws inspiration from and builds on prior work from \citet{sharan2018prediction},
who initiate a study of last-$k$ truncation under a notion of average 
KL divergence prediction risk.
Specifically, given an observation process $\bm{O} = \{O_t\}_{t \in \N}$,
define the
\emph{average prediction risk} with context length $k \in \N_+$ 
over an evaluation horizon $T \in \N_+$ as the following metric:\footnote{
\citet{sharan2018prediction} actually consider a \emph{two-sided}
observation process $\bm{O} = \{ \dots, O_{-1}, O_0, O_{1}, \dots \}$,
and consider the limit as the evaluation horizon $T \to \infty$;
we present \eqref{eq:avg_risk_intro} instead
as it reflects the setup studied in this work.
Furthermore, their work additionally considers the sample complexity of how many samples from $\bm{O}$ are necessary
to learn an approximate posterior
$\wh{\sfP}(O_{t+1} \mid O_{t-k+1:t})$ with low average risk,
whereas our work is focused on approximation properties of the
true last-$k$ posterior.
}
\begin{align}
    R_{T,k} := \frac{1}{T} \sum_{t=k}^{T+k-1} \E_{O_{0:t}} \left[ \KL{\sfP( O_{t+1} \mid O_{0:t} )}{ \sfP(O_{t+1} \mid O_{t-k+1:t}) } \right], \label{eq:avg_risk_intro}
\end{align}
where 
$\sfP( O_{t+1} \mid O_{0:t} )$ corresponds to the 
optimal predictor (i.e., the true posterior) 
using the entire history, whereas 
$\sfP( O_{t+1} \mid O_{t-k+1:t} )$ 
is the optimal predictor using only the last $k$ observations.
\citet{sharan2018prediction} use a mutual information bottleneck
argument to show that if $\bm{O}$ is generated by a 
hidden Markov model (HMM) with Markov states $S_t \in \sfS$, then $R_{T,k} \lesssim k^{-1} \max_{t < T+k} I(S_t ; S_{t+1})$ holds, where $I(S_t; S_{t+1})$ denotes the mutual
information between $S_t$ and the next state $S_{t+1}$.
When $\sfS$ is finite,
this immediately yields the bound $R_{T,k} \lesssim k^{-1} \log{\abs{\sfS}}$, which notably holds regardless of the
specifics of the underlying Markov chain dynamics (e.g., it does not depend on the mixing-time of $S_t$), and also
irrespective of the observation emission distribution $\sfP( O_t \mid S_t)$.
However, beyond discrete state-space HMMs,
much remains open regarding the core behavior of the prediction risk.

In particular,
when the observations $\bm{O}$ are generated by an HMM involving
continuous state-space Markov dynamics, such as sensor readings and
proprioceptive state 
corresponding to dynamical processes in robotics, autonomous,
and cyber-physical systems, the stated bound $R_{T,k} \lesssim k^{-1} \log{\abs{\sfS}}$ becomes vacuous.
This naturally gives rise to the question: what structural conditions on continuous state-space HMMs then ensure that the
average prediction risk remains well-controlled?
Are such conditions necessarily tied to 
classic notions in the literature to
quantify memory and long-range dependencies in a stochastic process,
such as mixing-times and geometric ergodicity~\citep{bradley2005basic,doukhan1994mixing,meyn2009markov}?
Furthermore in many practical settings, 
the target of interest is not merely the next observation $O_{t+1}$, but some other semantically meaningful quantity.
A prominent example of this is 
for feedback control policies, such as in VLA models,
where the main prediction target is the next robot action $A_t$, or the next
$H$ robot actions $A_{t:t+H-1}$.
{How can the bounds on $R_{T,k}$ be generalized to prediction risk 
defined with respect to action prediction?}
Finally, while the $O(1/k)$ rate for $R_{T,k}$ is known to be generally not improvable~\cite{sharan2018prediction},
it is clear that for non worst-case instances
the bound for $R_{T,k}$ can be substantially improved, e.g., the trivial
case when all observations $O_t$ are independent across time.
{Are there \emph{non-trivial} stochastic processes
$\bm{O}$ for which faster (e.g., exponential) rates for $R_{T,k}$ are possible?
Again, are these instances necessarily tied to the standard notions of long-range dependencies in stochastic processes?}

\subsection{Contributions}
In this work, we directly address 
these broad questions regarding last-$k$ context truncation through the following
contributions (cf.~\Cref{fig:intro_context_prediction}):

\textbf{{\large$\diamond$} C1: Capacity bounds for continuous state-space HMMs.}
For continuous state-space HMMs with 
Markov dynamics $S_{t+1} = f_t(S_t, W_t)$
and an \emph{arbitrary} emission distribution $\sfP(O_t \mid S_t)$,
we build on classic results in information theory regarding the capacity of additive non-Gaussian noise channels~\cite{ihara1978capacity,polyanskiy2025information}
to control the prediction risk (cf.~\Cref{thm:HMM_continuous}) when
$W_t$ is absolutely continuous and has a non-degenerate covariance, and
where $w \mapsto f_t(s, w)$ is a $C^1$-diffeomorphism
for a.e.\ $s$.
Specializing \Cref{thm:HMM_continuous} to Markov chains with state-independent additive noise (i.e., $f_t(s, w) = h_t(s) + w$ for some $h_t$), we show that:
\begin{contributionbox}
\begin{align}
    R_{T,k}(\bm{O}_H; \bm{O}) \lesssim \frac{H}{k} \cdot \max_{t < T+k} \calC(S_t; W_{t-1}), \quad \calC(S; W) := \frac{1}{2}\log\det( \Cov(S)\Cov(W)^{-1} ) + \Delta_g(W). \label{eq:contribution_one}
\end{align}
\end{contributionbox}
Above, 
$R_{T,k}(\bm{O}_H; \bm{O})$ indicates
that the next $H \in \N_+$ observations $O_{t+1:t+H}$
are being predicted (thus generalizing the risk $R_{T,k}$ from \eqref{eq:avg_risk_intro} to $H$-step prediction),
and
$\Delta_g(W_t)$ denotes the \emph{negentropy} of $W_t$, a standard measure of non-Gaussianity.
Importantly, \eqref{eq:contribution_one} 
shows that $R_{T,k} = o(1)$ with $k = o(T)$
can be achieved for Markov chains $S_t$ where the capacity grows \emph{sub-linearly} in $t$, which includes many non-ergodic, non-mixing chains.
We furthermore generalize
our results (cf.~\Cref{thm:HMM_integrator_chain_diffeo})
to discrete-time integrator chains in Brunovsky normal form with $S_t = (Q_t^1, \dots, Q_t^\ell)$:
\begin{align*}
    Q_{t+1}^{i} &= Q_t^{i} + M_t^i Q_t^{i+1}, \quad i \in \{1, \dots, \ell - 1\}, \\
    Q_{t+1}^{\ell} &= f_t(S_t, W_t),
\end{align*}
where both $W_t, f_t$ have the same 
assumptions as the previous setting,
and 
where the observation $O_t$ satisfies
$\sfP( O_t \mid S_t ) = \sfP( O_t \mid Q_t^1 )$ with 
$\sfP( O_t \mid Q_t^1 )$ arbitrary.
This setup captures e.g.,\ physical systems where $S_t$ contains both position and velocity,
and where the observations $O_t$ only depend on position, and matches
$S_{t+1} = f_t(S_t, W_t)$ when $\ell=1$, while allowing
when $\ell \geq 2$ the noise that transitions $S_t$ to $S_{t+1}$ to be \emph{structurally degenerate}.
Specializing \Cref{thm:HMM_integrator_chain_diffeo} to
when $M_t^i = M$ for $M$ invertible
and when $f_t$ has state-independent additive noise, we show 
the following generalization of \eqref{eq:contribution_one}:
\begin{contributionbox}
\begin{align}
    R_{T,k}(\bm{O}_H; \bm{O}) \lesssim \frac{H}{k} \cdot
    \max_{t < T+k} \sum_{i=1}^{\ell} \calC(Q_t^i; M^{\ell-i} W_{t-\ell+i-1}). \label{eq:contribution_one_one}
\end{align}
\end{contributionbox}
Furthermore, we illustrate (cf.~\Cref{thm:lower_bound_worst_case}) that for continuous state-space HMMs,
some structural assumptions on the Markov transition kernel are indeed necessary
for non-trivial bounds on $R_{T,k}$, even if the underlying Markov chain is geometrically ergodic with an $O(1)$ mixing-time.

\textbf{{\large$\diamond$} C2: Auto-regressive action prediction.}
We extend our analysis (cf.~\Cref{thm:action_prediction_diffeo}) to a controlled HMM with Markov dynamics $S_t = (Q_t^1, \dots, Q_t^\ell)$
in Brunovsky normal form:
$Q_{t+1}^i = Q_t^i + M_t^i Q_t^{i+1}$ for $i < \ell$
and $Q_{t+1}^\ell = f_t(S_t, A_t, W_t)$,
where the action $A_t \in \sfA$ is generated by a feedback policy acting on the Markov state: $A_t \sim \sfP(A_t \mid S_t)$,
and where again the emission distribution $\sfP(O_t \mid S_t) = \sfP(O_t \mid Q_t^1)$ as before.
Our bounds cover two classes of action distributions.
The first is when $\sfA$ is finite,
e.g., for VLAs which quantize robot actions into discrete action tokens~\citep{zitkovich2023rt2,kim2025openvla}.
The second case is when $\sfA$ is Euclidean and 
$A_t = \pi_t(S_t, \eta_t)$ where $\eta_t$ is 
absolutely continuous and non-degenerate,
and where $\eta \mapsto \pi_t(s, \eta)$ is a 
$C^1$-diffeomorphism for a.e.\ $s$,
which models commonly used policy classes such as normalizing flows and flow-matching policies~\cite{ghugare2025normalizing,black2025pi0}.
For prediction problems where the goal is to
predict the next $H$
actions (i.e., 
action chunking~\cite{zhao2023learning})
from context variables 
$O^{\mathrm{ctrl}}_t := (A_{t-1}, O_t)$
that \emph{include the previous action}---as is done in recent VLAs~\cite{wang2026roboomni,liu2026oa,han2026geometric} and earlier works in
imitation and reinforcement learning~\cite{le2016smooth,kara2022near,kara2025continuous}---we show, specializing 
both $f_t$ and $\pi_t$ to have additive state-independent noise in
\Cref{thm:action_prediction_diffeo}, the following bound:
\begin{contributionbox}
\begin{align}
    R_{T,k}(\bm{A}_H; \bm{O}^{\mathrm{ctrl}}) \lesssim \frac{H}{k} \cdot \begin{cases} 
        \max\limits_{t < T+k} \calC(S_t; W_{t-1}) & \text{if $\ell=1$}, \\
        \max\limits_{t < T+k} \left\{ \sum_{i=1}^{\ell} \calC(Q_t^i; M^{\ell-i} W_{t-\ell+i-1}) + (\ell-1)\log{\abs{\sfA}} \right\} & \text{if $\sfA$ is finite}, \\
        \max\limits_{t < T+k} \left\{ \sum_{i=1}^{\ell} \calC(Q_t^i; M^{\ell-i} W_{t-\ell+i-1}) + \sum_{i=1}^{\ell-1}\calC(A_{t-i}; \eta_{t-i}) \right\} &\text{if $A_t = \pi_t(S_t) + \eta_t$}.
    \end{cases}
    \label{eq:contribution_two}
\end{align}
\end{contributionbox}
Here, $R_{T,k}(\bm{A}_H; \bm{O}^{\mathrm{ctrl}})$
indicates that the next $H$ actions $A_{t:t+H-1}$ are being predicted from
contexts consisting of $O_t^{\mathrm{ctrl}}$.
Furthermore, we establish a lower bound (cf.~\Cref{thm:action_prediction_lower_bound})
showing instances where the bound in
\eqref{eq:contribution_two} applies,
but the action prediction risk
using only context variables $O_t$ (i.e., omitting previous actions)
satisfies $R_{T,k}( \bm{A}_H; \bm{O}) \gtrsim 1$.
While the risk in \eqref{eq:contribution_two}
measures the risk under a \emph{teacher-forcing} behavior cloning loss, our experiments
in \Cref{sec:experiments:action} show that improved open-loop
predictions can, though do not always, translate into better
downstream control performance, particularly at shorter context lengths.
Together, these results provide
theoretical motivation for designing policies which include
previous actions in the prediction context.

\textbf{{\large$\diamond$} C3: Fast rates for linear dynamical systems.}
Finally, towards a better understanding of when faster rates for $R_{T,k}$
are possible, we show that (cf.~\Cref{thm:LDS_avg_risk}) time-varying linear dynamical systems (LDS)
with Gaussian process and observation noise
satisfying uniform observability and controllability conditions across time
enjoy geometric rates:
\begin{contributionbox}
\begin{align}
    R_{T,k}(\bm{O}_H; \bm{O}) \lesssim \rho^{\floor{k/m} - 1} \cdot \min\{n, Hp\} \log\left( \frac{1}{1-\rho}\right). \label{eq:contribution_three}
\end{align}
\end{contributionbox}
Above, $0 \leq \rho < 1$ is related to the contraction rate of the discrete-time Riccati operator (the exact dependence on the
LDS is made explicit in our result),
$n$ denotes the hidden state dimension, $p$ the observation dimension, and
$m$ is the maximum of the uniform observability and controllability indices. Taking $k$ to satisfy:
\begin{align*}
    k \gtrsim  \frac{m}{1-\rho} \cdot [\log(\min\{n,Hp\}/\e) + \log\log(1/(1-\rho)) ]
\end{align*}
suffices to ensure $R_{T,k} \leq \e$.
Remarkably, compared with the general capacity bound \eqref{eq:contribution_one} based on 
$\calC(S_t; W_{t-1})$, \eqref{eq:contribution_three} allows for 
the covariance of $S_t$ to grow \emph{exponentially} in $t$, 
covering the case of unstable LDS,
without requiring $k$ to have any dependence on the 
evaluation horizon $T$.
Another salient feature is that 
the hidden state dimension $n$ enters logarithmically in $k$, with
$m$ becoming the dominant factor,
in addition to the bound being independent of the prediction horizon $H$.
Experimentally, we illustrate in \Cref{sec:experiments:nonlinear} several non-linear systems 
whose prediction risk decays exponentially
with context length and whose Jacobian linearizations along trajectories
are numerically consistent with the observability and controllability conditions
of our LDS theory.
Together with \eqref{eq:contribution_three}, these findings highlight
limitations of the capacity-based approach, and motivate future work
on a more fine-grained analysis of prediction risk in non-linear systems.

\section{Related Work}
\label{sec:related_work}

\paragraph{Finite-memory prediction.}
As outlined in \Cref{sec:introduction},
our work builds on \citet{sharan2018prediction}, who study the loss 
\eqref{eq:avg_risk_intro}
incurred by approximating the full-history predictor of an HMM using the most recent $k$ observations,
showing an $O(1/k)$ average KL divergence risk bound for finite-state HMMs without requiring mixing assumptions on the underlying Markov chain. 
Our work on the other hand provides a detailed analysis of the bounded context prediction problem in the more involved setting of an underlying continuous state-space HMM,
and further includes a study of multi-step and action
prediction setups.
We note that \citep{sharan2018prediction}
does consider the sample complexity of \emph{learning} an approximate
posterior $\wh{\sfP}( O_{t+1} \mid O_{t-k+1:t})$ in the finite state-space HMM setting from 
an observed trajectory of $\bm{O}$, whereas in our work we leave
finite-data sample complexity questions to future study.
More recently, \citet{han2024prediction} study prediction for models with potentially infinite memory, including finite state-space HMMs and renewal processes, also from a statistical estimation perspective. Their prediction risk decomposes into a redundancy term associated with learning the unknown model, and a memory term resembling the 
mutual information decomposition of \citep{sharan2018prediction}, 
which captures the cost of long-range dependence. 
Besides the difference between finite and continuous state-space HMMs,
our results are not directly comparable
with \citep{han2024prediction}, as the problem
formulation is non-trivially different: 
(i) \citep{han2024prediction} studies the sample complexity of predicting the next observation from an observed trajectory $\bm{O}$, and does not restrict
the class of predictors to be $k$-length context predictors, whereas we focus on the approximation error that arises from truncation;
(ii) our work studies the average prediction error \eqref{eq:avg_risk_intro} from \citep{sharan2018prediction},
whereas the prediction risk in \citep{han2024prediction}
is defined for a fixed $T$: see \citep[Appendix A.1]{han2024prediction} for more detail regarding the differences in these two different risk
formulations.

\paragraph{Merging of opinions and filter stability.}
Our work is closely related to 
Blackwell and Dubins' classic work~\citep{blackwell1962merging} on merging of opinions,
which states that under fairly general conditions, the posterior predictive distributions of future observations under correctly and incorrectly specified priors eventually \emph{merge together}
as the number of observations grows, i.e., converge in total variation.
The classic results however are asymptotic,
and do not yield
concrete rates on the prediction risk;
we refer the reader to \Cref{sec:blackwell_dubins} for a more detailed discussion.
Related to Blackwell and Dubins' result is
the extensive literature on stability of non-linear filters in HMMs, which studies how rapidly the conditional distribution of the hidden state forgets its initialization as observations are accumulated~\cite[see e.g.,][]{atar1997exponential,chigansky2004stability,vanhandel2008informative,vanhandel2009uniform,vanhandel2009observability,vanhandel2010nonlinear,chigansky2011intrinsic,mcdonald2024stochastic}.
Importantly, the filter stability literature contains
quite a few works that establish quantitative rates of convergence, under various assumptions including
mixing or ergodicity of the underlying Markov chain~\cite{legland2004stability},
contraction of Dobrushin's coefficients~\cite{mcdonald2020exponential},
non-linear observability conditions~\cite{douc2010forgetting}, and
conditional Poincar{\'{e}} inequalities~\cite{kim2024variance}.
Our perspective in this work is different: 
while filter stability with a sufficiently fast convergence rate is sufficient for low short-context prediction risk,
it is certainly not necessary.
Indeed, rather than requiring the entire posterior over the latent state to forget the distant past, we directly quantify how much additional \emph{predictive information} the distant past contains about the target. 
Importantly, this permits non-trivial prediction risk guarantees for continuous-state processes which are 
either not filter stable or for which establishing
filter stability is challenging; see \Cref{sec:filter_stability} for 
a more detailed discussion.

\paragraph{Filter stability of Kalman filtering and convergence of Riccati operators.}
For observable and controllable discrete-time linear dynamical systems,
we obtain geometric rates on the prediction risk in \eqref{eq:contribution_three}
by utilizing the contraction of the 
discrete-time Riccati operator in the Thompson metric~\cite{bougerol1993kalman,levy2016contraction}.
While LDS systems are indeed known to be filter stable~\cite{vanhandel2010nonlinear},
our argument is more direct and yields exponential rates.
We remark that \citet{kozdoba2019online} 
prove a related approximation result for the Kalman filter recursion,
showing that the full conditional mean predictions
can be made arbitrarily close to a finite memory truncation uniformly over \emph{bounded} observation sequences; for LDS with unstable dynamics matrices, since the observations can grow exponentially in $T$ over 
an evaluation horizon $T$, the requisite $k$ required for non-trivial approximation error from \cite{kozdoba2019online} would not
generally scale sub-linearly in $T$.

\paragraph{Finite-memory control under partial observability.}
A closely related line of work studies finite-memory approximations for partially observed control problems, where optimal policies generally depend on the entire history through the belief state. \citet{kara2022near} establish near-optimality guarantees for policies that depend only on a finite window of past observations and actions, with approximation error controlled by stability of the non-linear filter; related results extend this perspective to continuous state and observation spaces~\cite{kara2025continuous}. \citet{golowich2023planning} similarly use quantitative filter-stability guarantees under observability assumptions to overcome the ``curse of history'' in planning and learning for POMDPs. More generally, approximate information-state methods replace the full history by a compressed representation that is approximately sufficient for prediction and control~\cite{subramanian2022approximate}. Whereas these works primarily quantify the effect of finite memory on control performance or planning, we study the simpler problem of prediction error without any control. However, similar to the previous discussion on filter stability, this allows us to avoid 
unnecessary assumptions related to filter stability to obtain our results.

\section{Problem Setup}
\label{sec:problem_setup}

We consider a sequence of observations
$\{ (Y_t, Z_t) \}_{t \in \N}$,
where the \emph{context variables} $Y_t \in \sfY$
and \emph{target variables} $Z_t \in \sfZ$ 
evolve in a standard Borel space $(\sfY \times \sfZ, \calY \otimes \calZ)$
so that we have enough regularity for regular conditional probability distributions to exist. We first let $(Y_t, Z_t)$ be abstract to set definitions and notation;
we will specialize them to concrete settings of interest soon.
For a sequence $\{ X_t \}_{t \in \N}$, we let $\bm{X} = \{ X_t \}_{t \in \N}$ refer to the entire sequence, and $X_{j:k} = \{X_j, X_{j+1}, \dots, X_k \}$; if $j > k$ then the sequence is understood as empty.
As stated in \Cref{sec:introduction},
our main object of interest is the following \emph{average prediction risk} $R_{T, k}(\bm{Z}; \bm{Y})$, which is indexed by a horizon length $T \in \N_+$ and a memory length $k \in \N_+$:
\begin{align}
    R_{T,k}(\bm{Z}; \bm{Y}) := \frac{1}{T} \sum_{t=k}^{T+k-1} \E_{Y_{0:t}} \left[ \KL{\sfP( Z_t \mid Y_{0:t} )}{ \sfP(Z_t \mid Y_{t-k+1:t}) } \right] = \frac{1}{T} \sum_{t=k}^{T+k-1} I( Z_t ; Y_{0:t-k} \mid Y_{t-k+1:t} ). \label{eq:avg_risk}
\end{align}
While not required by the definition in \eqref{eq:avg_risk},
we are primarily interested in the regime when $k$ is \emph{sub-linear} in $T$, i.e., $k = o(T)$, as this represents the useful case when
the prediction context grows slower than the evaluation horizon $T$.

\begin{goalbox}
\textbf{Goal:}
Our goal is to understand the scaling of $R_{T,k}(\bm{Z}; \bm{Y})$ as a function of $k$.
In particular, in our upper bounds we are interested in deriving scaling factors $\kappa = \kappa(\e, \bm{Z}, \bm{Y})$ such that:
\begin{align}
    k \geq \kappa(\e, \bm{Z}, \bm{Y}) \implies R_{T,k}(\bm{Z}; \bm{Y}) \leq \e, \label{eq:goal_upper_bound}
\end{align}
and when such scaling factors satisfy $\kappa = o(T)$.
On the other hand, in our lower bounds we are interested in instances $(\bm{Z}, \bm{Y})$
such that the converse of \eqref{eq:goal_upper_bound} holds.
\end{goalbox}

With the definitions and goal in place, we now describe
two concrete generative processes and prediction problems that we will focus on in this paper:\footnote{Throughout, $\sfP(\rmd X \mid Y)$ is shorthand for $K_{X\mid Y}(y,\cdot)$, the regular conditional probability kernel for $X$ given $Y=y$.}
\begin{enumerate}[label=(\alph*)]
    \item \textbf{Hidden Markov Model}: Consider the process $(S_t, O_t) \in \sfS \times \sfO$ for $t \in \N$, with:
    \begin{flalign}
        \text{(HMM)} \qquad \sfP( \rmd S_{t+1}, \rmd O_t \mid S_{0:t}, O_{0:t-1}) = \sfP_{O_t}( \rmd O_t \mid S_t ) \sfP_{S_{t+1}}( \rmd S_{t+1} \mid S_t ) \quad \textrm{a.s.} && \label{eq:HMM_model}
    \end{flalign}
    With this model, we consider
    the prediction problem where the context variables are set
    to the HMM observations $\bm{Y} = \bm{O}$,
    and the target variables are set to the next $H$ observations
    $\bm{Z} = \bm{O}_H := \{ O_{t+1:t+H} \}_{t \in \N}$.
    The resulting risk $R_{T,k}(\bm{O}_H; \bm{O})$ is
the multi-step extension of the setting
considered in \citet{sharan2018prediction}; when $H=1$, 
$R_{T,k}(\bm{O}_1; \bm{O})$ directly coincides with $R_{T,k}$
as presented in the introduction (cf.~\eqref{eq:avg_risk_intro}).

    \item \textbf{Controlled Hidden Markov Model}: Next, consider the controlled process $(S_t, A_t, O_t) \in \sfS \times \sfA \times \sfO$ for $t \in \N$, with:
    \begin{flalign}
        \text{(Ctrl-HMM)} \qquad &\sfP( \rmd S_{t+1}, \rmd A_t, \rmd O_t \mid S_{0:t}, A_{0:t-1}, O_{0:t-1} ) \nonumber && \\
        &\qquad = \sfP_{A_t}( \rmd A_t \mid S_t ) \sfP_{O_t}( \rmd O_t \mid S_t ) \sfP_{S_{t+1}}( \rmd S_{t+1} \mid S_t, A_t ) \quad \textrm{a.s.} \label{eq:ctrl_HMM_model}
    \end{flalign}
    The prediction problem we associate to Ctrl-HMM
    sets the context variables to 
    $\bm{Y} = \bm{O}^{\mathrm{ctrl}}$,
    where $\bm{O}^{\mathrm{ctrl}} := \{ (A_{t-1}, O_t) \}_{t \in \N}$
    with $A_{-1}$ fixed to a sentinel value,
    and the target variables $\bm{Z} = \bm{A}_H := \{ A_{t:t+H-1} \}_{t \in \N}$ are set to the next $H$ actions.
    The resulting risk $R_{T,k}( \bm{A}_H; \bm{O}^{\mathrm{ctrl}} )$ 
    measures the error in \emph{action prediction}, where 
    the previous actions are included in the prediction context, 
    as is the case for recent VLA designs~\cite{wang2026roboomni,liu2026oa,han2026geometric}.

\end{enumerate}

As the main motivation of our work is to study generative processes
where the underlying hidden state representation is continuous,
this translates directly to the Markovian state-space $\sfS$ in
both the HMM model \eqref{eq:HMM_model}
and the Ctrl-HMM model \eqref{eq:ctrl_HMM_model} satisfying
$\sfS = \R^n$, or some subset of $\R^n$.
On the other hand, for the action space in the Ctrl-HMM model
\eqref{eq:ctrl_HMM_model}, we will consider both cases when
the action space $\sfA$ is discrete, or $\sfA = \R^p$ (or some subset of $\R^p$), as both representations are common in modern 
control policies. 
Finally, as in \citep{sharan2018prediction}, we continue to remain
fairly agnostic to both the observation space $\sfO$, in addition to the
emission distribution $\sfP( O_t \mid S_t )$.

\textbf{Notation:}
We briefly review the notation used in this work, which is fairly standard.
For a vector $x$, $\norm{x}$ denotes the Euclidean $\ell_2$ norm,
and for a matrix $M$, $\opnorm{M}$ denotes
the operator (spectral) norm.
We let
$\calS^q_{\geq 0}$ denote the space of $q \times q$ real-valued PSD matrices,
and $\calS^q_{>0}$ denote the space of real-valued PD matrices.
For $M \in \calS^q_{>0}$ we define the weighted Euclidean norm $\norm{x}_M := \sqrt{x^\T M x}$.
For $u \in \R$, we define $[u]_+ := \max\{u, 0\}$.
When $u > 0$, we further define $\log^{+}(u) := [\log{u}]_+$.
Given a function $f : \sfX \times U \mapsto \R^q$ for an open set $U$, we define $J_f(x, y) := \abs{\det \partial_y f(x, y)}$
at points $(x, y)$ where the partial derivative exists.

For two probability measures $\mu, \nu$ on a common measurable space $(\sfX, \calB)$, we use the standard definitions of total variation (TV) distance and Kullback--Leibler (KL) divergence:
\begin{align*}
\tvnorm{\mu - \nu} := \sup_{A \in \calB} \abs{\mu(A) - \nu(A)}, \qquad
\KL{\mu}{\nu} := \begin{cases} \displaystyle \int \log\!\left(\frac{\rmd \mu}{\rmd \nu}\right) \rmd \mu, & \mu \ll \nu, \\[1.25ex] +\infty, & \text{otherwise}. \end{cases} 
\end{align*}
KL divergence gives rise to the mutual information $I(X; Y)$ and conditional mutual information
$I(X; Y \mid Z)$ in the standard way.
For a discrete random variable $X$,
we let $H(X)$ denote its entropy,
and $H(X \mid Y)$ denote its conditional entropy; for the latter, $Y$ does not need to be a discrete r.v.
The Lebesgue measure on $\R^q$ is denoted by $\mu_q$.
If $X \in \R^q$ is 
a random vector such that $\Law(X) \ll \mu_q$,
the differential entropy $h(X)$ is 
defined as $h(X) := - \int p_X(x) \log p_X(x) \rmd \mu_q \in [-\infty, \infty]$
with $p_X = \rmd \Law(X)/ \rmd \mu_q$,
whenever the Lebesgue integral exists.
For a pair $(X, Y)$ where 
$\Law(X \mid Y) \ll \mu_q$ holds $Y$-a.s., the conditional differential entropy $h(X \mid Y)$ can be defined similarly.
Finally,
for a random vector $X \in \R^q$ such that
$\Law(X) \ll \mu_q$ and $\E\norm{X}^2 < \infty$, we write
$\Delta_g(X) := \KL{\Law(X)}{\sfN(\E[X], \Cov(X))}$
as the \emph{negentropy} of $X$.

\section{Main Results}
\label{sec:main_results}

We now state our main results,
in alignment with our contributions listed in \Cref{sec:introduction}.
As the primary focus of our study is on processes with
continuous representations of state, 
we will need to impose some regularity condition on the 
state transition kernels (we will soon see that without some structure, non-trivial risk is not possible).
The following definitions will serve as our main regularity
conditions in this regard.
We first start with a definition concerning the regularity of a noise random variable.
\begin{mydef}[Noise regularity]
\label{def:noise_regularity}
A random variable $W \in \R^q$ is called \emph{sufficiently absolutely continuous}
if 
\begin{enumerate}[label=(\roman*)]
    \item $\Law(W)$ is absolutely continuous w.r.t.\ the Lebesgue measure $\mu_q$ on $\R^q$ (i.e., $\Law(W) \ll \mu_q$),
    \item $\E\norm{W}^2$ is finite, and
    \item the differential entropy $h(W)$ is finite.
\end{enumerate}
\end{mydef}
Note that it is not hard to check (cf.~\Cref{fact:differential_entropy_to_KL}) that 
conditions (i) and (ii) in \Cref{def:noise_regularity} imply that $\Cov(W)$
is positive definite, and
further stacking condition (iii) implies 
that the negentropy
$\Delta_g(W)$ is finite.
Our next definition defines the structure of a 
conditional diffeomorphism channel with sufficient regularity for our subsequent arguments.

\begin{mydef}[Regular diffeomorphism channel]
\label{def:diffeo_channel}
The tuple $(X, Y, f)$ is a \emph{regular diffeomorphism channel} if the following conditions hold for some $q \in \N_+$ and open set $U \subseteq \R^q$:
\begin{enumerate}[label=(\alph*)]
    \item $X, Y$ are independent random variables with
    $X \in \sfX$ and $Y \in \R^q$, $Y$ is sufficiently absolutely continuous (cf.~\Cref{def:noise_regularity}), $f:\sfX\times U\mapsto\R^q$ is measurable,
    and $\Pr(Y \in U) = 1$,
    \item for $\Law(X)$-a.e.\ $x$, the map
$f_x:U\mapsto f_x(U)$, defined by $f_x(y):=f(x,y)$,
is a $C^1$-diffeomorphism,
    \item $\E[ \log^+(1/J_f(X, Y)) ]$ is finite, and 
    \item $\E\norm{f(X, Y)}^2$ is finite.
\end{enumerate}
\end{mydef}

\subsection{Prediction Risk for Hidden Markov Models}
\label{sec:results:HMMs}

We start with our first result on prediction risk for HMMs, which makes precise
the claimed bound \eqref{eq:contribution_one}.
\begin{restatable}[Prediction risk for continuous state-space HMMs]
  {mythm}{HMMContinuous}
\label{thm:HMM_continuous}
Consider the HMM model $(S_t, O_t)$ from \eqref{eq:HMM_model}.
Suppose $\sfS = \R^n$ and that, for each $t \in \N$,
the transition kernel $\sfP_{S_{t+1}}( \cdot \mid S_t )$
is induced by $S_{t+1} = f_t(S_t, W_t)$,
where the tuple $(S_t, W_t, f_t)$ forms a
regular diffeomorphism channel (cf.~\Cref{def:diffeo_channel}).
For $H \in \N_+$ with $H \leq k \leq T$, we have that:
\begin{align}
    R_{T,k}( \bm{O}_H; \bm{O} ) \leq \frac{2H}{k} \max_{t=k, \dots, T+k-1} \Big\{ \calC( S_t; W_{t-1} ) + \E[ \log(1/J_{f_{t-1}}(S_{t-1}, W_{t-1})) ] \Big\}. \label{eq:HMM_continuous}
\end{align}
\end{restatable}

\Cref{thm:HMM_continuous} extends
\citep[Proposition 1]{sharan2018prediction} to HMMs
with continuous state-space Markov chains.
Indeed, the channel capacity quantity $\calC(S_t ; W_{t-1})$ 
in \eqref{eq:HMM_continuous} is precisely the quantity
that controls the mutual information $I(S_{t-1}; S_t)$ when $f_t(s, w) = h_t(s) + w$ has additive, state-independent noise,
following classic work from Ihara on 
additive non-Gaussian channels~\cite{ihara1978capacity,polyanskiy2025information};
the extra term $\E[ \log(1/J_{f_{t-1}}(S_{t-1}, W_{t-1})) ]$ corrects for the volume distortion that is present in general diffeomorphisms $w \mapsto f_t(s, w)$.

\begin{myex}
\label{ex:markov_chain_diffeo}
To illustrate 
\Cref{thm:HMM_continuous}, consider
a Markov chain $\bm{S}$ on $\R^n$ where:
\begin{align}
    S_{t+1} = S_t + g_t(S_t) + M_t(S_t) W_t, \quad W_t \sim \sfN(0, I_n), \label{eq:markov_chain_diffeo}
\end{align}
with $S_0=0$, $\{W_t\}_{t \in \N}$ mutually independent, and the following conditions on
$g_t, M_t$ for $0\leq\alpha<1$, 
$B\geq0$, 
and $0 < m \leq L < \infty$ hold:
\begin{align*}
    \norm{g_t(s)} \leq B \max\{1,\norm{s}^\alpha\}, \quad m I_n \preccurlyeq M_t(s) M_t(s)^\T \preccurlyeq L I_n, \quad t \in \N,\ s \in \R^n.
\end{align*}
We embed $\bm{S}$ into an HMM via an arbitrary
observation distribution $\sfP( O_t \mid S_t )$.
Instantiating \Cref{thm:HMM_continuous} with these assumptions yields, for $H \leq k \leq T$,
\begin{align}
    R_{T,k}(\bm{O}_H; \bm{O})
    &\lesssim \frac{Hn}{k(1-\alpha)}
    \log\left[
        \frac{T(1+nL)}{nm}\left(1+\frac{B^2T^{1+\alpha}}{(1+nL)^{1-\alpha}}\right)
    \right].
    \label{eq:markov_chain_diffeo_scaling}
\end{align}
Therefore, in the regime $\e = \widetilde{\Omega}( Hn/(T \cdot (1-\alpha)) )$, we have:
\begin{align*}
    k \gtrsim \frac{Hn}{\e(1-\alpha)}
    \log\left[
        \frac{T(1+nL)}{nm}\left(1+\frac{B^2T^{1+\alpha}}{(1+nL)^{1-\alpha}}\right)
    \right] \implies R_{T,k}(\bm{O}_H; \bm{O}) \leq \e.
\end{align*}
Here, the requisite context length $k$
has \emph{logarithmic} dependence on the evaluation horizon $T$ 
and \emph{linear} dependence on $H$,
the Markov state dimension $n$, and $1/\e$.
Importantly, this example illustrates that 
much like for discrete state-space Markov chains
in \citep{sharan2018prediction}, mixing processes
are \emph{not} necessary for controlling prediction risk.
For instance, suppose we take an instance of 
\eqref{eq:markov_chain_diffeo} with
$g_t(s) = b + \frac{s}{1 + \norm{s}^2}$, for a drift
term $b \in \R^n$ with $\norm{b} > 1/2$,
and $M_t(s) = I_n$.
Then, it can be shown that 
$\bm{S}$ is both non-ergodic
and non-mixing.
Nevertheless, the bound \eqref{eq:markov_chain_diffeo_scaling} 
applies with $B = \norm{b} + 1/2$,
$\alpha=0$, and $m=L=1$.
\end{myex}

We next consider HMMs whose underlying Markov process is an integrator chain.
One issue with the Markov chain structure posited by
\Cref{thm:HMM_continuous} is the requirement that
the noise $W_t$ is absolutely continuous.
If we consider for example the state $S_t = (Q_t, V_t)$ as the concatenation of
position $Q_t$ and velocity $V_t$, then we expect that
$Q_{t+1}$ has a deterministic relationship with $S_t$, e.g.,
$Q_{t+1} = Q_t + \eta_t V_t$ for a forward-Euler discretization.
This kind of integrator structure, which is natural for physical systems,
violates the absolute continuity assumptions on $W_t$.
Nevertheless, by specializing our analysis to these integrator chains,
we can prove the following result,
which makes precise the claim \eqref{eq:contribution_one_one}.

\begin{restatable}[Prediction risk for continuous state-space HMMs in Brunovsky normal form]{mythm}{HMMIntegratorChainDiffeo}
\label{thm:HMM_integrator_chain_diffeo}
Consider the HMM model $(S_t, O_t)$ described in \eqref{eq:HMM_model}.
Fix a length $\ell \in \N_+$ and suppose that $S_t = (Q_t^1, \dots, Q_t^\ell) \in \R^{\ell n}$ where each $Q_t^i \in \R^n$, and that for $t \in \N$ the transition kernel
$\sfP_{S_{t+1}}( \cdot \mid S_t)$ is induced by the following \emph{$\ell$-length integrator chain} (discrete-time Brunovsky normal form):
\begin{subequations}
\begin{align}
    Q_{t+1}^{i} &= Q_t^{i} + M_t^i Q_t^{i+1}, \quad i \in \{1, \dots, \ell - 1\}, \\
    Q_{t+1}^{\ell} &= f_t(S_t, W_t),
\end{align}
\end{subequations}
where $M_t^i \in \R^{n \times n}$ is invertible
and $(S_t, W_t, f_t)$ is a regular diffeomorphism channel (cf.~\Cref{def:diffeo_channel}).
Suppose that $\E\norm{S_\ell}^2 < \infty$ when $\ell \geq 2$,
and that the observation kernel
$\sfP_{O_t}( \cdot \mid S_t ) = \sfP_{O_t}( \cdot \mid Q_t^1 )$,
i.e., the observations only depend on $Q_t^1$ and not on $(Q_t^2, \dots, Q_t^{\ell})$.
For $H \in \N_+$ and $\max\{\ell, H\} \leq k \leq T$, we have that:
\begin{align}
    R_{T,k}(\bm{O}_H; \bm{O})
    &\leq \frac{2H}{k}
    \max_{t=k,\dots,T+k-1} \sum_{i=1}^{\ell}
    \Big\{\calC(Q_t^i;B_t^i W_{t-\ell+i-1})
    +\E\left[\log\left(1/J_{f_{t-\ell+i-1}}(S_{t-\ell+i-1},W_{t-\ell+i-1})\right)\right]\Big\},
    \label{eq:HMM_integrator_chain_diffeo}
\end{align}
where the matrices are defined as:
\begin{align}
    B_t^i := \begin{cases}
        M_{t-1}^i M_{t-2}^{i+1} \cdots M_{t-\ell+i}^{\ell-1} & \text{if } i < \ell, \\
        I_n & \text{if } i = \ell.
    \end{cases} \label{eq:B_t_matrices}
\end{align}
\end{restatable}

Several remarks regarding \Cref{thm:HMM_integrator_chain_diffeo}
are in order. First, \Cref{thm:HMM_integrator_chain_diffeo}
is a strict generalization of the previous result \Cref{thm:HMM_continuous};
indeed if length $\ell=1$, then the two results coincide. 
Second, \Cref{thm:HMM_integrator_chain_diffeo} generalizes the position/velocity example previously described, which is the special case when the length $\ell=2$. Finally, the key structure behind the proof of \Cref{thm:HMM_integrator_chain_diffeo} is
that the observation distribution only depends on $S_t$ through the first
integrator coordinate $Q_t^1$.
Since noise takes $\ell$ timesteps to reach the first coordinate, $O_{0:t-1}$ is independent of the innovations $W_{t-\ell:t-1}$; observations of higher coordinates (i.e., $Q_t^i$ for $i \geq 2$) could reveal these innovations earlier and invalidate this
structure.

\begin{myex}
\label{ex:HMM_integrator_chain_SDE}
As a concrete example for \Cref{thm:HMM_integrator_chain_diffeo}, let us now consider the following 
Euler--Maruyama discretized second-order hypoelliptic SDE with step-size $\eta > 0$ and initial state $S_0 = 0$:
\begin{align}
    Q_{t+1} = Q_t + \eta V_t \in \R^n, \quad
    V_{t+1} = V_t + \eta g_t(S_t) + \sqrt{\eta} W_t \in \R^n, \quad W_t \sim \sfN(0, \sigma^2 I_n),
\end{align}
where $\{W_t\}_{t \in \N}$ is independent across time, $\sigma > 0$, and
we impose the assumption
$\norm{g_t(s)} \leq B \max\{1, \norm{s}^\alpha\}$ for all $t \in \N$ and $s \in \R^{2n}$, where $B\geq0$ and $0 \leq \alpha < 1$.
Suppose that the observation distribution $\sfP( O_t \mid S_t )$ depends only on $Q_t$.
Then \Cref{thm:HMM_integrator_chain_diffeo} yields, for $\max\{2, H\} \leq k \leq T$,
\begin{align*}
    R_{T,k}( \bm{O}_H; \bm{O} )
    \lesssim \frac{Hn}{k(1-\alpha)}
    \log\left[
        T\left(1+\frac{\eta B^2T}{n\sigma^2}
        \left(1+n\eta\sigma^2T(1+\eta T)^2\right)^\alpha\right)
    \right].
\end{align*}
For $\alpha=0$, this reduces to
$R_{T,k}(\bm{O}_H;\bm{O})\lesssim Hn/k \cdot \log(T(1+\eta B^2T/(n\sigma^2)))$.

\end{myex}

We now turn to our last result in this section,
which illustrates that for HMMs,
some regularity
assumptions on the Markov chain transition kernel
are indeed necessary to achieve non-vacuous 
bounds on the average prediction risk.
Furthermore, our result illustrates that
the necessary structure does \emph{not} have
to do with ergodicity, stationarity, or mixing.

To state our result, we first review some basic definitions from stochastic processes.
For a process $\bm{X} = \{X_t\}_{t \in \N}$, we define the $\phi$-mixing coefficients~\citep[see e.g.,][]{bradley2005basic} for $k \in \N_+$ as:
\begin{align}
    \phi(k; \bm{X}) := \sup_{t \in \N} \sup_{\substack{A \in \sigma(X_{0:t}), \sfP(A) > 0, \\ B \in \sigma(X_{t+k:\infty})} } \abs{ \sfP( B \mid A ) - \sfP( B ) }.
\end{align}
The mixing-time $\tau(\e; \bm{X})$ is
defined to be $\tau(\e; \bm{X}) := \inf\{ t \in \N_+ \mid \phi(t; \bm{X}) \leq \e \}$, with the possibility that
$\tau(\e; \bm{X}) = \infty$.
A process $\bm{X}$ is $\phi$-mixing if $\tau(\e; \bm{X}) < \infty$ for all $\e > 0$.
Note here that while there are many other definitions
of mixing (e.g., $\alpha,\beta,\rho,\psi$-mixing~\citep{bradley2005basic}),
we choose $\phi$-mixing to make the result concrete,
noting that our result actually holds for any reasonable definition of mixing coefficients.
Finally, a process is defined as \emph{strictly stationary} if for every $m, h \in \N$ 
and indices $0 \leq t_1 < t_2 < \dots < t_m$,
we have that
$\Law( X_{t_1}, \dots, X_{t_m} ) = \Law( X_{t_1 + h}, \dots, X_{t_m + h})$.

\begin{restatable}[Prediction risk lower bound]{mythm}{LowerBound}
\label{thm:lower_bound_worst_case}
Fix any $k, H, N\in \N_+$ with $N \geq 2$. There exists an
HMM $(S_t, O_t)$ of the form \eqref{eq:HMM_model}
such that $\abs{\sfS} = N^2$ and for any $T \geq k$,
\begin{align*}
    R_{T,k}( \bm{O}_H; \bm{O} ) \gtrsim \min\left\{1, \frac{H}{k}\right\} \log{N}.
\end{align*} 
Furthermore, the HMM $(S_t, O_t)$ instance can be chosen so that
the Markov chain $\bm{S}$ is strictly stationary and its 
$\phi$-mixing time satisfies $\tau(\e; \bm{S}) \leq 2$ for all $\e \in (0, 1)$.
\end{restatable}

The lower bound construction for \Cref{thm:lower_bound_worst_case} sets the observations to be differences modulo $N$ between consecutive independent,
uniform $\{0, \dots, N-1\}$-valued symbols, while revealing a symbol's absolute value through the observation with probability
$p_k \asymp 1/k$. 
A past reveal together with the subsequent differences lets the
full-history predictor track the current symbol exactly. 
On the other hand, when a reveal lies outside the most recent $k$ observations with no
newer reveal inside the context, the length-$k$ context predictor remains uncertain
among $N$ equally likely values. 
This uncertainty matters for prediction when
another reveal occurs within the future $H$ steps, an event with probability of order
$H p_k \asymp H/k$ (assuming $k \geq H$); when this happens, knowing the correct value rather than averaging over
the $N$ possibilities gives a likelihood ratio of $N$,
which yields the lower bound.
The choice $p_k \asymp 1/k$ balances two competing objectives. A smaller $p_k$ increases the probability that the current length-$k$ context contains no reveal, creating separation between the full-history and last-$k$ predictors. However, it also reduces the probability that a future observation contains a reveal, thereby diminishing the impact of missing reveals in the current context.

Let us now unpack the implications of
\Cref{thm:lower_bound_worst_case}.
Let $\bm{S}$ denote the Markov chain instance
from the lower bound construction in \Cref{thm:lower_bound_worst_case}. As it has a discrete
state-space $\sfS$, we can readily embed 
each $S_t \hookrightarrow \bar{S}_t := \iota(S_t)$ via an 
injective $\iota : \sfS \mapsto [0, 1]$.
Clearly, we have that the Markov transition kernel
$\sfP( \bar{S}_{t+1} \mid \bar{S}_t )$ has 
finite support and hence is not absolutely continuous
w.r.t.\ the Lebesgue measure.
But then 
\Cref{thm:lower_bound_worst_case} states that the prediction risk 
$R_{T,k}(\bm{O}_H; \bm{O})$ can be made \emph{arbitrarily large} for this family of HMMs (simply by taking $N$ arbitrarily large).
In other words, the conclusions of our results
\Cref{thm:HMM_continuous} and \Cref{thm:HMM_integrator_chain_diffeo} cannot hold unless \emph{some} assumption regarding the structure of $\sfP(S_{t+1} \mid S_t)$ is made.
To be clear, \Cref{thm:lower_bound_worst_case} does not 
take a stance on whether the assumptions made
in \Cref{thm:HMM_continuous} and \Cref{thm:HMM_integrator_chain_diffeo} are in a sense ``minimal''
(most likely they could be relaxed in some capacity).
It does say that for continuous state-space Markov chains some structure is necessary, and 
somewhat surprisingly, classical notions in stochastic
processes quantifying long-range dependencies
are not sufficient.

\subsection{Action Prediction Risk for Controlled Hidden Markov Models}
\label{sec:results:ctrl_HMMs}

With the prediction risk results in place in \Cref{sec:results:HMMs}, we now turn to 
action prediction in controlled HMMs.
The following is our main result for controlled HMMs,
which makes precise the claimed bound \eqref{eq:contribution_two}.

\begin{restatable}[Action prediction risk for controlled HMMs]{mythm}{ActionPredictionRiskDiffeo}
\label{thm:action_prediction_diffeo}
Consider the Ctrl-HMM model $(S_t,A_t,O_t)$ described in \eqref{eq:ctrl_HMM_model}.
Fix a length $\ell\in\N_+$ and suppose that
$S_t=(Q_t^1,\dots,Q_t^\ell)\in\R^{\ell n}$, where each $Q_t^i\in\R^n$,
and that for $t\in\N$ the transition kernel
$\sfP_{S_{t+1}}(\cdot\mid S_t,A_t)$ is induced by the following
\emph{$\ell$-length integrator chain} (discrete-time Brunovsky normal form):
\begin{subequations}\label{eq:integrator_chain_action_diffeo}
\begin{align}
    Q_{t+1}^{i}&=Q_t^i+M_t^iQ_t^{i+1},\quad i\in\{1,\dots,\ell-1\},\\
    Q_{t+1}^{\ell}&=f_t(Z_t,W_t),\quad Z_t:=(S_t,A_t).
\end{align}
\end{subequations}
Here, $M_t^i\in\R^{n\times n}$ is invertible and $(Z_t,W_t,f_t)$
is a regular diffeomorphism channel (cf.~\Cref{def:diffeo_channel}).
Suppose that $\E\norm{S_\ell}^2 < \infty$ when $\ell \geq 2$,
and that
$\sfP_{O_t}(\cdot\mid S_t)=\sfP_{O_t}(\cdot\mid Q_t^1)$.
Let $H\in\N_+$ and $\max\{H,\ell\}\leq k\leq T$.
Let $B_t^i$ be as defined in \Cref{thm:HMM_integrator_chain_diffeo}, specifically
\eqref{eq:B_t_matrices}.
If $\ell=1$, then for an arbitrary action kernel,
\begin{align}
    R_{T,k}(\bm{A}_H;\bm{O}^{\mathrm{ctrl}})
    \leq\frac{2H}{k}\max_{t=k,\dots,T+k-1}
    \Big\{\calC(S_t;W_{t-1})
       +\E[\log(1/J_{f_{t-1}}(Z_{t-1},W_{t-1}))]\Big\}.
    \label{eq:action_prediction_information_diffeo}
\end{align}
For $\ell\geq2$, the following bounds hold:
\begin{enumerate}[label=(\alph*)]
    \item \textbf{Finite $\sfA$:} If $\abs{\sfA}<\infty$, then
    \begin{align}
        R_{T,k}(\bm{A}_H;\bm{O}^{\mathrm{ctrl}})
        &\leq \frac{2H}{k}\max_{t=k,\dots,T+k-1}
        \sum_{i=1}^{\ell}\Big\{\calC(Q_t^i;B_t^iW_{t-\ell+i-1})
          +\E[\log(1/J_{f_{t-\ell+i-1}}(Z_{t-\ell+i-1},W_{t-\ell+i-1}))] \Big\} \nonumber \\
          &\qquad +\frac{2H(\ell-1)}{k} \log\abs{\sfA}.
        \label{eq:action_prediction_finite_diffeo}
    \end{align}
    \item \textbf{Continuous $\sfA$:} Suppose $\sfA=\R^p$ and, for each $t\in\N$,
    the action kernel is induced by $A_t=\pi_t(S_t,\eta_t)$, where
    $(S_t,\eta_t,\pi_t)$ is a regular diffeomorphism channel.
    Then
    \begin{align}
        R_{T,k}(\bm{A}_H;\bm{O}^{\mathrm{ctrl}})
        &\leq\frac{2H}{k}\max_{t=k,\dots,T+k-1}
        \bigg[\sum_{i=1}^{\ell}\Big\{\calC(Q_t^i;B_t^iW_{t-\ell+i-1})
          +\E[\log(1/J_{f_{t-\ell+i-1}}(Z_{t-\ell+i-1},W_{t-\ell+i-1}))]\Big\}\nonumber\\
        &\qquad +\sum_{i=1}^{\ell-1}\Big\{\calC(A_{t-i};\eta_{t-i})
          +\E[\log(1/J_{\pi_{t-i}}(S_{t-i},\eta_{t-i}))]\Big\}\bigg].
        \label{eq:action_prediction_continuous_diffeo}
    \end{align}
\end{enumerate}
\end{restatable}

\begin{figure}[thp]
\centering
\definecolor{policyblue}{HTML}{b689c4}
\definecolor{darkpathgray}{HTML}{494949}
\definecolor{otherpathgray}{HTML}{959595}
\tikzset{
    figure variable/.style={fill=white, inner sep=4pt},
    context variable/.style={figure variable, fill=gray!15, rounded corners=3pt},
    prediction target/.style={figure variable, fill=Purple!12, draw=Purple!65!black, rounded corners=3pt},
    noise path/.style={->, thick, RoyalBlue!80!black},
    action path/.style={->, thick, orange!85!black},
    policy path/.style={->, thick, policyblue},
    integrator path/.style={->, semithick, darkpathgray},
    other path/.style={->, otherpathgray}
}
\begin{tikzpicture}[x=1cm, y=1cm, >=stealth, font=\small]
    \foreach \panel/\offset in {one/0,two/7.1} {
        \begin{scope}[xshift=\offset cm]
            \foreach \x/\time in {.5/{t-2},2.8/{t-1},5.1/{t}} {
                \draw[gray!15] (\x,-1.05) -- (\x,3.85);
                \draw[gray!65] (\x,-1.35) -- (\x,-1.25);
                \node[font=\footnotesize, anchor=north] at (\x,-1.43) {$\time$};
            }
            \draw[->,gray!65] (-.25,-1.3) -- (5.9,-1.3)
                node[above, font=\footnotesize] {time};
            \node[figure variable] (o-first-\panel) at (.5,3.5) {$O_{t-2}$};
            \node[context variable] (o-prev-\panel) at (2.8,3.5) {$O_{t-1}$};
            \node[context variable] (o-now-\panel) at (5.1,3.5) {$O_t$};
            \node[context variable] (a-first-\panel) at (.5,.5) {$A_{t-2}$};
            \node[context variable] (a-prev-\panel) at (2.8,.5) {$A_{t-1}$};
            \node[prediction target] (a-now-\panel) at (5.1,.5) {$A_t$};
        \end{scope}
    }
    \node[font=\small] at (2.8,4.3) {Length $\ell=1$ integrator chain};
    \node[font=\small] at (9.9,4.3) {Length $\ell=2$ integrator chain};
    \draw[gray!25] (6.45,-2.85) -- (6.45,4.5);

    \node[figure variable] (s-first-one) at (.5,2.2) {$S_{t-2}$};
    \node[figure variable] (s-prev-one) at (2.8,2.2) {$S_{t-1}$};
    \node[figure variable] (s-now-one) at (5.1,2.2) {$S_t$};
    \node[figure variable, text=gray!70!black] (w-prev-one) at (.5,-.6) {$W_{t-2}$};
    \node[figure variable, text=RoyalBlue!80!black] (w-now-one) at (2.8,-.6) {$W_{t-1}$};
    \draw[other path] (s-first-one) -- (o-first-one);
    \draw[policy path] (s-first-one) -- (a-first-one);
    \draw[other path] (s-first-one) -- (s-prev-one);
    \draw[other path] (a-first-one) -- (s-prev-one);
    \draw[other path] (w-prev-one) -- (s-prev-one);
    \draw[other path] (s-prev-one) -- (o-prev-one);
    \draw[policy path] (s-prev-one) -- (a-prev-one);
    \draw[other path] (s-prev-one) -- (s-now-one);
    \draw[other path] (a-prev-one) -- (s-now-one);
    \draw[noise path] (w-now-one) -- (s-now-one);
    \draw[noise path] (s-now-one) -- (o-now-one);
    \draw[action path] (s-now-one) -- (a-now-one);
    \node[font=\footnotesize, align=center, text width=6cm] at (2.8,-2.55)
        {$W_{t-1}$ first enters the state at time $t$.\\
         Neither actions $A_{t-1}$ and $A_{t-2}$
         in the context at time $t$ can reveal information about it.};

    \begin{scope}[xshift=7.1cm]
        \node[figure variable] (q1-first-two) at (.5,2.6) {$Q_{t-2}^1$};
        \node[figure variable] (q2-first-two) at (.5,1.5) {$Q_{t-2}^2$};
        \node[figure variable] (q1-prev-two) at (2.8,2.6) {$Q_{t-1}^1$};
        \node[figure variable] (q2-prev-two) at (2.8,1.5) {$Q_{t-1}^2$};
        \node[figure variable] (q1-now-two) at (5.1,2.6) {$Q_t^1$};
        \node[figure variable] (q2-now-two) at (5.1,1.5) {$Q_t^2$};
        \node[figure variable, text=RoyalBlue!80!black] (w-prev-two) at (.5,-.6) {$W_{t-2}$};
        \node[figure variable, text=gray!70!black] (w-now-two) at (2.8,-.6) {$W_{t-1}$};
        \draw[other path] (q1-first-two) -- (o-first-two);
        \draw[integrator path] (q1-first-two) -- (q1-prev-two);
        \draw[other path] (q1-first-two) -- (q2-prev-two);
        \draw[integrator path] (q2-first-two) -- (q1-prev-two);
        \draw[other path] (q2-first-two) -- (q2-prev-two);
        \draw[other path] (a-first-two) -- (q2-prev-two);
        \draw[policy path] (q2-first-two) -- (a-first-two);
        \draw[other path] (q1-prev-two) -- (o-prev-two);
        \draw[integrator path] (q1-prev-two) -- (q1-now-two);
        \draw[other path] (q1-prev-two) -- (q2-now-two);
        \draw[other path] (q2-prev-two) -- (q2-now-two);
        \draw[policy path] (q1-first-two.west) to[out=180,in=180,looseness=.7] (a-first-two.west);
        \draw[policy path] (q1-prev-two.west) to[out=180,in=180,looseness=.7] (a-prev-two.west);
        \draw[policy path] (q1-now-two.east) to[out=0,in=0,looseness=.7] (a-now-two.east);
        \draw[other path] (w-now-two) -- (q2-now-two);
        \draw[other path] (a-prev-two) -- (q2-now-two);
        \draw[policy path] (q2-now-two) -- (a-now-two);
        \draw[noise path] (w-prev-two) -- (q2-prev-two);
        \draw[integrator path, noise path] (q2-prev-two) -- (q1-now-two);
        \draw[noise path] (q1-now-two) -- (o-now-two);
        \draw[action path] (q2-prev-two) -- (a-prev-two);
        \node[font=\footnotesize, align=center, text width=6cm] at (2.8,-2.55)
            {$W_{t-2}$ reaches $Q^1$ only at time $t$.\\
             The action $A_{t-1}$ in the context at time $t$ can reveal information about it.};
    \end{scope}
\end{tikzpicture}
\caption[Information flow in the controlled HMM model.]{Visualizing information flow in the controlled HMM model \eqref{eq:ctrl_HMM_model}.
Blue arrows (\actionlegendarrow{noise path})
trace the innovation first reaching (which is $W_{t-1}$ for $\ell=1$, and $W_{t-2}$ for $\ell=2$) the
state coordinate at time $t$ used to generate $O_t$; 
the orange arrows (\actionlegendarrow{action path}) show the information flow of that innovation to
the action at the next time-step. Gray boxes (\actionlegendbox{context variable}) mark the prediction context at time $t$ for $k=2$; note that $O_{t-2}$ is outside this context and is unshaded.
The purple box (\actionlegendbox{prediction target}) marks the prediction target $A_t$ at time $t$. For $\ell=1$,
the action $A_{t-1}$ precedes the innovation $W_{t-1}$,
but for $\ell=2$ it can reveal the innovation $W_{t-2}$ through
$Q_{t-1}^2$, before that innovation affects $O_t$.
Lilac arrows (\actionlegendarrow{policy path}) show state-to-action dependencies.
Dark gray arrows (\actionlegendarrow{integrator path}) mark transitions into $Q_s^1$ for $\ell=2$ (unless already highlighted in blue), and the
light gray arrows (\actionlegendarrow{other path}) illustrate the remaining dependencies.}
\label{fig:action_information_intuition}
\end{figure}
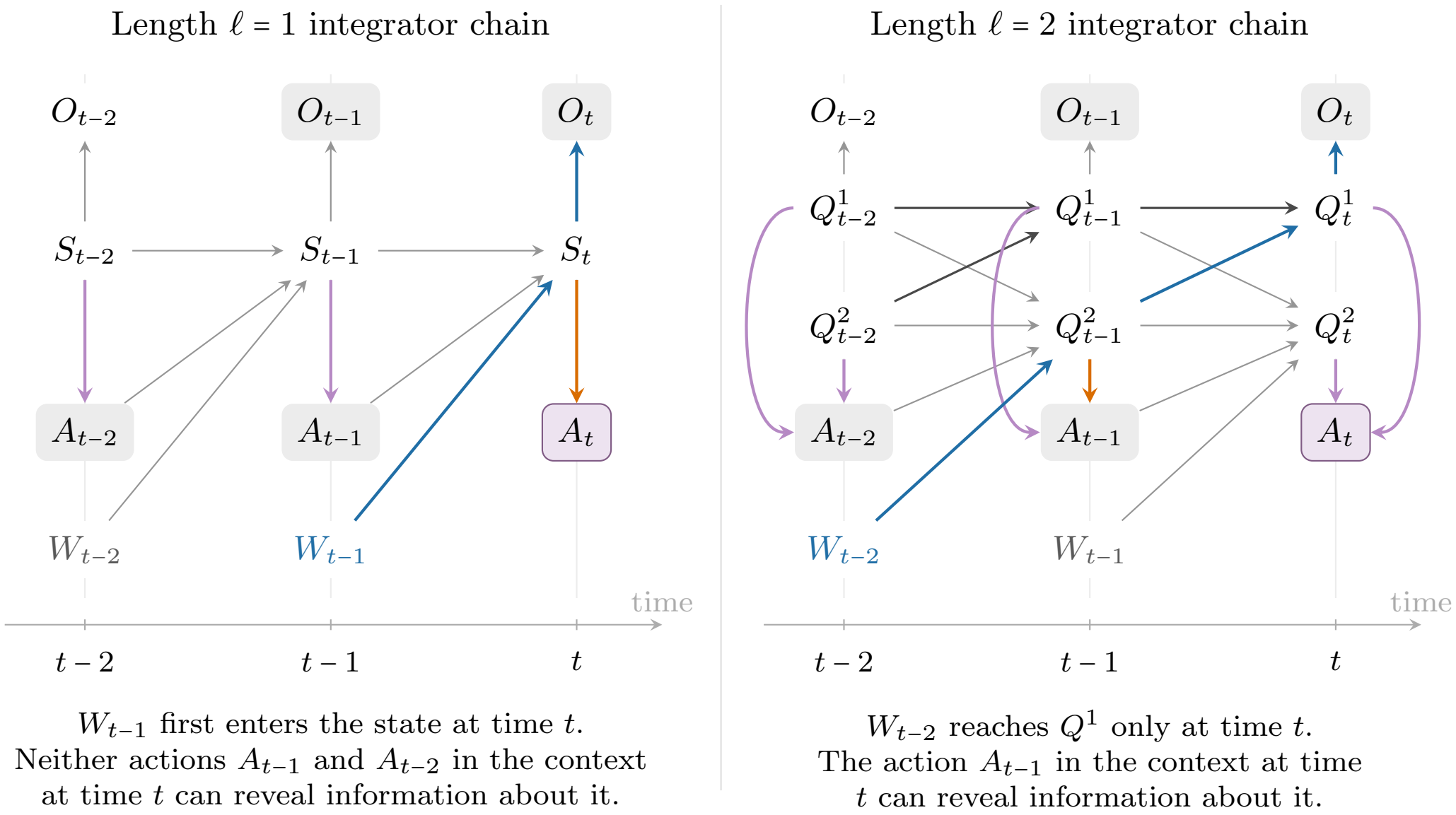

\Cref{thm:action_prediction_diffeo} contains two separate regimes. When the integrator chain length $\ell = 1$, the resulting risk bound from 
\eqref{eq:action_prediction_information_diffeo} is nearly identical to the bound from the earlier \Cref{thm:HMM_continuous}, with the only difference swapping the state $S_t$ in the Jacobian term in 
\eqref{eq:HMM_continuous} with the state-action pair $Z_t$ in \eqref{eq:action_prediction_information_diffeo}.
On the other hand, when $\ell \geq 2$, the risk bounds
from \Cref{thm:action_prediction_diffeo}, specifically
in \eqref{eq:action_prediction_finite_diffeo}
and \eqref{eq:action_prediction_continuous_diffeo},
include $\ell-1$ additional action-capacity terms 
compared with the bound from \Cref{thm:HMM_integrator_chain_diffeo}.
This distinction between $\ell=1$ and $\ell\geq2$
reflects the timing of process noise relative to the available actions (see \Cref{fig:action_information_intuition}).
For $\ell=1$, fresh process noise enters the entire state at each step, after the latest action in the context has been generated; the state-capacity bound therefore controls the influence of the distant past without an additional action term.
For $\ell\geq2$, process noise enters only the last state coordinate $Q^\ell$ and reaches the observed coordinate $Q^1$ after an $\ell-1$ step delay.
During this delay, actions can reveal information about the process noise through their dependence on the full state, \emph{before} its effects appear in the observations.
Our channel capacity argument must account for this information flow, leading to the additional $\ell-1$  action terms.

\begin{myex}
\label{ex:action_prediction_SDE}
As a concrete example for \Cref{thm:action_prediction_diffeo}, let us now 
extend \Cref{ex:HMM_integrator_chain_SDE}
and
consider the following 
Euler--Maruyama discretized controlled hypoelliptic SDE with step-size $\eta > 0$:
\begin{align}
    Q_{t+1} = Q_t + \eta V_t, \quad
    V_{t+1} = V_t + \eta g_t(S_t, A_t) + \sqrt{\eta} W_t, \quad A_t = \pi_t(S_t, \gamma_t),
\end{align}
where $W_t \sim \sfN(0, \sigma^2 I_n)$,
$\gamma_t \sim \sfN(0, I_p)$,
with $\sigma > 0$, and $\{W_t, \gamma_t\}_{t \in \N}$ are mutually independent random variables.
To control the moments of $S_t$, we
impose the simpler assumption
$\norm{g_t(s, a)} \leq B_g$ for all $t \in \N$,
$s \in \R^{2n}$, and $a \in \R^p$;
the polynomial growth conditions in 
\Cref{ex:markov_chain_diffeo} and
\Cref{ex:HMM_integrator_chain_SDE} also apply,
at the expense of less interpretable expressions.
Next, we model $\pi_t$ as the following normalizing flow~\cite{chen2018neural}:
\begin{align*}
    \pi_t(s, \gamma) = \gamma(1; s), \quad \frac{\rmd \gamma}{\rmd \tau}(\tau; s) = \psi_\tau(\gamma(\tau; s), s), \quad \gamma(0; s) = \gamma.
\end{align*}
We assume the vector field is jointly measurable in $(\tau,\gamma,s)$ and,
for every $t$ and $\Law(S_t)$-a.e.\ $s$, $\psi_\tau(\cdot, s)$ is $C^1$ and $\psi_\tau(\gamma, s)$ and $\partial_\gamma \psi_\tau(\gamma, s)$ are continuous in $(\tau, \gamma)$,
and the following conditions:
\begin{align*}
    \opnorm{ \partial_\gamma \psi_\tau(\gamma, s) } \leq L_\psi, \quad \norm{ \psi_\tau(0, s) } \leq B_\psi \max\{1, \norm{s} \}, \quad \tau \in [0, 1], \,\, \gamma \in \R^p, \,\, s \in \R^{2n}.
\end{align*}
Take $S_0 = 0$, and suppose that the observation distribution $\sfP( O_t \mid S_t )$ depends only on $Q_t$.
Then \Cref{thm:action_prediction_diffeo} yields, for $\max\{2,H\}\leq k\leq T$,
\begin{align}
    R_{T,k}(\bm{A}_H;\bm{O}^{\mathrm{ctrl}})
    &\lesssim \frac{H}{k}\bigg[
        n\log\left(T\left(1+\frac{\eta B_g^2T}{n\sigma^2}\right)\right)
        +pL_\psi 
        +p\log\left(1+\frac{B_\psi\sqrt{1+M_T}}{\sqrt p}\right)
    \bigg],
    \label{eq:action_prediction_SDE_bound}
\end{align}
where $M_T := (1+\eta^2T^2)\left(\eta B_gT+\sigma\sqrt{n\eta T}\right)^2$.
The first term controls the state information, while the remaining terms control the additional action information revealed by the flow policy.

\end{myex}

Before we move on to our final result,
we remark on one important shortcoming of
\Cref{thm:action_prediction_diffeo}.
The result \Cref{thm:action_prediction_diffeo} is stated for \emph{open-loop prediction}, meaning that the actions generated by the truncated predictor are
not auto-regressively used in a feedback loop to generate the future observations and actions.
We leave showing a similar result to 
\Cref{thm:action_prediction_diffeo} for closed-loop prediction for future work. In \Cref{sec:experiments:action} we provide experimental evidence for behavior cloning that action conditioning can improve closed-loop control behavior compared to not including previous actions in the context for 
simple control tasks.

We now turn to our final result in this section.
The proof of \Cref{thm:action_prediction_diffeo} crucially relies
on the context variables $O_t^{\mathrm{ctrl}} = (A_{t-1}, O_t)$
containing the previous actions.
It is natural to ask if the bound on
$R_{T,k}(\bm{A}_H; \bm{O}^{\mathrm{ctrl}})$ from 
\Cref{thm:action_prediction_diffeo} could be extended to apply
to the risk $R_{T,k}(\bm{A}_H; \bm{O})$, where the context window does \emph{not} contain the previous actions.
Our final result shows that this is not possible without 
further structural assumptions on the controlled HMM instance.

\begin{restatable}[Lower bound for action prediction risk]{mythm}{ActionPredictionriskLowerBound}
\label{thm:action_prediction_lower_bound}
Fix $H, T \in \N_+$. For every $k \in \N_+$ satisfying $H \leq k \leq T$, 
there exists a Ctrl-HMM instance $(S_t, A_t, O_t)$ satisfying the assumptions of \Cref{thm:action_prediction_diffeo} where:
\begin{align}
    R_{T,k}( \bm{A}_H; \bm{O}^{\mathrm{ctrl}} ) \asymp H/k, \quad R_{T,k}( \bm{A}_H; \bm{O} ) \gtrsim 1.
\end{align}
\end{restatable}

The construction for \Cref{thm:action_prediction_lower_bound} exploits a distinction between what the observations reveal,
and what state information the policy uses to generate actions.
For this construction, the state retains information that is revealed by the initial observation, absent from all subsequent observations, and used by the policy to generate future actions. 
Past actions provide an additional way to recover this information, allowing a short action-conditioned context to reduce the resulting prediction loss. 
Without action conditioning, however, any observation window that excludes the initial observation contains no information about these persistent state variables, whereas the full observation history reveals them exactly.

\subsection{Exponentially Convergent Prediction Risk for Kalman Filters}
\label{sec:results:kalman_filter}

We now turn to our final result regarding 
exponentially fast convergence of the prediction risk for
linear dynamical systems (LDS).
Specifically, we work with the following time-varying LDS, which is a special case of the
HMM model in \eqref{eq:HMM_model} with $S_t \in \R^n$, $O_t \in \R^p$, and dynamics:
\begin{subequations}\label{eq:LDS_HMM}
\begin{align}
    S_{t+1} &= A_t S_t + W_t, \quad S_0 \sim \sfN(0, \Gamma_0), \\
    O_t &= C_t S_t + V_t,
\end{align}
\end{subequations}
where $W_t \sim \sfN(0, \calW_t)$,
$V_t \sim \sfN(0, \calV_t)$, and all random
vectors $(W_{0:\infty}, V_{0:\infty}, S_0)$ are 
mutually independent.
We assume that $\calV_t$ is positive definite for each $t \in \N$,
and we define both the block observation
noise covariance matrix
$\calV_{t,m} := \mathrm{blkdiag}( \calV_t, \dots, \calV_{t+m-1} ) \in \R^{pm \times pm}$,
and the transition operator:
\begin{align}
    \Phi(t, s) := A_{t-1}  A_{t-2}  \cdots  A_s, \qquad \Phi(s, s) = I_n, \qquad t \geq s \geq 0.
\end{align}

Before we proceed, we first motivate why the LDS system \eqref{eq:LDS_HMM}
presents an interesting case study.
For this comparison only,
we suppose that \eqref{eq:LDS_HMM} is time-invariant, and that 
the noise covariance $\calW_t \equiv \calW \succ 0$.
This is a special case of an HMM instance \eqref{eq:HMM_model},
and can readily be shown to satisfy the assumptions of \Cref{thm:HMM_continuous}. Hence,
    applying \Cref{thm:HMM_continuous} we obtain the conclusion for $H \leq k \leq T$:
    \begin{align}
        R_{T,k}(\bm{O}_H; \bm{O}) \leq \frac{H}{k} \max_{t = k, \dots, T+k-1} \log\det( \calW^{-1} \Cov(S_t) ). \label{eq:risk_LDS_HMM_continuous}
    \end{align}
    To understand the scaling behavior of the bound \eqref{eq:risk_LDS_HMM_continuous},
    let $\rho = \rho(A)$ denote the spectral radius of $A_t \equiv A$.
    Then, letting the notation $\Theta(\cdot)$ only capture the dependence on $(T, H, \e)$ (e.g., ignoring other constants w.r.t.\ $A$ and $\calW$, 
    including the state dimension and
the Jordan structure of $A$), 
    the bound \eqref{eq:risk_LDS_HMM_continuous} from \Cref{thm:HMM_continuous} implies the following scaling for $k$:
    \begin{align}
        k \geq \begin{cases}
            \Theta( H/\e ) & \rho < 1, \\
            \Theta( H/\e \cdot \log{T} ) & \rho = 1, \\
            \Theta( HT/\e ) & \rho > 1,
        \end{cases} \implies R_{T,k}(\bm{O}_H; \bm{O}) \leq \e. \label{eq:k_scaling_LDS_HMM_continuous}
    \end{align}
While the scaling on $k$ is sub-linear in $T$ for the stable and marginally stable
regimes (i.e., $\rho \leq 1$), when the
$A$ matrix is unstable, this bound no longer yields
sub-linear scaling in $T$ and is essentially vacuous given the additional requirement that $k \leq T$ from \eqref{eq:risk_LDS_HMM_continuous}.
Naturally the question arises whether or not this is a sharp
characterization, or an artifact of the analysis leading 
to \Cref{thm:HMM_continuous}.
A special case of our next result illustrates that when the LDS \eqref{eq:LDS_HMM}
satisfies $(A, \calW^{1/2})$ is controllable and
$(A, C)$ is observable,
the characterization of $k$
given in \eqref{eq:k_scaling_LDS_HMM_continuous} is quite loose in multiple aspects, including predicting both a slower dependency on $k$, and
also not properly handling unstable $A$ dynamics.
Hence, this case study illustrates several aspects of how
the bound in \Cref{thm:HMM_continuous} could be improved in future work (e.g., 
incorporating observability assumptions to improve rates, much as is done in
non-linear filter stability).

To state our result, we 
first define the following system matrices
associated with the system \eqref{eq:LDS_HMM}.

\begin{mydef}[Controllability matrix]
\label{def:controllability_matrix}
For $m \in \N_+$, we define the $m$-step controllability matrix starting at time $t \in \N$ as:
\begin{align}
    \euC_{t,m} := \begin{bmatrix}
        \Phi(t+m, t+1) \calW_t^{1/2} &
        \Phi(t+m, t+2) \calW_{t+1}^{1/2} &
        \cdots &
        \calW_{t+m-1}^{1/2}
    \end{bmatrix} \in \R^{n \times nm}.
\end{align}
\end{mydef}

\begin{mydef}[Observability matrix]
\label{def:observability_matrix}
For $m \in \N_+$, we define the $m$-step observability matrix starting at time $t \in \N$ as:
\begin{align}
    \euO_{t,m} := \begin{bmatrix}
        C_t \\
        C_{t+1} \Phi(t+1, t) \\
        \vdots \\
        C_{t+m-1} \Phi(t+m-1, t)
    \end{bmatrix} \in \R^{pm \times n}.
\end{align}
\end{mydef}

\begin{mydef}[Input-output matrix]
For $m \in \N_+$, we define
the $m$-step input-output matrix starting at time $t \in \N$ as the $mp \times mn$ block matrix $\euT_{t,m}$ with the $(i,j)$-th block (for $i,j \in \{0, \dots, m-1\}$):
\begin{align}
    [\euT_{t,m}]_{i,j} := \begin{cases}
        C_{t+i} \Phi(t+i,t+j+1) \calW^{1/2}_{t+j} &\text{if } j < i, \\
        0_{p \times n} &\text{if } j \geq i.
    \end{cases}
\end{align}
\end{mydef}

With these system matrices in place, we now introduce the main
assumption needed.
\begin{assmp}[Uniform regularity condition]
\label{assmp:time_varying_kalman_filter}
For $m \in \N_+$, define the matrices indexed by $t \in \N$:
\begin{align}
    M_{t,m} &:= \Phi(t+m, t) - \euC_{t,m} \euT_{t,m}^\T (\euT_{t,m} \euT_{t,m}^\T + \calV_{t,m})^{-1} \euO_{t,m} \in \R^{n \times n}, \\
    \Omega_{t,m} &:= \euO_{t,m}^\T (\euT_{t,m} \euT_{t,m}^\T + \calV_{t,m})^{-1} \euO_{t,m} \in \R^{n \times n}, \\
    \Upsilon_{t,m} &:= \euC_{t,m} (I_{nm} + \euT_{t,m}^\T \calV_{t,m}^{-1} \euT_{t,m})^{-1} \euC_{t,m}^\T \in \R^{n \times n}.
\end{align}
We assume there exists an $m \in \N_+$ and a finite $\eta \geq 0$ such that:
\begin{align}
    \Omega_{t,m} \succ 0 \quad\mathrm{and}\quad M_{t,m} \Omega_{t,m}^{-1} M_{t,m}^\T \preccurlyeq \eta \Upsilon_{t,m}, \quad \forall t \in \N.
\end{align}
\end{assmp}

In a moment, we will show that the uniform regularity conditions
listed in \Cref{assmp:time_varying_kalman_filter} are implied by
uniform observability and controllability conditions (cf.~\Cref{prop:time_varying_kalman_sufficient_conditions}).
First, we state our main result for the LDS system \eqref{eq:LDS_HMM}, which makes precise the claimed
bound \eqref{eq:contribution_three}.
\begin{restatable}[LDS prediction risk]{mythm}{LDSAvgrisk}
\label{thm:LDS_avg_risk}
Suppose that \Cref{assmp:time_varying_kalman_filter} holds for $(m, \eta)$.
For any $H,T \in \N_+$ and $k \geq m$, we have:
\begin{align}
    R_{T,k}(\bm{O}_H; \bm{O}) \leq \frac{1}{2} \min\{Hp, n\} \rho_\eta^{\floor{k/m}-1} \log\left(\frac{1}{1-\rho_\eta}\right), \qquad \rho_\eta := \frac{\eta}{1+\eta}. \label{eq:LDS_avg_risk}
\end{align}
\end{restatable}

We now remark on the implied scaling of $k$
from \Cref{thm:LDS_avg_risk}.
Setting the RHS bound for $R_{T,k}(\bm{O}_H; \bm{O})$ 
from \eqref{eq:LDS_avg_risk} to $\e$
and solving for $k$, we have that:
\begin{align}
    k \geq m \cdot \max\left\{1, 2 + \frac{1}{1-\rho_\eta} \log\left( \frac{\min\{Hp,n\}}{2\e}  \log\left( \frac{1}{1-\rho_\eta} \right) \right) \right\} \implies R_{T,k}(\bm{O}_H; \bm{O}) \leq \e. \label{eq:k_scaling_LDS_direct}
\end{align}
There are a couple of notable points of comparison between the bound on $k$
from \eqref{eq:k_scaling_LDS_direct}
with the bound from \eqref{eq:k_scaling_LDS_HMM_continuous},
which we now remark on; again for this comparison
we assume \eqref{eq:LDS_HMM} is a time-invariant HMM 
to facilitate the discussion:
\begin{enumerate}[label=(\alph*)]
    \item In \eqref{eq:k_scaling_LDS_direct}, the stability/instability of $A$
    is no longer the determining factor of whether or not
    $k = o(T)$ rates are possible. In fact,
    the bound on $k$ from \eqref{eq:k_scaling_LDS_direct} is \emph{completely independent}
    of $T$ irrespective of the spectral radius of $A$. 
    \item The dependence on $\e$ for $k$ in \eqref{eq:k_scaling_LDS_direct} 
    is improved to $k = \Omega( \log(1/\e) )$ as opposed to the $k = \Omega(1/\e)$ scaling from \eqref{eq:k_scaling_LDS_HMM_continuous}.
    More generally, $k = \Omega( \log(1/\e) )$ rates are not obtainable from
    \Cref{thm:HMM_continuous}, and actually do not hold in general 
    from \Cref{thm:lower_bound_worst_case}.

    \item The required context length $k$ in \eqref{eq:k_scaling_LDS_direct}
can be bounded independently of $H$, since $\min\{Hp, n\} \leq n$.
This contrasts with the linear dependence on $H$ in
\eqref{eq:k_scaling_LDS_HMM_continuous}.
Such an $H$-independent bound cannot generally be obtained from
\Cref{thm:HMM_continuous} due to the lower bound from \Cref{thm:lower_bound_worst_case}.

\end{enumerate}

We conclude this section by showing that
uniform observability and controllability suffice
for the regularity assumptions in \Cref{assmp:time_varying_kalman_filter}.
\begin{myprop}[Regularity via uniform observability and controllability]
\label{prop:time_varying_kalman_sufficient_conditions}
Suppose that:
\begin{align*}
    \sup_{t \in \N} \max\{\opnorm{A_t},\opnorm{C_t},\opnorm{\calW_t}, \opnorm{\calV_t} \} < \infty, \qquad \inf_{t \in \N} \lambda_{\min}(\calV_t) > 0,
\end{align*}
and that there exists $m \in \N_+$ such that
the following $m$-step \emph{observability} and \emph{controllability} conditions hold:
\begin{align*}
    \inf_{t \in \N} \lambda_{\min}( \euO_{t,m}^\T \euO_{t,m} ) > 0, \qquad \inf_{t \in \N} \lambda_{\min}( \euC_{t,m} \euC_{t,m}^\T ) > 0.
\end{align*}
Then $\Omega_{t,m}\succ0$ and $\Upsilon_{t,m}\succ0$ for every $t \in \N$, and
\Cref{assmp:time_varying_kalman_filter} holds with $(m, \eta_m)$, where
\begin{align*}
    \eta_m := \sup_{t\in\N}\lambda_{\max}\left(
    \Upsilon_{t,m}^{-1/2}M_{t,m}\Omega_{t,m}^{-1}M_{t,m}^\T
    \Upsilon_{t,m}^{-1/2}\right)<\infty.
\end{align*}
\end{myprop}

\section{Numerical Experiments} \label{sec:experiments}

We empirically investigate the effects of context length, process noise, and action conditioning on prediction and control.\footnote{All code to reproduce our experiments is available at: 
\url{https://github.com/sungje-park/short-context-prediction}}
Specifically, our experiments address several questions: 
(i) What are concrete examples of systems where prediction risk scales sharply with inverse context length, yielding $1/k$ rates (\Cref{sec:experiments:inverse_scaling})?
(ii) Which non-linear systems admit prediction risk rates \emph{faster} than $1/k$, including exponential rates (\Cref{sec:experiments:nonlinear})?
(iii) How does process noise affect prediction risk (\Cref{sec:experiments:process_noise})? 
(iv) How does action conditioning affect open-loop next-action prediction and closed-loop behavior cloning performance (\Cref{sec:experiments:action})?
More details regarding the experiment setup
are given in \Cref{sec:appendix:experiments}.

\subsection{Inverse Context Length Scaling}
\label{sec:experiments:inverse_scaling}

We consider two systems that exhibit inverse context length scaling: a noiseless harmonic oscillator and a particle that drifts radially outward.
This section has two main goals.
The first is to build intuition
regarding when the $1/k$ scaling from \Cref{sec:results:HMMs} is sharp.
The second is to validate our numerical methods (described shortly) for computing average prediction risk in systems where analytical rates are not readily available.
We begin by defining the two systems.\footnote{Our definitions involve both process noise in \eqref{eq:undamped_oscillator} and radial angular noise in \eqref{eq:experiments:radial} that are set to zero in this subsection, but play a key role later in \Cref{sec:experiments:process_noise_exponential} where we investigate the relationship between noise and exponential forgetting.}

\paragraph{Undamped harmonic oscillator.}
We consider an undamped harmonic oscillator \eqref{eq:undamped_oscillator} with no process noise ($\sigma=0$) sampled every quarter period. 
The state is $S_t=(Q_t,V_t) \in \R^2$, with $Q_t$ denoting position and $V_t$ denoting velocity.
At each sampling time, the position $Q_t$ is observed with additive noise:
\begin{equation}\label{eq:undamped_oscillator}
\begin{aligned}
    &S_{t+1}=\mkmat{0&1\\-1&0}S_t+W_t,\quad O_t=\mkmat{1&0}S_t+\varepsilon_t,\\
    &S_0\sim\sfN(0,I_2), \quad W_t\sim\sfN(0,\sigma^2I_2),\quad \varepsilon_t\sim\sfN(0,1).
\end{aligned}
\end{equation}
When $\sigma=0$, observations $O_t$ alternate between noisy measurements of the two initial coordinates $Q_0$ and $V_0$, up to known signs.
Hence, a context of length $k$ contains $k/2$ measurements of each initial coordinate, which yields a $1/k$ scaling of the average prediction risk through a direct computation.

\paragraph{Radially outward-drifting particle.}
Next, we demonstrate inverse scaling behavior on a system with additive process noise where \Cref{thm:HMM_continuous} applies. Specifically, we consider a particle $S_t\in\R^2$ with a fixed rotation and unit outward drift, where observations
provide noisy measurements of the particle's bearing:
\begin{equation}\label{eq:experiments:radial}
\begin{aligned}
    S_{t+1}&=R_{\pi/4+\eta_t}\left(S_t+\frac{S_t}{\|S_t\|}\right)+W_t,
    \qquad O_t=\frac{S_t}{\|S_t\|}+\varepsilon_t, \\
    W_t&\sim\sfN(0,\sigma_{xy}^2I_2),\qquad
    \varepsilon_t\sim\sfN(0,\sigma_{\text{obs}}^2I_2),\qquad
    \eta_t\sim\sfN(0,\tau^2), \\
    S_0&=10(\cos\theta_0,\sin\theta_0),\qquad
    \theta_0\sim\Unif[0,2\pi),
\end{aligned}
\end{equation}
where the process noise and observation noise standard deviations are $\sigma_{xy}=\sigma_\text{obs}=0.1$, and $R_{\pi/4+\eta_{t}} \in \mathrm{SO}(2)$ represents a planar rotation of $\pi/4$ with added angular noise $\eta_t$.
Applying \Cref{thm:HMM_continuous} to this system yields a bound of $O(k^{-1} \log{T})$ on the average prediction risk.

Let $\theta_t$ denote the particle's bearing in radians, defined by
$S_t/\norm{S_t}=(\cos\theta_t,\sin\theta_t)$.
With $\tau=0$, the particle's radius grows as $\norm{S_t} \asymp t$ with high probability, while the process noise $W_t$ retains a fixed variance. Therefore, one can show that the effect of $W_t$ on the bearing decreases with time $t$: for large $\norm{S_t}$,
\begin{align*}
    \Var(\theta_{t+1}-\theta_{t} \bmod 2\pi \mid \norm{S_t} )\approx \frac{\sigma_{xy}^2}{(\norm{S_t}+1)^2}=\frac{0.01}{(\norm{S_t}+1)^2} \asymp \frac{1}{t^2}.
\end{align*}
Therefore after removing the known angular rotation at each step, 
later observations repeatedly measure an approximately fixed but unknown bearing, yielding a $1/k$ risk scaling for $1 \ll k \ll T$.

\paragraph{Computation of the prediction risk.} Let $p_t := \sfP(O_t\mid O_{0:t-1})$ and $p_{t,k} := \sfP(O_t \mid O_{t-k:t-1})$ be the posterior distributions for the full history and last-$k$ history, respectively.
Instead of evaluating the prediction risk \eqref{eq:avg_risk}, for computational efficiency we approximate $R_{T,k}$ using $n=10$ evenly spaced target times $t_j$ as follows:
\begin{align}
    R_{T,k}^{(n)}:=\frac1n\sum_{j=1}^{n}\E\left[\KL{p_{t_j}}{p_{t_j,k}}\right],  \qquad t_j =\left\lfloor T+\frac{(j-1)T}{n-1}+\frac12 \right\rfloor,\,\, j=1,\ldots,n,
    \label{eq:experiments:time_average}
\end{align}
on evaluation horizons $T\in\{150,1000,10000\}$. Note from the definition of $R_{T,k}$ that $T$ represents the time-averaging interval and each trajectory is simulated through $2T$. 

With the target metric \eqref{eq:experiments:time_average} in place, we describe how the metric is computed for both systems.
For the noiseless oscillator, we use  the exact analytical formula for $R_{T,k}^{(n)}$:
\begin{align}
    R_{T,k}^{\text{osc},(n)}
    =\frac{1}{2n}\sum_{j=1}^{n}\log\!\left(
       1+\frac{n_{t_j}-n_k}{(n_k+1)(n_{t_j}+2)}\right),
    \qquad n_\ell:=\floor{\ell/2}, \label{eq:oscillator_risk}
\end{align}
where $n_{t_j}:=\floor{t_j/2}$ and $n_k:=\floor{k/2}$ count measurements of the target coordinates for the full and last-$k$ histories, respectively.

In contrast, for the radial particle we compute $R_{T,k}^{(n)}$ by estimating the posterior distributions using a Rao--Blackwellized particle filter~\cite{doucet2000rao}, which samples radial paths and integrates the bearing distribution over a fixed angular grid.
Specifically, we average over $N=256$ trajectories and the $n=10$ time targets:
\begin{align}
    \hat R_{T,k}^{\text{rad},(n)}\approx\frac{1}{n}\sum_{j=1}^{n}\E
    \left[\KL{\hat p_{t_j}^{\text{RB}}}{\hat p_{t_j,k}^{\text{RB}}}\right]\approx\frac{1}{Nn}\sum_{i=1}^N\sum_{j=1}^{n}
    \left[h(\hat p_{t_j,k}^{\text{RB},(i)})-h(\hat p_{t_j}^{\text{RB},(i)})\right],
    \label{eq:radial_system_risk}
\end{align}
where $\hat p_{t_j}^{\text{RB},(i)}$ and $\hat p_{t_j,k}^{\text{RB},(i)}$ are Rao--Blackwellized PF approximations to the respective posteriors. For exact posteriors, the expected difference of entropy between these two posteriors equals the prediction risk, since the last-\(k\) history is contained in the full history.
Additional details on these computations for both the oscillator and radial problems are described in \Cref{sec:appendix:experiments:population_kl}.

\paragraph{Extended Kalman and particle filtering for estimating prediction risk.} 
The approaches described for computing the prediction risk for the oscillator
in \eqref{eq:oscillator_risk},
and for the radial particle in \eqref{eq:radial_system_risk},
do not readily extend to general non-linear systems: the former utilizes an analytical expression, whereas the latter uses numerical quadrature.
Hence, to set up the calculations for the remainder of the
experimental section, we will also consider prediction
risk estimation 
using the same $N=256$ histories and target times $t_j$,
utilizing both (extended) Kalman filtering and standard particle filtering.
Specifically, we consider the analytical Gaussian KLs of the Kalman filter (KF) in the oscillator system, and an extended Kalman filter (EKF) in the radial particle system. For both systems, we also use a particle filter (PF) to estimate the posterior distributions for computing the prediction risk.
Each last-\(k\) filter is initialized using the unconditional state prior at the start of its observation window and processes only the retained observations. The empirical risk for each filter $F \in \{ \text{KF}, \text{EKF}, \text{PF} \}$ is computed as follows:
\begin{align}\label{eq:filter_risk}
    \hat R_{T,k}^{F,(n)}=\frac{1}{Nn}\sum_{i=1}^N\sum_{j=1}^{n}\KL{q^{F,(i)}_{t_j}}{q^{F,(i)}_{t_j,k}},
\end{align}
where $q^{F,(i)}_{t_j}$ and $q^{F,(i)}_{t_j,k}$ are the filter's full-history and last-$k$ posterior distributions, respectively. Specific details on the KL computation for the KF, EKF and PF are discussed in~\Cref{sec:appendix:experiments:filter_kl}.

\begin{figure}[!bth]
    \centering
    \includegraphics[width=0.9\linewidth]{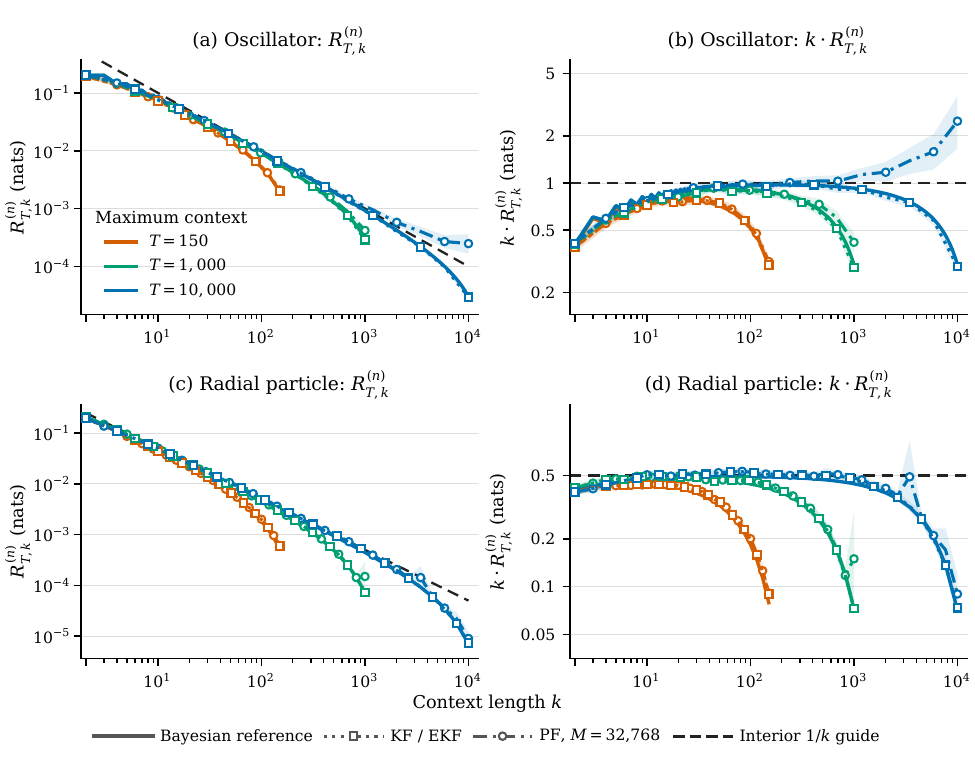}
    \caption{\textbf{Inverse context length prediction risk scaling.}
    \emph{Top:} oscillator system \eqref{eq:undamped_oscillator} without process noise; \emph{Bottom:} radial particle \eqref{eq:experiments:radial} without angular jitter.
    \emph{Left:} KL averaged over ten target times for all curves (cf.~\eqref{eq:experiments:time_average}); estimated curves additionally average over $256$ histories, while the exact oscillator prediction risk is computed analytically. \emph{Right:} $k$ times the averaged KL on the left.
    Solid curves show the exact prediction risk \eqref{eq:oscillator_risk} for the oscillator,
    and the numerical reference \eqref{eq:radial_system_risk} for the radial particle.
    Dotted squares show KF/EKF estimates, and dash-dot circles show PF estimates with $32{,}768$ particles.
    Black dashed lines plot ideal $1/k$ guides, and
    shading illustrates pointwise $95\%$ intervals from 2000 bootstrap resamples of 256 histories.
    }
    \label{fig:inverse_context_scaling}
    \label{fig:oscillator_scaling}
    \label{fig:radial_particle_scaling}
\end{figure}

\paragraph{Results.} In \Cref{fig:inverse_context_scaling}, we compare the predictive KL $R_{T,k}^{(n)}$ and
its compensated form $k \cdot R_{T,k}^{(n)}$ across various context lengths for both systems.
Both the reference and filter KLs exhibit approximate inverse context-length scaling in both systems (i.e., a slope of $-1$ on a log-log plot) over the interior range $1\ll k\ll T$.
Increasing the time horizon $T$ extends the inverse context range where the compensated curves approach the asymptotic constants $1$ for the oscillator and $1/2$ for the radial particle. 
At larger context lengths $k$, the reference curves dip below the guides, but remain positive at $k=T$ since only the earliest time target $t_1$ has coinciding full and truncated histories. All tested filters broadly follow these trends, with the exception of the PF whose numerical approximation errors cause upward deviations in the oscillator tail and local fluctuations in the radial tail cases.

\subsection{Exponential Decay of Prediction Risk in Non-Linear Systems}
\label{sec:experiments:nonlinear}

We next study next observation prediction in several partially observed, non-linear mechanical and control systems.
In \Cref{sec:experiments:nonlinear_exponential}, we find that the \(1/k\) scaling predicted by \Cref{thm:HMM_continuous} is conservative for these systems: prediction risk empirically decays exponentially with context length, consistent with the behavior characterized for time-varying LDS in \Cref{thm:LDS_avg_risk}.
Motivated by these findings, we investigate in \Cref{sec:experiments:gramians} whether the Jacobian linearizations of these systems satisfy the observability and controllability conditions described in \Cref{sec:results:kalman_filter}.
Our numerical results indicate that these conditions hold along sampled trajectories, suggesting that the mechanisms underlying exponential forgetting in linear systems may provide a foundation for explaining the behavior observed in these non-linear examples.

\subsubsection{Dynamics and Evaluation Metrics}

\paragraph{Three-link pendulum.}
We first consider a 6D three-link pendulum with three angles $q\in \R^3$ and angular velocities $\omega=\dot q$, with continuous-time dynamics:
\begin{align*}
    z=\mkmat{q\\\omega},\quad \dot z=f(z)=\mkmat{\omega \\ -M(q)^{-1}[C(q,\omega)\omega + D\omega + g(q)]},
\end{align*}
where $D=0.15I_3$ denotes the damping coefficients, $g(q)=9.81\mkmat{3\sin q_1&2\sin q_2&\sin q_3}^{\T} \in \R^3$ denotes the effects of gravity, and the mass and velocity-coupling matrices $M(q),C(q,\omega)$ are given as
\begin{align*}
    M(q)&=\mkmat{3&2c_{12}&c_{13}\\2c_{12}&2&c_{23}\\c_{13}&c_{23}&1},\quad c_{ij}=\cos(q_i-q_j), \\
    C(q,\omega)&=\mkmat{0&2s_{12}\omega_2&s_{13}\omega_3\\ -2s_{12}\omega_1&0&s_{23}\omega_3\\-s_{13}\omega_1&-s_{23}\omega_2&0},\quad s_{ij}=\sin(q_i-q_j).
\end{align*}
Using the state definition $S_t=z_t$, we write the stochastic discrete-time system as
\begin{equation}\label{eq:experiments:pendulum}
\begin{aligned}
    S_{t+1}&=f_{\mathrm{RK4}}(S_t)+W_t, \quad
    O_t=[I_3\;0]S_t+V_t, \\
    W_t&\sim\sfN(0,\calW), \quad
    V_t\sim\sfN(0,\sigma_{\mathrm{obs}}^2 I_3), \\
    \calW&=\Delta t\,\diag(\sigma_q^2,\sigma_q^2,\sigma_q^2,\sigma_\omega^2,\sigma_\omega^2,\sigma_\omega^2),
\end{aligned}
\end{equation}
where $\sigma_q=0.01$ and $\sigma_\omega=0.15$ denote diffusion amplitudes and $\sigma_{\mathrm{obs}}=0.08$ denotes the observation noise standard deviation. We use unwrapped absolute link angles (in radians) in our state and integrate the pendulum drift using the fourth-order Runge--Kutta integration method $f_{\mathrm{RK4}}$ at $\Delta t = 0.02\,\text{s}$ intervals with $.005\,\text{s}$ substeps, adding Gaussian process noise separately. Initial states $S_{0}$ are sampled independently as $q_0\sim\sfN(0,0.9^2I_3)$ and $\omega_0\sim\sfN(0,1.5^2I_3)$ for the angle and angular velocity, respectively.

\paragraph{Dubins pursuit--evade.} We also consider a 6D Dubins pursuit--evade problem where the evader aims to move in a straight line while the pursuer tries to collide with the evader. The pursuer $p$ and evader $e$ are defined by their position $r\in\R^2$ and heading $\theta\in[-\pi,\pi)$ with continuous single-car dynamics
\begin{align*}
    z = \mkmat{r\\\theta},\quad h(\theta)=\mkmat{\cos \theta\\\sin\theta},\quad \dot z= g(z,\omega;v)=\mkmat{vh(\theta)\\\omega},
\end{align*}
where the angular velocity control satisfies $\abs{\omega}\leq 3\,\text{rad/s}$ and $v=0.75\,\text{m/s}$ represents the fixed vehicle speed. Then, the full 6D stochastic system is given as
\begin{align}
    S_t=\mkmat{z_t^p\\z_t^e},\quad A_t=\mkmat{\omega_t^p\\\omega_t^e},\quad S_{t+1}=S_t+\mkmat{g(z_t^p,\omega_t^p;v_p)\\g(z_t^e,\omega_t^e;v_e)}\Delta t+W_t,\quad O_t=\mkmat{r_t^p \\ r_t^e}+V_t, \label{eq:experiments:dubins}
\end{align}
with process and observation noise given by
\begin{align*}
    W_t&\sim\sfN(0,\calW),\quad \calW = \Delta t \diag(\sigma_{xy}^2,\sigma_{xy}^2,\sigma_{\theta}^2,\sigma_{xy}^2,\sigma_{xy}^2,\sigma_{\theta}^2),\\
    V_t&\sim \sfN(0,\calV),\quad \calV = \sigma_\text{obs}^2I_4,
\end{align*}
where $\sigma_{xy}=0.005$, $\sigma_{\theta}=0.1$, and $\sigma_\text{obs}=0.005$. Unlike the pendulum dynamics, we use first-order Euler discretization with intervals $\Delta t=.02\,\text{s}$ for simplicity.
The discrete update wraps both heading coordinates into $[-\pi,\pi)$ after applying the Euler drift and Gaussian process noise increments.

We deploy a control barrier value function (CBVF)-based full-state expert controller~\cite{choi2021robust} given by the solution to the Hamilton--Jacobi reachability problem~\cite{mitchell2005time}.
Specifically, the evader tracks a nominal path subject to a CBVF safety constraint, while the pursuer minimizes the Hamiltonian over its bounded turn rate. When the derivative of the Hamiltonian with respect to the pursuer's turn rate is small $|\frac{\partial H}{\partial \omega^p}|\leq 10^{-4}$, the objective is nearly insensitive to the pursuer's input, so we instead utilize a proportional line-of-sight steering control as a numerical tie-break.
The controller supplies the input angular velocities bounded by $3\,\text{rad/s}$ for each encounter, which lasts $T=3\,\text{s}$ regardless of capture.

We initialize the vehicles on nominal crossing paths, with the evader initially heading along the positive $x$-axis. Candidate initializations independently sample a nominal crossing $x$-coordinate, crossing time, crossing-angle magnitude, and perpendicular miss offset uniformly from $[-2,2]\,\mathrm{m}$, $[0.4,1.2]\,\mathrm{s}$, $[\pi/3,\pi]$, and $[-0.15,0.15]\,\mathrm{m}$, respectively. This results in a nominal crossing point on the $x$-axis with the miss offset displacing the pursuer perpendicular to its heading. We ensure that all initializations lie within the precomputed expert CBVF grid with initial separation of at least $.3\,\text{m}$ and minimum CBVF value of $.1$.

\paragraph{Evaluation and metrics.} 
Each system is evaluated on $N=64$ independent trajectories of equal length with $n=10$ approximately equally spaced prediction times per trajectory for a total of 640 prediction targets shared across all filters and contexts. We compute the KL risk as in \eqref{eq:filter_risk} but report the interquartile mean (QM) of the trajectory scores, representing the average of the middle $50\%$ of the sorted trajectory risks:
\begin{align}
    \hat R_{T,k}^{F,\text{QM}}&=\text{QM}_{i=1,\dots,N}\left[\frac 1n \sum_{j=1}^n\KL{q_{t_j}^{F,(i)}}{q_{t_j,k}^{F,(i)}}\right]. \label{eq:experiments:risk_QM}
\end{align}
More details on the filters' KL computation and parameters are presented in \Cref{sec:appendix:experiments:filter_kl} and \Cref{sec:appendix:experiments:filter_params}.
In addition, we measure forecast accuracy of the observation $O_{t}$ using the joint negative log-likelihood (NLL) and
root-mean-square error (RMSE):
\begin{align}
    \mathrm{NLL}_{T,k}^{F,\text{QM}}
    &=\text{QM}_{i=1,\dots,N}\left[- \frac{1}{n} \sum_{j=1}^n\log q_{t_j,k}^{F,(i)}(O_{t_j}^{(i)})\right],    \label{eq:experiments:observation_NLL}\\
    \mathrm{RMSE}_{T,k}^{F,\text{QM}}
    &=\sqrt{\text{QM}_{i=1,\dots,N}\!\left[\frac{1}{np} \sum_{j=1}^n
      \|\mu_{t_j,k}^{F,(i)}-O_{t_j}^{(i)}\|_2^2 \right]},
    \label{eq:experiments:observation_accuracy}
\end{align}
where $\mu_{t,k}$ represents the predictive mean and $p$ the observation dimension. We note that the KL measures the sensitivity to reducing the last-$k$ window and is \emph{distinct} from prediction quality, which is instead quantified by NLL and RMSE.
For the KL, NLL, and RMSE metrics, we choose to report the interquartile mean to describe the central trajectory performance while reducing the influence of extreme scores stemming from a few filter failures; arithmetic mean quantities are reported separately in \Cref{sec:appendix:experiments:nonlinear_observation_pred_mean}.

For the Dubins system, due to the non-differentiability issues stemming from the bang-bang feedback control, the implemented filters assume zero-turning dynamics and instead utilize larger position and heading diffusion with standard deviations of $\sigma_{xy} = .01$ and $\sigma_{\theta} = .5$, respectively, to model the uncertainty from unobserved control inputs.
The Dubins filters are reinitialized for each $k$ by inferring the unobserved headings from the first two position observations, whereas for the pendulum we reinitialize by setting the unobserved angular velocity means to zero.
The initialization covariances and additional filter implementation details are specified in \Cref{sec:appendix:experiments:filter_settings}.

\begin{figure}[!tb]
    \centering
    \includegraphics[width=0.9\linewidth]{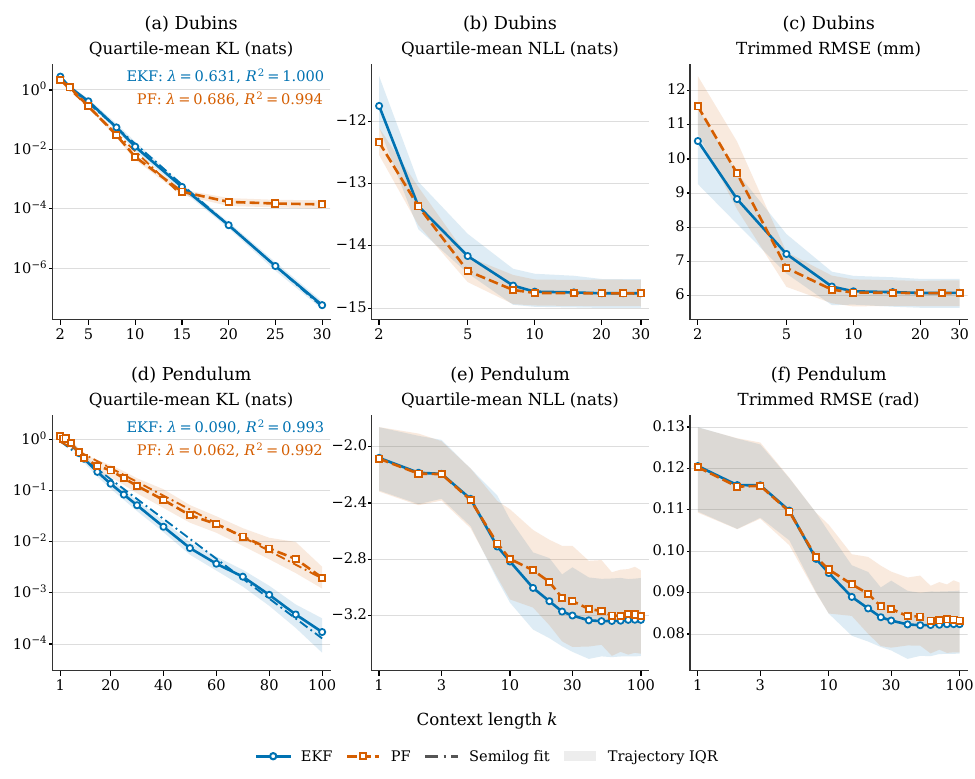}
    \caption{\textbf{Prediction risk, NLL, and RMSE scaling with context length.}
    KL, NLL, and RMSE metrics shown for (\emph{top}) Dubins pursuit--evade \eqref{eq:experiments:dubins} and (\emph{bottom}) three-link pendulum \eqref{eq:experiments:pendulum}.
    The KL and NLL curves show trajectory interquartile means described in \eqref{eq:experiments:risk_QM}
    and \eqref{eq:experiments:observation_NLL}, respectively, and the trimmed RMSE curves show the square root of the interquartile mean trajectory MSE \eqref{eq:experiments:observation_accuracy};
    shading shows interquartile ranges. Each trajectory spans $T=3\,\text{s}$ with Dubins dynamics continuing past capture. 
    Semilog fits use all finite positive KL points, except for Dubins PF, for which the fit is restricted to $k\leq15$ due to the observed PF plateau (cf.~\Cref{sec:appendix:experiments:particle_floor}).}
    \label{fig:nonlinear_observation_prediction}
\end{figure}

\subsubsection{Scaling of Prediction Risk, Likelihood, and RMSE with Context Length}
\label{sec:experiments:nonlinear_exponential}

In \Cref{fig:nonlinear_observation_prediction}, we observe that both systems exhibit approximately exponential decay of prediction risk over the evaluated range of context lengths. The fitted exponential decay rates $R(k)\approx Ce^{-\lambda k}$ on the interquartile mean KL are given as $\lambda=0.631$ (EKF) and $\lambda=0.686$ (PF) for Dubins, and $\lambda=0.090$ and $\lambda=0.062$ for the pendulum; we limit the Dubins PF fit line to $2\leq k\leq 15$, discarding larger context length points which suffer from a PF finite particle plateau which we
describe shortly.
The NLL and RMSE plots in \Cref{fig:nonlinear_observation_prediction} show rapid improvement as $k$ increases, with both metrics eventually saturating, likely at their respective problem dependent noise floors.
The Dubins problem appears to require less context for accurate prediction than the pendulum problem: both metrics plateau around $k=10$ for Dubins, compared to $k=50$ for the pendulum, consistent with the faster exponential decay of prediction risk in the Dubins problem.

We next discuss two computational limitations of the PF estimates shown in \Cref{fig:nonlinear_observation_prediction}.
First, as $k$ increases, the Dubins PF approaches a KL floor which arises from its finite particle representation: two separately initialized PFs given the same context will have a KL divergence approximately equal to this KL floor. While both the Dubins and pendulum cases suffer from the finite particle KL limit, the Dubins curve reaches this floor at much shorter context lengths $k$, making the plateau visible. We discuss this issue further in \Cref{sec:appendix:experiments:particle_floor}.
Next, despite consistent interquartile mean metrics, the pendulum PF has several trajectories with PF instability that lead to high KL outliers at higher $k$ values. \Cref{sec:appendix:experiments:nonlinear_observation_pred_mean} reports the full means instead of interquartile means, illustrating the influence of these outliers on the sample averages.

\subsubsection{Local Observability and Process Noise Controllability}
\label{sec:experiments:gramians}

We examine the local structural properties of the Dubins and pendulum systems to assess whether they exhibit the mechanisms associated with exponential decay of prediction risk in linear Gaussian systems (\Cref{sec:results:kalman_filter}).
As \Cref{prop:time_varying_kalman_sufficient_conditions} establishes uniform observability and controllability as sufficient conditions for exponential convergence,
we linearize the non-linear systems in \Cref{sec:experiments:nonlinear} along nominal noiseless trajectories (i.e., $W_t \equiv 0$), computing $A_t$ and $C_t$ from the Jacobians of the dynamics and observation maps, respectively.
We then track the smallest eigenvalues of the corresponding finite-window observability and controllability Gramians
(cf.~\Cref{def:observability_matrix} and \Cref{def:controllability_matrix}),
evaluating these quantities 
at $m=1,\ldots,30$ for Dubins and $m=1,\ldots,100$ for the pendulum (where $m$ is the index appearing in \Cref{prop:time_varying_kalman_sufficient_conditions})
using the same target indices in \Cref{fig:nonlinear_observation_prediction}.\footnote{For both the Dubins and pendulum systems, the non-degeneracy of the process noise at every time step ensures that the linearized controllability Gramians are uniformly positive definite; nevertheless, we plot their growth as a function of $m$.}
For each of the \(1{,}000\) noiseless nominal trajectories and each window length \(m\), we evaluate the smallest eigenvalue of each Gramian at the ten starting times \(s=t_j-m\), where \(t_j\), \(j=1,\ldots,10\), are the fixed prediction target indices. We first take the minimum over these starting times within each trajectory, then compute the median and 5th--95th percentiles of the resulting \(1{,}000\) minima across trajectories.
For the Dubins dynamics, we compute the state Jacobian while holding the supplied control fixed, so that the linearization does not differentiate through the expert's bang-bang feedback policy.

\begin{figure}[!hbt]
    \centering
    \includegraphics[width=0.9\linewidth]{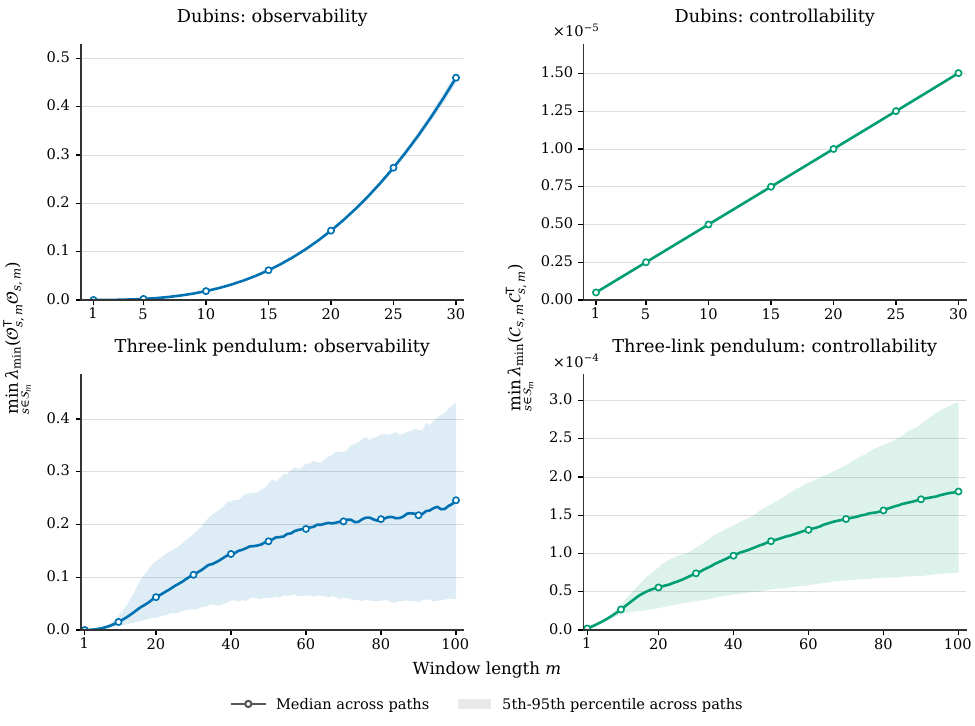}
    \caption{\textbf{Local observability and process noise controllability.}
    \emph{Left}: minimum observability Gramian eigenvalues; \emph{Right}: minimum controllability Gramian eigenvalues.
    For each window length \(m\), we minimize the smallest eigenvalue of each Gramian over the ten sampled starting times within each noiseless nominal path. Curves show the median of these minima across \(1{,}000\) paths; shading shows their 5th--95th percentiles.
    We note that the small absolute scale (i.e., $10^{-4}$--$10^{-5}$) of the controllability matrices is due to the scale of the process noise covariance
    $\calW$ used in both
    the pendulum \eqref{eq:experiments:pendulum}
    and Dubins \eqref{eq:experiments:dubins} systems.
    }
    \label{fig:nonlinear_gramians}
\end{figure}

\paragraph{Results.} In \Cref{fig:nonlinear_gramians}, we plot the median and 5th--95th percentiles of the minimum eigenvalues of both Gramians at various window lengths $m$. We observe that for $m>1$, both systems recover positive 5th-percentile minimum eigenvalues for both the observability and controllability Gramians.
These results provide local diagnostics motivated by the uniform Gramian conditions in \Cref{prop:time_varying_kalman_sufficient_conditions}, which imply the regularity assumption of \Cref{thm:LDS_avg_risk} for establishing exponential rates for prediction risk in linear Gaussian systems. 
As these plots only provide heuristic support for the observed exponential forgetting, non-linear extensions of \Cref{thm:LDS_avg_risk} are an interesting direction of future work.

\subsection{Effects of Process Noise on Prediction Risk}
\label{sec:experiments:process_noise}

We next study how process noise affects the magnitude of prediction risk and its rate of decay with context length.
In \Cref{sec:experiemnts:noise_scaling}, we vary the process noise scaling factor in the pendulum and Dubins systems from \Cref{sec:experiments:nonlinear} to assess how noise magnitude influences prediction risk.
In \Cref{sec:experiments:process_noise_exponential}, we revisit the oscillator and radial particle from \Cref{sec:experiments:inverse_scaling}, and show that adding persistent disturbances changes the decay of prediction risk from inverse context length scaling to exponential decay.

\subsubsection{Noise Scaling for Three-Link Pendulum and Dubins Pursuit--Evade}
\label{sec:experiemnts:noise_scaling}

We start by considering the effect of increasing process noise on the Dubins and pendulum cases by multiplying the process-noise standard deviations by $\gamma\in[10^{-3},10^{3}]$ while keeping observation noise fixed:
\begin{align}
    \calW_{\mathrm{sim}}(\gamma)=\gamma^2\calW_{\mathrm{sim}}, \qquad
    \calW_{\mathrm{pred}}(\gamma)=\gamma^2\calW_{\mathrm{pred}}.
    \label{eq:experiments:noise_scaling}
\end{align}
Here, $\calW_{\mathrm{sim}}$ is the process noise covariance used by the simulator to generate the state trajectories, while $\calW_{\mathrm{pred}}$ is the process noise covariance used by the EKF for filtering and one-step prediction; as discussed in \Cref{sec:experiments:nonlinear}, these covariances differ for the Dubins system as the filters use higher diffusion coefficients to account for the angular control inputs. We replay
each trajectory's recorded $\gamma = 1$ command sequence at every noise level instead of recomputing the commands from the current state. This replay helps stabilize KL computation on the simulated trajectories.

\begin{figure}[!bth]
    \centering
    \includegraphics[width=0.9\linewidth]{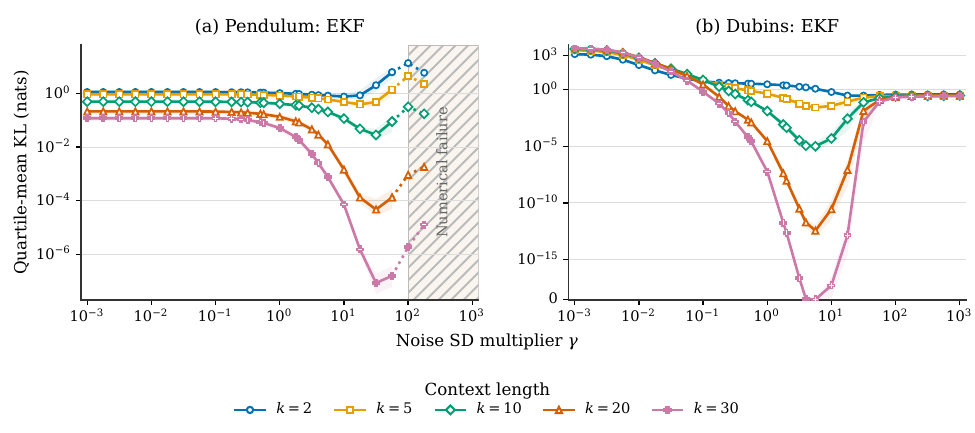}
    \caption{\textbf{Process noise and context sensitivity.} Solid curves show interquartile means, over $64$ test trajectories, of $\KL{q_t^{\mathrm{EKF}}}{q_{t,k}^{\mathrm{EKF}}}$ averaged over ten targets within each trajectory; shading shows the trajectory interquartile ranges. In the hatched pendulum region labeled ``numerical failure'', dotted curves show interquartile means over trajectories with valid scores at all prediction targets and evaluated contexts.
    Dubins replays each trajectory's continued baseline controls for $3\,\mathrm{s}$. The Dubins axis is linear below $10^{-18}$ to display numerical zeros.
}
    \label{fig:nonlinear_process_noise}
\end{figure}

\paragraph{Results.}
In \Cref{fig:nonlinear_process_noise}, we see that increasing process noise significantly reduces context sensitivity with KL decreasing for a lower noise range. However,
the displayed context sensitivity does not monotonically decrease at higher noise levels with the short-window curves approaching similar non-zero values at extreme noise levels for the Dubins case.
The initial decrease in KL suggests that increasing process noise weakens the predictive influence of distant observations, leading to lower KL risk compared to the full-history reference. At extreme noise levels, however, the EKF's local Gaussian approximation may become less reliable and hence additional context may not provide useful information, leading to a persistent difference between forecasts based on length-$k$ windows and full-history forecasts.

We briefly comment on the predictive scaling of \Cref{thm:HMM_continuous} with respect to the noise scale $\gamma$
compared with the actual observed scaling in 
\Cref{fig:nonlinear_process_noise}.
In particular, \Cref{eq:markov_chain_diffeo_scaling} from \Cref{ex:markov_chain_diffeo} predicts that as $\gamma \to 0$ the KL prediction risk will tend to infinity at a logarithmic rate,
and will tend to a constant as $\gamma \to \infty$.
On the other hand, the KL prediction risk in \Cref{fig:nonlinear_process_noise} remains stable as $\gamma \to 0$;
for $\gamma \to \infty$ more study is needed to determine if the observed trends are due to 
EKF approximation errors or actually reflect the true scaling behavior of the prediction risk.

\FloatBarrier

\subsubsection{From Inverse Context Length Scaling to Exponential Rates}
\label{sec:experiments:process_noise_exponential}

Motivated by the observed exponential scaling 
in \Cref{sec:experiments:nonlinear}, we now return to the
two systems considered in \Cref{sec:experiments:inverse_scaling} and study the effects of  
introducing non-zero process noise on the prediction risk: we set $\sigma>0$ for the oscillator \eqref{eq:undamped_oscillator} and angular jitter $\tau>0$ for the radial particle \eqref{eq:experiments:radial}. For this comparison, we show the prediction risk on the $T=150$ evaluation horizon, using the same $n=10$ prediction targets as in \Cref{sec:experiments:inverse_scaling}.

\begin{figure}[!h]
    \centering
    \includegraphics[width=0.9\linewidth]{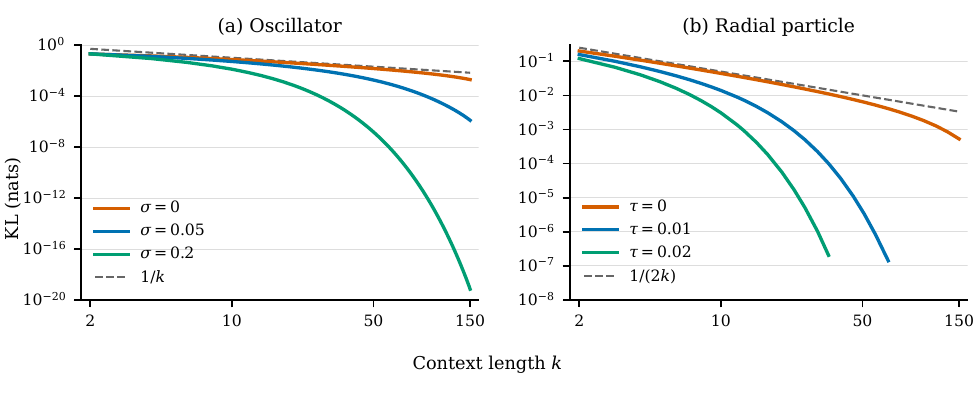}
    \caption[Time-averaged process noise and predictive forgetting.]{{\textbf{Process noise and exponential rates.}
    \emph{Left}: exact KL prediction risk for the oscillator \eqref{eq:undamped_oscillator}; \emph{Right}: numerical KL prediction risk \eqref{eq:radial_system_risk} for the radial particle \eqref{eq:experiments:radial}, for different process noise levels evaluated on $n=10$ common targets in $[150,300]$.
    Shading shows pointwise $95\%$ history-bootstrap intervals over $256$ radial histories.
    }
}
    \label{fig:noise_forgetting}
    \label{fig:radial_particle_forgetting}
    \label{fig:oscillator_noise}
\end{figure}

\paragraph{Process noise in the oscillator.}
In the oscillator case, we observe that for $\sigma>0$, $(A, C)$ is observable and $(A,\sigma I_2)$ is controllable, which satisfies the LDS exponential risk conditions of \Cref{thm:LDS_avg_risk}.
For consistency, we keep the dynamics, observation law, and initial state distributions fixed and vary only the process noise $\sigma\in\{0.05,0.2\}$. We plot the exact prediction risk in \Cref{fig:noise_forgetting}.

\paragraph{Angular jitter in the radial particle.}
For the radial model, the process noise disturbances have a decaying effect on the observed bearings as $t$ increases while the injected angular disturbances $R_{\pi/4+\eta_t}$ remain persistent in the observed direction. 
We plot the numerical reference KL estimate from \Cref{eq:radial_system_risk} for the radial model at various angular process noise levels $\tau\in\{0.01,0.02\}$, while keeping the rest of the system fixed. Note that at longer context lengths $k$, the numerical KL estimate does not provide sufficient resolution and is therefore omitted.

\paragraph{Results.}
In \Cref{fig:noise_forgetting}, persistent process disturbances produce KL prediction risk curves consistent with exponential forgetting.
The added noise in the oscillator system \eqref{eq:undamped_oscillator} changes the observations from repeated noisy observations of the initial condition to observations of a changing quantity, which reduces the information provided by distant observations. This mechanism is supported by \Cref{thm:LDS_avg_risk}, which holds when both observability and controllability are satisfied (\Cref{prop:time_varying_kalman_sufficient_conditions}); while the noiseless system is observable, the added process noise is required for controllability.
Furthermore, while the radial model \eqref{eq:experiments:radial} is not a linear Gaussian system, introducing persistent random rotations produces a similar trend in the KL prediction risk to that observed when adding process noise to the oscillator.

\FloatBarrier
\subsection{Action Conditioning in Next-Action Prediction}
\label{sec:experiments:action}

We now turn our attention to studying the effects of action conditioning on next-action prediction, as discussed in \Cref{sec:results:ctrl_HMMs}.
We first evaluate the benefits of action conditioning on both KL prediction risk and RMSE prediction error in an open-loop setting. Then, we study the extent to which these benefits transfer over to closed-loop control.
We focus our study on the Dubins pursuit--evade system from \Cref{sec:experiments:nonlinear}.
Observation-only models (O) receive the last $k$ noisy positions of both players, while observation-action models (OA) additionally receive $k$ previous control actions.

\paragraph{Smoothed expert policy.} The CBVF expert controller described in \Cref{sec:experiments:nonlinear} is highly sensitive to input states, especially with respect to the input headings; \Cref{sec:appendix:experiments:expert_sensitivity} demonstrates how small changes in the input state lead to large RMSE errors along the evaluated trajectories. 
This sensitivity can make imitation learning from noisy observations difficult.
To address this issue, we instead use a Gaussian heading-averaged expert which averages the original expert's control commands evaluated at headings perturbed with a standard deviation of $8^\circ$. At each state and time, we average over $256$ fixed antithetic Sobol-normal samples to obtain a deterministic policy averaged over nearby headings.
We provide results analogous to those in \Cref{sec:experiments:open_loop_action,sec:experiments:closed_loop_action} for the non-smoothed expert policy in \Cref{sec:appendix:experiments:non_smoothed}.

\paragraph{Dataset generation.}
To obtain expert-labelled examples at states reached under perturbed execution, we inject noise into the expert's control commands during data collection~\cite{laskey2017dart} to generate fourteen trajectories per encounter: two independent noise realizations shared across seven actuator noise levels $\sigma_\text{act}\in\{0,.3,.6,1,2,3,4\}\,\mathrm{rad/s}$.
The actuator noise is modeled via a first-order autoregressive Gaussian process:
\begin{align*}
    \eta_{t+1}=\rho\eta_t + \sqrt{1-\rho^2}\varepsilon_{t+1},\quad \rho =e^{-\Delta t/(.2\,\text{s})},
\end{align*}
where $\varepsilon_{t+1}\sim \sfN(0,\sigma_\text{act}^2)$ represents independent Gaussian noise draws and the correlation time is given as $.2\,\mathrm{s}$. The correlated noise effectively models persistent steering errors, allowing the dataset to include states reached under sustained execution errors.

Prediction targets are defined as the expert's clean commands evaluated at the resulting disturbed states, while OA histories contain the previously executed noisy, clipped controls.
Each trajectory is simulated at $.02\,\text{s}$ intervals until capture or the time horizon $T=3\,\text{s}$.
We use only the recorded action targets with sufficient history for training and evaluation.
In our experiments we use nested training sets of $1{,}024$ and $16{,}384$ encounters, and an evaluation set of $1{,}024$ encounters.

\paragraph{Model architecture.} For the action-prediction model, we use a $128$-unit gated recurrent unit (GRU)~\cite{chung2014empirical} to encode the context and feed this encoding into a second neural network with two autoregressive output heads corresponding to the pursuer and evader action prediction. The relevant context is encoded from a zero GRU state and the resulting encoding is concatenated with the target time.
Each head combines point masses at $257$ grid atoms corresponding to each combination of bang-bang $\pm 3$ control averaged over $256$ samples
with an eight-bin rational-quadratic spline normalizing flow~\cite{durkan2019neural} over the interior of the control input space. To learn the action-prediction distributions, we minimize the joint negative log-likelihood under the factorization
\begin{align}
    q(\omega^e,\omega^p\mid h)=q_e(\omega^e\mid h)q_p(\omega^p\mid h,\omega^e), \label{eq:action_prediction_pursuit_evader_factorization}
\end{align}
where $h$ is the learned context encoding and $\omega^e,\omega^p$ are the evader and pursuer controls, respectively. During training, we minimize the joint NLL loss and the conditional pursuer head is evaluated at the recorded evader target. At deployment, the pursuer integrates over its own predicted evader law so neither role receives the opponent's picked control. The O and OA models are trained separately with one encoder across $k\in\{1,2,3,5,8,10,15,20,25,30\}$ sampled uniformly during training.

\subsubsection{Open-Loop Prediction and Context Sensitivity}\label{sec:experiments:open_loop_action}

We compare models trained on two sets of data, one smaller dataset with $1{,}024$ encounter initializations and one larger dataset with $16{,}384$ encounters. We use the same model architecture on both datasets with approximately $560$k parameters, and all models are evaluated on $1{,}024$ held-out encounters.
The action prediction models require training a recurrent network as well as numerical integration requiring repeated evaluation of the trained models. To keep training and evaluation computationally tractable, we restrict the context lengths to $k\leq 30$ in training and compute KL against the model's $k=30$ reference.
The pursuer marginal distribution is computed by integrating over the predicted evader action in each configuration using deterministic quadrature. Then, we compute the KL risk for both the pursuer and evader as
\begin{align} \label{eq:action_kl}
    R_{T,k}^{(\mathrm{act})}=\frac{1}{N}\sum_{i=1}^N \frac{1}{n_i}\sum_{j=1}^{n_i}\left[\KL{q_{t_j,30}^{(i)}}{q_{t_j,k}^{(i)}}\right],
\end{align}
where $N$ represents all eligible trajectories within the dataset and $n_i$ represents the number of available evaluation points prior to capture per trajectory. We define eligibility as an evaluation point with an available 30-observation history and trajectories with at least one eligible evaluation point. All models and context lengths share eligible targets within each expert dataset.

\begin{figure}[!t]
    \centering
    \includegraphics[width=0.9\linewidth]{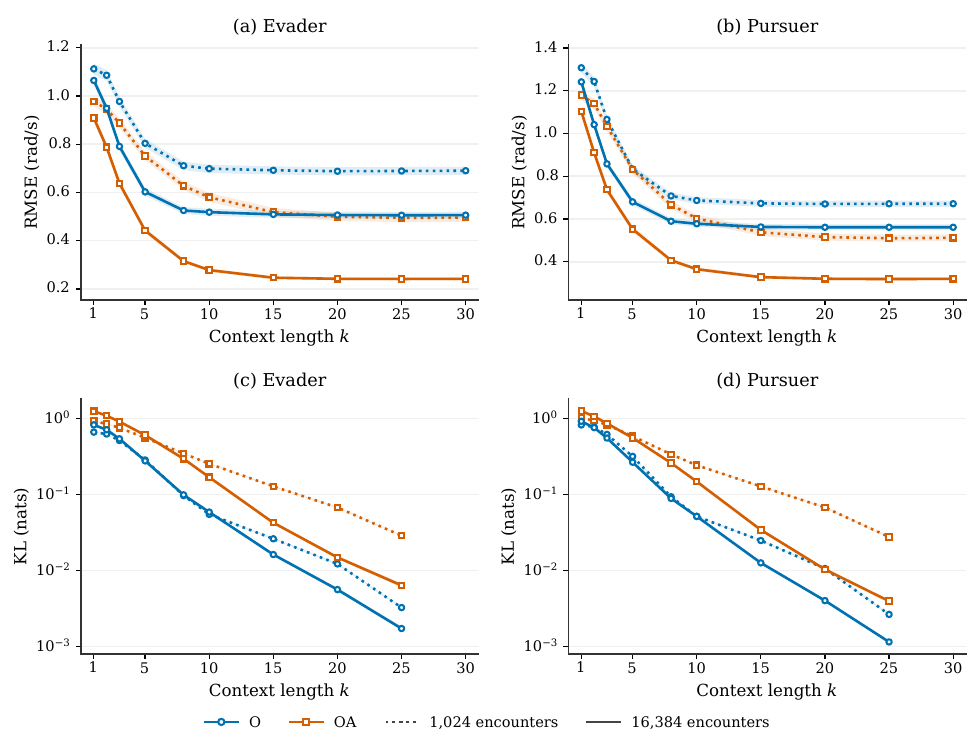}
    \caption{\textbf{Heading-averaged expert: action prediction and context sensitivity.}
    \emph{Top}: marginal-mean action RMSE against the smoothed commands; \emph{Bottom}: $R_{T,k}^{(\mathrm{act})}$ comparing each trained model's last-\(k\) prediction with its own last-\(30\) prediction,
    integrating out the predicted evader action for the pursuer.
    O uses observations only; OA also uses previous executed expert actions.
    Dotted and solid curves use $1{,}024$ and $16{,}384$ training initializations.
    Shading shows pointwise $95\%$ intervals from $2{,}000$
    bootstrap resamples over $1{,}024$ held-out encounters.
    Context length and RMSE use linear axes; KL uses a logarithmic axis.
    Each $k=30$ KL endpoint is zero by construction and is omitted from the logarithmic panels.
    }
    \label{fig:action_prediction}
\end{figure}

\paragraph{Results.} In \Cref{fig:action_prediction}, we observe that action history conditioning improves next-action prediction on expert trajectories for both training dataset sizes, with larger RMSE differences between O and OA models at larger $k$ values. Additionally, the models trained on the larger dataset achieve lower RMSE across all tested cases. In all cases, sensitivity to extra context decreases at larger context lengths with clear saturation in both RMSE and KL. However,
the OA models show higher KL values across all $k<30$ with KL decreasing at higher context lengths compared to the observation-only models. Additionally, OA models show lower mean RMSE in all cases with further improvements at higher $k$ values. In contrast, the observation-only models' RMSE and KL saturate at lower $k$ values. This suggests that OA models benefit from additional context at longer context lengths compared to the observation-only models which are less sensitive to context at higher $k$. We note that since both models utilize different $k=30$ references, the KL only measures the within-method agreement rather than prediction accuracy.
Similar to the observation prediction experiments in \Cref{sec:experiments:nonlinear}, the action prediction models show exponential decay in KL as context length grows 
(i.e., KL curves show approximately linear behavior in the semilog KL plot).
Exponential decay is faster than the inverse context length rate suggested by the upper bound established in \Cref{thm:action_prediction_diffeo};
we leave a more detailed investigation of the mechanisms behind exponential rates for action prediction to future work.

\subsubsection{Behavior Cloning Closed-Loop Performance}\label{sec:experiments:closed_loop_action}

Next, we deploy the large dataset models against the smoothed full-state expert CBVF opponent on $1{,}022$ paired encounters.\footnote{
We filter out two held-out encounters which do not survive the $30$-observation prefix to takeover at $0.58\,\mathrm{s}$.
} 
After $30$ expert-guided observations at $t=0.58\,\text{s}$, we apply the learned controls to the pursuer or the evader and continue the trajectory until capture, defined by a radius of $.25\,\text{m}$, or the terminal time $t=3\,\text{s}$. Both learned controls are estimated using the average of $4{,}096$ draws with the pursuer averaging over the predicted evader action instead of observing it directly. At each control step, we reset the encoder and process only the last $k$ tokens with the OA model receiving both players' previously executed controls, with no added actuator perturbation.

\begin{figure}[!htbp]
    \centering
    \includegraphics[width=0.9\linewidth]{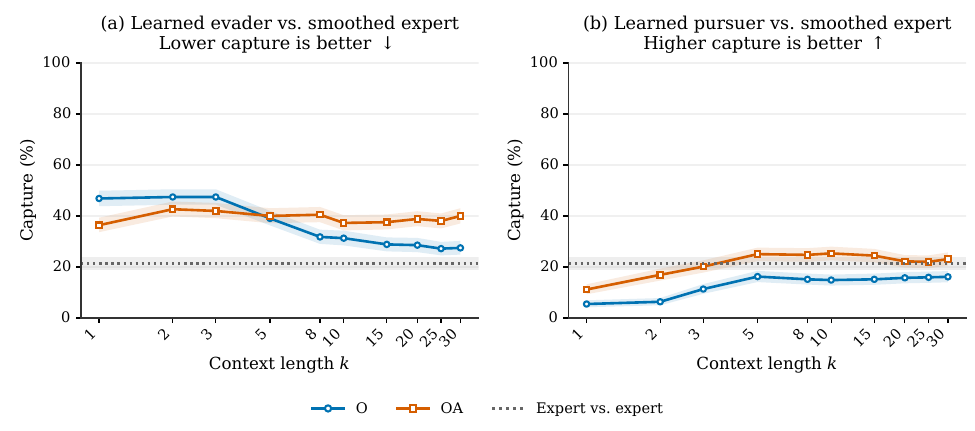}
    \caption{\textbf{Heading-averaged expert: behavior cloning closed-loop capture.}
    Learned evader (panel (a); lower capture is better) or pursuer (panel (b); higher is better), trained on $16{,}384$ initializations, against the corresponding smoothed full-state expert.
    Shading shows pointwise $95\%$ percentile intervals from $2{,}000$ bootstrap resamples of the $1{,}022$ held-out encounters, sampling encounters with replacement.
    For each encounter, all policies and context lengths share the same initial prefix and future process- and observation-noise realizations.
    The dotted gray line and band show the expert vs.\ expert reference, not an optimality bound.
    }
    \label{fig:action_expert_capture}
\end{figure}

In contrast to the RMSE results from \Cref{fig:action_prediction}, longer context does not uniformly improve closed-loop performance against the expert policy. While OA performs better for all context lengths as the pursuer, the observation-only model improves significantly and overtakes OA in evader performance at higher $k$.
Additionally, we observe that increasing $k$ improves OA models at short context lengths but provides no benefit at longer context lengths, where capture rates fluctuate. We hypothesize that at higher context lengths, action conditioning adds extra sensitivity to distribution shifts due to the mismatch between the expert training data and closed-loop rollouts: 
once deployed, the learned policy's controls change subsequent states and observations, and its error can accumulate over the observation window.
We leave a more thorough investigation of the closed-loop behavior to future work.

\FloatBarrier

\section{Conclusion and Future Work}
We studied the predictive cost of discarding the distant past, establishing capacity-based bounds with $H/k$ scaling for continuous-state HMMs and action prediction under suitable process-noise assumptions.
For uniformly observable and controllable time-varying linear Gaussian systems, we showed exponential decay of prediction risk with context length, even when the underlying dynamics are unstable. 
Our action prediction results further identify the importance of retaining past actions, whose omission can lead to non-vanishing truncation risk in the worst case.
Experiments demonstrate the sharpness of inverse context length scaling, while also revealing exponential decay of prediction risk in several non-linear systems.
Our experiments also show that action conditioning improves open-loop action prediction, and that predictive gains can translate into improved closed-loop control performance, though not universally.
This work opens up several future directions of research which we describe below:
\begin{enumerate}[label=(\alph*)]
    \item \emph{Exponential rates for general HMMs:} We
    saw in \Cref{sec:results:kalman_filter} that under uniform observability and controllability assumptions, the prediction risk for time-varying linear systems actually has an exponentially decaying
    risk as a function of the context length $k$, which is a substantial
    improvement over the $1/k$ rates for general HMMs in
    \Cref{sec:results:HMMs}. In our experiments, specifically
    \Cref{sec:experiments:nonlinear}, we see that empirically we often
    observe exponential rates as well. 
    What are the least restrictive non-linear extensions
    of observability and controllability 
    that supply exponential rates for non-linear HMMs?
    
    \item \emph{Capacity bounds beyond observation and action prediction:}
    The results in this paper focus only on predicting future observations and future
    actions in a controlled model.
    However, there are many other useful quantities that one may want to predict
    e.g., cumulative rewards over a future horizon, whether a robot reaches a goal or collides with an obstacle, or some latent system property quantifying the current safety margin.
    Extending our theory to more general prediction problems is an interesting future direction.
    
    \item \emph{Closed-loop benefits of action-conditioned prediction:}
    The action prediction results from
    \Cref{sec:results:ctrl_HMMs} concern open-loop predictions, in that the actions
    being conditioned on are generated by a
    fixed underlying controller, rather than 
    coming from auto-regressive generation by the predictor. 
    While our experimental results in \Cref{sec:experiments:action}
    show that these benefits can translate into improved closed-loop control,
    understanding precisely when such gains transfer (and when they do not), and extending our
    empirical evaluation to more complex visuomotor control tasks,
    remain open directions.
    
    \item \emph{Bias-variance trade-offs with learning, and analyzing state-space models:}
    Our results in \Cref{sec:main_results}
    can be viewed through an \emph{approximation-theoretic} lens, as we study the risk of the \emph{optimal} posterior distribution conditioned on a context length of size $k$.
    Here, the larger the context length $k$ is, the more accurate the optimal posterior is.
    However, in practice the last-$k$ posterior has
    to be learned from data, resulting in a ``bias-variance'' trade-off: the longer the context length $k$ is, the
    less error there is present in the optimal last-$k$ posterior, but the more difficult the learning problem generally becomes. 
    Rigorously studying
    this bias-variance trade-off is an interesting direction for future study. Furthermore, 
    last-$k$ prediction uses the most basic summarization
    strategy of the past, but more sophisticated
    architectures like RNNs and state-space models 
    compress the history through a latent, hidden-state representation. Can similar results be shown
    where the latent dimension plays the role of the
    context length?

\end{enumerate}

\section*{Acknowledgements}
This work was supported by the National Science Foundation
through NSF CPS \#2434460 and NSF GRFP (DGE-1842487), and by an Okawa Foundation grant.
The authors used OpenAI's Codex and Anthropic's Claude Code to assist with identifying relevant literature, editing the manuscript and preparing figures, developing, refining, and verifying the proofs, carrying out routine calculations to instantiate the theoretical results for specific examples, and writing code and parameter tuning for the numerical experiments.

\bibliographystyle{unsrtnat}
\bibliography{references}

\clearpage 
\appendix

\begingroup
\renewcommand{\contentsname}{Contents}
\setcounter{tocdepth}{2}
\tableofcontents
\endgroup
\clearpage

\section{Basic Preliminaries from Information Theory}
\label{sec:appendix:facts}

This section aggregates, for the reader's convenience, a collection of basic preliminaries from information theory which we utilize.
More details can be found in 
the excellent reference by \citet{polyanskiy2025information}.

\begin{myfact}[Monotonicity of MI under augmentation]
\label{fact:MI_monotonicity}
We have that:
\begin{align*}
    I(A ; B \mid C) \leq I(A, D ; B \mid C).
\end{align*}
\end{myfact}

\begin{myfact}[Chain rule inequality]
\label{fact:uncondition_upper_bound}
We have that
\begin{align*}
    I(Z; A \mid B, C) \leq I(Z; (A, B) \mid C).
\end{align*}
\end{myfact}

\begin{myfact}[{Weak union~\citep[see e.g.,][Eq.~(2.9)]{koller2009probabilistic}}]
\label{fact:weak_union}
We have that:
\begin{align*}
    A \perp (B, D) \mid C \implies A \perp B \mid (C, D).
\end{align*}
\end{myfact}

\begin{myfact}[{Data processing inequality~\citep[see e.g.,][Theorem 3.7]{polyanskiy2025information}}]
\label{fact:data_processing_inequality}
Suppose random variables $(A, B, C)$ form a Markov chain
$A \to B \to C$ (i.e., $A \perp C \mid B$).
Then
\begin{align*}
    I(A; C) \leq I(A; B).
\end{align*}
More generally, if $(A, B, C)$ form a Markov chain conditional
on a random variable $D$ (i.e., $A \perp C \mid (B, D)$), then we have:
\begin{align*}
    I(A; C \mid D) \leq I(A; B \mid D).
\end{align*}
\end{myfact}

\begin{myfact}[{Gaussian is maximum entropy~\citep[see e.g.,][Theorem 2.8]{polyanskiy2025information}}]
\label{fact:gaussian_maximum_entropy}
Let $X \in \R^q$ be a random variable 
satisfying $\E \norm{X}^2 < \infty$ and $\Law(X) \ll \mu_q$.
We have that:
\begin{align*}
    h(X) \leq \frac{1}{2} \log((2\pi e)^q \cdot \det \Cov(X) ).
\end{align*}
\end{myfact}

\begin{myfact}
\label{fact:convolution_lower_bound_diffeo}
Let $(X, Y, f)$ be a regular diffeomorphism channel (cf.~\Cref{def:diffeo_channel}).
The following conditions hold: 
(i) $\Law(f(X, Y)) \ll \mu_q$ 
and (ii) $h(f(X, Y))$ is finite.
\end{myfact}
\begin{proof}
Let $Z:=f(X,Y)$ and let $U$ be the open set in \Cref{def:diffeo_channel}.
For a Borel set $A\subseteq\R^q$, define the probability kernel
\begin{align*}
    K(x,A):=\int_U \ind\{f(x,y)\in A\}\,\Law(Y)(\rmd y).
\end{align*}
Joint measurability of $f$ implies that $x\mapsto K(x,A)$ is measurable,
and independence gives
$\Law(X,Z)(B\times A)=\int_B K(x,A)\,\Law(X)(\rmd x)$
for every measurable $B\subseteq\sfX$.

For (i), fix a Borel set $N\subseteq\R^q$ with $\mu_q(N)=0$.
Fix an $x$ such that $f_x(y) := f(x, y)$ is a $C^1$-diffeomorphism onto $f_x(U)$.
Since $f_x^{-1}$ is $C^1$,
it is locally Lipschitz and therefore maps Lebesgue-null sets to Lebesgue-null sets,
and therefore $f_x^{-1}( N )$ is also a null set.
Since $\Law(Y) \ll \mu_q$, we then have:
\begin{align*}
    K(x, N ) = \int_U \ind\{ f_x(y) \in N \} \,\Law(Y)(\rmd y) 
    = \int_U \ind\{ y \in f_x^{-1}(N) \} \,\Law(Y)(\rmd y) = 0.
\end{align*}
Hence $K(x, N) = 0$ for $\Law(X)$-a.e.\ $x$, and therefore
$\Pr(Z\in N)=\int K(x,N)\,\Law(X)(\rmd x)=0$,
proving (i).

For (ii), the preceding argument gives $K(x,\cdot)\ll\mu_q$ for $\Law(X)$-a.e.\ $x$;
by Tonelli's lemma this yields
$\Law(X,Z)\ll\Law(X)\otimes\mu_q$.
Let $r(x, z)$, $p(y)$, and $\nu(z)$
denote the Radon--Nikodym derivatives 
$\frac{ \rmd \Law(X, Z) }{ \rmd (\Law(X)\otimes\mu_q) }$,
$\frac{\rmd \Law(Y)}{\rmd \mu_q}$, and
$\frac{\rmd \Law(Z)}{\rmd \mu_q}$.
By disintegration~\cite[see e.g.,][Ch.~5, Sec.~4]{pollard2001},
we have that $r_x(z) := r(x, z)$ is the density of
$K(x, \cdot)$ for a.e.\ $x$, and also
$\nu(z) = \E_{X}[r_X(z)]$ for a.e.\ $z$.
Furthermore, for a.e.\ $x$,
the change of variables formula gives:
\begin{align*}
    r_x(f_x(y))J_f(x,y)=p(y)
    \quad\text{for }\mu_q\text{-a.e. }y\in U.
\end{align*}
With this setup, we proceed as follows. The function $\psi(u):=[u\log u]_+$, with $\psi(0):=0$,
is nonnegative and convex on $[0,\infty)$.
Jensen's inequality and Tonelli's lemma therefore yield:
\begin{align*}
    \int_{\R^q} [\nu(z)\log \nu(z)]_+\,\mu_q(\rmd z)
    &\leq \E_X\int_{\R^q} [r_X(z)\log r_X(z)]_+\,\mu_q(\rmd z) \\
    &=\E_X\int_U p(y)\left[\log\frac{p(y)}{J_f(X,y)}\right]_+\,\mu_q(\rmd y) \\
    &\leq \int_U [p(y)\log p(y)]_+\,\mu_q(\rmd y)
      +\E[[-\log J_f(X,Y)]_+] <\infty.
\end{align*}
The equality uses that $r_X$ vanishes a.e.\ outside $f_X(U)$ and
change of variables: $z=f_X(y)$ with $y\in U$,
and integrands with $p(y)=0$ are interpreted as zero.
The last line is finite because $h(Y)$ is finite
from condition (a) of \Cref{def:diffeo_channel},
and
$\E[\log^+(1/J_f(X,Y))]<\infty$ by condition (c) in \Cref{def:diffeo_channel}.
Thus the positive part of $\nu\log \nu$ is integrable, so
$h(Z)=-\int \nu\log \nu\,\rmd\mu_q$ is well defined and belongs to
$(-\infty,\infty]$.
Finally, condition (d) in \Cref{def:diffeo_channel} gives
$\E\norm{Z}^2<\infty$; together with $\Law(Z)\ll\mu_q$, this implies that $\Cov(Z)$ is finite
and positive definite (\Cref{fact:differential_entropy_to_KL}). The Gaussian maximum-entropy bound
(\Cref{fact:gaussian_maximum_entropy}) therefore yields $h(Z)\leq \frac{1}{2}\log\big((2\pi e)^q\det\Cov(Z)\big)<\infty$ which proves (ii).
\end{proof}

\begin{myfact}
\label{fact:differential_entropy_to_KL}
Suppose $Y \in \R^q$ satisfies $\Law(Y) \ll \mu_q$ and $\E\norm{Y}^2 < \infty$. Then
$\Cov(Y)$ is invertible.
If we further assume that $h(Y)$ is finite,
then the negentropy $\Delta_g(Y)$ is finite, and satisfies the identity:
\begin{align*}
    \Delta_g(Y) = h(\sfN(0, \Cov(Y))) - h(Y).
\end{align*}
\end{myfact}
\begin{proof}
Write $m:=\E[Y]$ and $\Sigma:=\Cov(Y)$, which are finite by the second-moment assumption.
If $\Sigma$ were singular, there would be a nonzero $v\in\R^q$ with
$\Var(v^\T Y)=v^\T\Sigma v=0$.
Then $v^\T Y=v^\T m$ almost surely, contradicting absolute continuity since this affine hyperplane has Lebesgue measure zero.
Thus $\Sigma$ is positive definite.

Let $p$ be a density of $Y$, and let $\gamma$ be the density of $\sfN(m,\Sigma)$.
Since $\gamma$ is strictly positive, $\Law(Y)\ll\sfN(m,\Sigma)$.
Moreover,
\begin{align*}
    -\log\gamma(y)
    =\frac q2\log(2\pi)+\frac12\log\det\Sigma
      +\frac12(y-m)^\T\Sigma^{-1}(y-m).
\end{align*}
The second-moment assumption implies $\E[|\log\gamma(Y)|]<\infty$, and
$h(Y)\in\R$ implies $\E[|\log p(Y)|]<\infty$.
We may therefore expand the KL divergence as
\begin{align*}
    \Delta_g(Y)
    &=\E\left[\log\frac{p(Y)}{\gamma(Y)}\right]\\
    &=-h(Y)+\frac q2\log(2\pi)+\frac12\log\det\Sigma
      +\frac12\E[(Y-m)^\T\Sigma^{-1}(Y-m)]\\
    &=-h(Y)+\frac12\log\big((2\pi e)^q\det\Sigma\big) && \text{[since $\E[(Y-m)^\T\Sigma^{-1}(Y-m)] = q$]} \\
    &=h(\sfN(0,\Sigma))-h(Y).
\end{align*}
Both entropies in the last line are finite, which also proves $\Delta_g(Y)<\infty$.
\end{proof}

\begin{myfact}
\label{fact:capacity_under_invertible_linear_transform}
Let $S, W \in \R^q$ be such that
both $\E\norm{S}^2$, $\E\norm{W}^2$ are finite and
$\Cov(S)$ and $\Cov(W)$ are invertible, and suppose that $\Law(W)\ll\mu_q$.
Let $B \in \R^{q \times q}$ be an invertible matrix. Then:
\begin{align*}
    \calC(S; B W) = \calC(S; W) - \log\abs{\det B}.
\end{align*}
\end{myfact}
\begin{proof}
Let $G\sim\sfN(\E[W],\Cov(W))$.
Then $BG$ is Gaussian with the same mean and covariance as $BW$.
Invariance of KL divergence under the invertible change of variables
$w\mapsto Bw$ gives
\begin{align*}
    \Delta_g(BW)
    =\KL{\Law(BW)}{\Law(BG)}
    =\KL{\Law(W)}{\Law(G)}
    =\Delta_g(W).
\end{align*}
Moreover, $\Cov(BW)=B\Cov(W)B^\T$, so
$\det\Cov(BW)=|\det B|^2\det\Cov(W)$.
Substituting these identities into the definition of $\calC$ yields
\begin{align*}
    \calC(S;BW)
    &=\frac12\log\left(\frac{\det\Cov(S)}{\det\Cov(BW)}\right)+\Delta_g(BW)\\
    &=\frac12\log\left(\frac{\det\Cov(S)}{\det\Cov(W)}\right)
      -\log|\det B|+\Delta_g(W)\\
    &=\calC(S;W)-\log|\det B|.
\end{align*}
\end{proof}

\section{Relation to Blackwell and Dubins' Merging Theorem}
\label{sec:blackwell_dubins}

In this section, we discuss the relationship of our analysis to a classic \emph{merging-of-opinions}  result
from \citet{blackwell1962merging}.
To set the stage,
let $\bm Y$ take values in a standard Borel space, and consider prediction
of the next $H$ observations, with
$\bm Y_H:=\{Y_{t+1:t+H}\}_{t\in\N}$. 
Let us define a TV-distance variant of $R_{T,k}$:
\begin{align}
    \bar{R}_{T,k}(\bm Y_H;\bm Y)
    :=\frac1T\sum_{t=k}^{T+k-1}\E_{Y_{0:t}}\left[\tvnorm{\sfP(Y_{t+1:t+H}\mid Y_{0:t}) - \sfP(Y_{t+1:t+H}\mid Y_{t-k+1:t})}^2\right]. \label{eq:avg_risk_tv}
\end{align}
Note by Pinsker's inequality
we have $\bar{R}_{T,k}(\bm{Y}_H; \bm{Y}) \leq \frac{1}{2} R_{T,k}(\bm{Y}_H; \bm{Y})$,
so \eqref{eq:avg_risk_tv}
is actually a \emph{lower bound} on the prediction risk we study in \eqref{eq:avg_risk}.
Nevertheless, we consider
\eqref{eq:avg_risk_tv} here
as it more naturally connects 
to the
existing literature.

\paragraph{Two laws updated by the same observations.}
Fix $s \in \N$, and define the 
following prior distributions:
\begin{align}
    \mathsf M_s({y_{0:s-1}}):=\Law(Y_{s:\infty}\mid Y_{0:s-1}=y_{0:s-1}),
    \quad \mathsf N_s:=\Law(Y_{s:\infty}).
    \label{eq:bd_suffix_laws}
\end{align}
Now for $0 \leq s \leq t$,
regular
conditional distributions give, for $\Law(Y_{0:t})$-almost every
$y_{0:t}$,
\begin{align}
    \Law^{\mathsf M_s(y_{0:s-1})}(Y_{t+1:t+H}\mid Y_{s:t}=y_{s:t})
    &=\Law(Y_{t+1:t+H}\mid Y_{0:t}=y_{0:t}),\nonumber\\
    \Law^{\mathsf N_s}(Y_{t+1:t+H}\mid Y_{s:t}=y_{s:t})
    &=\Law(Y_{t+1:t+H}\mid Y_{s:t}=y_{s:t}).
    \label{eq:bd_predictor_representation}
\end{align}
Hence, 
\begin{align*}
    &\E_{Y_{0:t}}\left[\tvnorm{\sfP(Y_{t+1:t+H}\mid Y_{0:t}) - \sfP(Y_{t+1:t+H}\mid Y_{t-k+1:t})}^2\right] \\
    &= \E_{Y_{0:t}}\left[\tvnorm{ \Law^{\mathsf{M}_{t-k+1}(Y_{0:t-k})}(Y_{t+1:t+H}\mid Y_{t-k+1:t}) - \Law^{\mathsf{N}_{t-k+1}}(Y_{t+1:t+H}\mid Y_{t-k+1:t} ) }^2 \right].
\end{align*}
Now, the Blackwell-Dubins' classic result~\cite{blackwell1962merging,vanhandel2010nonlinear} states that for each fixed $s \in \N_+$,
if
$\mathsf{M}_s(y_{0:s-1}) \ll \mathsf{N}_s$
for $\Law(Y_{0:s-1})$-almost every $y_{0:s-1}$, then the following \emph{observation merging} behavior occurs.
Specifically, defining the quantity $D_s(k)$ as:
\begin{align}
    D_s(k):=\E_{Y_{0:s+k-1}}\left[
    \tvnorm{
        \Law^{\mathsf M_s(Y_{0:s-1})}(Y_{s+k:s+k+H-1}\mid Y_{s:s+k-1})-\Law^{\mathsf N_s}(Y_{s+k:s+k+H-1}\mid Y_{s:s+k-1})
    }^2\right],
    \label{eq:blackwell_dubins_convergence_def}
\end{align}
we have the convergence result 
$\lim_{k\to\infty}D_s(k) = 0$.
Actually, since we only consider the posterior predictive distribution over the next $H$ observations, the notion of \emph{weak merging} from
\citet{kalai1994merging} is applicable here as well, although the convergence in \citep{kalai1994merging} remains asymptotic.

\paragraph{Insufficiency for controlling the prediction risk \eqref{eq:avg_risk_tv}.}

Using the definition of $D_s(k)$ from \eqref{eq:blackwell_dubins_convergence_def}, we can write the average prediction risk \eqref{eq:avg_risk_tv} as:
\begin{align*}
    \bar{R}_{T,k}(\bm{Y}_H; \bm{Y})
    = \frac{1}{T} \sum_{t=k}^{T+k-1} D_{t-k+1}(k)
    = \frac{1}{T} \sum_{s=1}^{T} D_s(k).
\end{align*}
If $T$ is fixed and the domination assumption
$\mathsf{M}_s(y_{0:s-1}) \ll \sfN_s$ for $\Law(Y_{0:s-1})$-a.e.\ $y_{0:s-1}$ holds for all $s \in \N_+$,
then since there are only finitely many terms,
\begin{align}
    \lim_{k\to\infty}\bar R_{T,k}(\bm Y_H;\bm Y)
    =\frac1T\sum_{s=1}^{T}\lim_{k\to\infty}D_s(k)=0. \label{eq:blackwell_dubins_limit_fixed_T}
\end{align}
However, there are several important limitations regarding this style of argument.
In \eqref{eq:blackwell_dubins_limit_fixed_T}, we assume that $T$ is held \emph{fixed} as $k \to \infty$.
This is problematic as 
it does not provide any way to show, even asymptotically as $T \to \infty$, that $k = o(T)$ suffices. 
One way to study this would be to allow $T = T(k)$ for some $T(k) \to \infty$ as $k \to \infty$ to vary the
evaluation horizon $T$ to grow with $k$.
However, taking the limit
$\lim_{k \to \infty} \bar{R}_{T(k), k}(\bm{Y}_H; \bm{Y})$ is in general not covered by
Blackwell and Dubins, as the 
number of prior distributions to apply the result to grows as a function of $k$;
we would need a stronger uniform convergence result such as $\sup_{s\in \N_+}D_s(k) \to 0$, or to control the average directly (as in our information-theoretic arguments).
One path to addressing these issues is through the lens
 of \emph{quantitative} filter stability results, which we address next.

\section{Relation to Existing Quantitative Filter Stability Results}
\label{sec:filter_stability}

We consider a time-homogeneous HMM with state space $\sfS \subseteq \R^n$,
observation space $\sfO \subseteq \R^p$, transition kernel $K(s, \rmd s')$, and
observation kernel $G(s, \rmd o)$. 
For an initial law $\rho$ of $S_0$, write $\sfP^\rho$ for the joint law and let
\begin{align}
    \pi_t^\rho := \Law^\rho(S_t \mid O_{0:t}),
    \quad
    \pi_{t-}^\rho := \Law^\rho(S_t \mid O_{0:t-1})
\end{align}
denote the filter and predictor at time $t$, respectively
(the dependence of $\pi_t^\rho$ and $\pi_{t-}^\rho$ on
the observed $O_{0:t}$ is suppressed in the notation).
We note the following relationship between
observation, predictor, and filter stability.
Suppose observations are generated by $\sfP^\mu$ for $\mu$ the initial law over $S_0$. Then 
by the data-processing inequality
for any $\nu$ over $S_0$ satisfying $\mu \ll \nu$, the following inequalities
hold $\sfP^\mu$-a.s.:
\begin{align}
    \tvnorm{ \Law^\mu( O_{t+1:\infty} \mid O_{0:t} ) - \Law^\nu( O_{t+1:\infty} \mid O_{0:t} ) } \leq \tvnorm{ \pi^\mu_{(t+1)-} - \pi^\nu_{(t+1)-} } 
    \leq \tvnorm{ \pi^\mu_t - \pi^\nu_t }. \label{eq:filter_stability_sufficient}
\end{align}
Hence \eqref{eq:filter_stability_sufficient} 
shows that in the HMM setting, 
one path towards controlling the $D_s(k)$ terms
in \eqref{eq:blackwell_dubins_convergence_def}
is by utilizing \emph{quantitative} results on filter stability.
While there is a vast literature on the general problem of
non-linear predictor and filter stability~\cite[see e.g.][]{atar1997exponential,chigansky2004stability,vanhandel2008informative,vanhandel2009uniform,vanhandel2009observability,vanhandel2010nonlinear,chigansky2011intrinsic,mcdonald2024stochastic},
results that provide quantitative rates, especially
for HMMs with continuous state-space Markov chains, 
are much sparser. Here, we review a few of the existing
results in the literature in this regard.

\subsection{Review of Existing Results in Literature}
\label{sec:filter_stability:existing_results}

\paragraph{Localization by observations~\cite{douc2010forgetting}.}
\citep{douc2010forgetting} provides a set of sufficient conditions to ensure
exponential filter stability.
To illustrate the main requirements in \cite{douc2010forgetting}, we consider a particular HMM instance of the form
$S_{t+1}=f(S_t)+W_t$
and $O_t=h(S_t)+V_t$,
where $W_t \sim \sfN(0, I_n)$,
$V_t \sim \sfN(0, I_p)$, and all noises
$W_t, V_t$ are mutually independent of each other and $S_0$.
We emphasize that the results of
\cite{douc2010forgetting} apply to broader
classes of non-linear state-space model HMMs,
but our goal here is to present a simple enough example to capture the key assumptions.
Under the described HMM, the
three key assumptions are 
(i) $f \in \mathrm{Lip}_L$,
(ii) $h$ is uniformly continuous and surjective, and
(iii) $h$ satisfies:
\begin{align}
    \norm{s - s'} \leq b_0 + b \norm{h(s) - h(s')}, \quad \text{for all } s,s' \in \R^n. \label{eq:observation_localization}
\end{align}
Condition~\eqref{eq:observation_localization} allows non-injective observations,
but bounds the diameter of each fiber of $h$ by $b_0$.
Under these assumptions, specializing \citep[Prop.~9]{douc2010forgetting}
gives exponential filter stability for any initial distribution $\mu$ satisfying
$\int_{\R^n} \exp(\lambda\norm{s}^2)\,\mu(\rmd s)<\infty$
for some $\lambda>0$, and any fixed measure $\nu$:
\begin{align}
    \limsup_{t\to\infty}\frac1t
    \log \E^\mu\|\pi_t^\mu-\pi_t^\nu\|_{\mathrm{TV}}<0. \label{eq:exponential_filter_stability_douc}
\end{align}

Although \eqref{eq:exponential_filter_stability_douc} states an asymptotic rate, its proof via  \citep[Thm.~6, Eq.~(31)]{douc2010forgetting} also yields a
non-asymptotic bound: under the preceding assumptions, there exist
$C=C(f,h,\mu,\nu)<\infty$ and $\rho=\rho(f,h,\mu,\nu)>0$ such that
\begin{align}
    \E^\mu\|\pi_t^\mu-\pi_t^\nu\|_{\mathrm{TV}}
    \leq C\exp(-\rho t), \qquad t\geq 0.
    \label{eq:localization_filter_stability_nonasymptotic}
\end{align}
However, the explicit dependencies of $(C, \rho)$ on
$(\mu, \nu)$ are not given in \citep{douc2010forgetting}, 
which would be a crucial step in establishing 
uniform rates over time-varying priors.

\paragraph{Doeblin minorization and mixing-based conditions~\cite{legland2004stability}.}
The classical Doeblin minorization condition requires a probability measure
$\lambda$ and $\varepsilon\in(0,1)$ such that
\begin{align}
    K(s,A)\geq\varepsilon \lambda(A),
    \quad s\in\sfS,\,\, A\in\mathcal B(\sfS),
    \label{eq:classical_filter_mixing}
\end{align}
and gives each transition a common component of mass $\varepsilon$.
This lower bound alone yields exponential filter stability in expected KL
divergence through an elementary argument.
Indeed, the residual kernel
$\widetilde K(s,A):=(K(s,A)-\varepsilon \lambda(A))/(1-\varepsilon)$
is a probability kernel by minorization, and
$K(s,\cdot)=\varepsilon \lambda(\cdot)+(1-\varepsilon)\widetilde K(s,\cdot)$.
Joint convexity of KL divergence and ordinary data processing then give,
respectively,
\begin{align}
    \KL{pK}{qK}
    \leq(1-\varepsilon)\KL{p\widetilde K}{q\widetilde K}
    \leq(1-\varepsilon)\KL{p}{q}.
    \label{eq:minorization_kl_sdpi}
\end{align}
The KL chain rule also implies that a common observation update cannot
increase KL divergence in expectation under the true observation law.
Applying these two facts conditionally on the observation history, and
iterating from the initial observation update, yields
\begin{align}
    \E^\mu\!\left[\KL{\pi_t^\mu}{\pi_t^\nu}\right]
    \leq(1-\varepsilon)^t\KL{\mu}{\nu},
    \qquad t\geq0,
    \label{eq:classical_mixing_filter_stability}
\end{align}
provided $\KL{\mu}{\nu}<\infty$.
This argument is related to classical two-sided mixing assumptions used to obtain
pathwise TV bounds~\cite[see e.g.][]{legland2004stability}.

\paragraph{Contraction of Dobrushin's coefficients~\cite{mcdonald2020exponential}.}
Consider the time-homogeneous HMM above, with Polish state and observation
spaces. For a Markov kernel $Q(x, \rmd z)$ from $\mathsf X$ to $\mathsf Z$, define
its Dobrushin overlap coefficient by
\begin{align}
    \delta(Q):=1-\sup_{x,x'\in\mathsf X}\sup_{A\in\mathcal B(\mathsf Z)}
    |Q(x,A)-Q(x',A)|.
    \label{eq:dobrushin_overlap_coefficient}
\end{align}
Larger $\delta(Q)$ means greater overlap between transition laws;
$1-\delta(Q)$ is the corresponding TV contraction coefficient.
Assume $\mu\ll\nu$, and that the observation kernel is dominated:
$G(s,\rmd o)=g(s,o)\lambda(\rmd o)$ for a common probability measure
$\lambda$ and a measurable density $g$. If
\begin{align}
    \alpha:=(1-\delta(K))(2-\delta(G))<1,
    \label{eq:dobrushin_filter_contraction_condition}
\end{align}
then \citep[Cor.~3.7]{mcdonald2020exponential} gives
\begin{align}
    \E^\mu\tvnorm{\pi_t^\mu-\pi_t^\nu}
    \leq (2-\delta(G))\alpha^t\tvnorm{\mu-\nu},
    \qquad t\geq0.
    \label{eq:dobrushin_filter_stability}
\end{align}

\paragraph{Conditional Poincar\'e inequalities~\cite{kim2024variance}.}
We briefly discuss work that also studies continuous-time HMMs.
Consider the continuous-time SDE:\footnote{
The process $Z_t$ records an accumulated noisy signal:
$Z_t-Z_0=\int_0^t h(X_s)\,\rmd s+R^{1/2}V_t$.
To relate this to the earlier observation model $O_k=h(S_k)+V_k$,
fix a sampling interval $\Delta>0$ and consider the normalized increments
\begin{align*}
    O_k^{(\Delta)}
    :=\frac{Z_{(k+1)\Delta}-Z_{k\Delta}}{\Delta}
    =\frac1\Delta\int_{k\Delta}^{(k+1)\Delta}h(X_s)\,\rmd s
      +\xi_k,
    \quad
    \xi_k{\sim}\sfN(0,R/\Delta).
\end{align*}
The noises $\xi_k$ are independent across time and of the signal $X$.
When $h(X_s)$ varies little within each interval, the integral average
is approximately $h(X_{k\Delta})$, giving the earlier observation form
with $S_k=X_{k\Delta}$ and measurement-noise covariance $R/\Delta$.
}
\begin{align*}
    \rmd X_t &= f(X_t) \rmd t + Q^{1/2} \rmd W_t, \\
    \rmd Z_t &= h(X_t) \rmd t + R^{1/2} \rmd V_t,
\end{align*}
where $Q\succeq0$, $R\succ0$, and the Brownian motions $(W_t), (V_t)$
are independent of each other and of $X_0$.
Let $\mathcal Z_t:=\sigma(Z_s:0\leq s\leq t)$ and
$\pi_t^\rho:=\Law^\rho(X_t\mid\mathcal Z_t)$.
The \emph{conditional Poincar\'e inequality (conditional PI)} states
the existence of
a deterministic $c>0$ such that:\footnote{
The results in \cite{kim2024variance} allow for time-varying constants $c_t$ where the average is uniformly bounded away from zero; here we assume a uniform
bound for simplicity.
}
\begin{align}
    \pi_t^\nu(\nabla\varphi_t^\T Q\nabla\varphi_t)
    \geq c\bigl[\pi_t^\nu(\varphi_t^2)-\pi_t^\nu(\varphi_t)^2\bigr],
    \qquad \sfP^\nu\text{-a.s.},
    \label{eq:conditional_poincare_filter}
\end{align}
for almost every $t\geq0$, uniformly over sufficiently regular,
$\mathcal Z_t$-measurable random test functions $\varphi_t$;
the notation $\mu(\rho)$ for a measure $\mu$ and test function $\rho$ denotes $\mu(\rho) := \int \rho \, \rmd \mu$.
If $\mu\ll\nu$,
$a:=\operatorname*{ess\,inf}_{x\sim\nu}(\rmd\mu/\rmd\nu)(x)>0$,
and $\chi^2(\mu\,\|\,\nu):=\int(\rmd\mu/\rmd\nu-1)^2\,\rmd\nu<\infty$,
then \citep[Rem.~7, Eq.~(17)]{kim2024variance} gives:\footnote{In \citep[Rem.~1]{kim2024variance},
it is noted that their calculations and results for the case when the state-space $\sfS = \R^n$ are only formal; we ignore this issue for our comparison and directly apply their result
to continuous state-space SDEs.}
\begin{align}
    \E^\mu\!\left[\chi^2(\pi_t^\mu \,\|\, \pi_t^\nu)\right]
    \leq a^{-1}e^{-ct}\chi^2(\mu \,\|\, \nu),
    \qquad t\geq0.
    \label{eq:poincare_filter_stability}
\end{align}
While the continuous-time SDE considered here is 
not equivalent to our HMM model $(S_t, O_t)$ 
from \eqref{eq:HMM_model}, 
the conditional PI \eqref{eq:conditional_poincare_filter} 
has a natural analogue in discrete-time that we will consider as well.

\subsection{Applicability of Existing Results}
\label{sec:filter_stability:examples}

In this section, we consider two simple time-invariant HMMs with the following properties:
\begin{enumerate}[label=(\alph*)]
    \item Filter stable, but where the four sufficient conditions in \Cref{sec:filter_stability:existing_results} do not apply (\Cref{ex:exp_magnitude_hmm}).
    Note for the conditional PI condition~\eqref{eq:conditional_poincare_filter},
we consider the natural discrete-time analogue.
    \item Not filter stable, so the conditions in \Cref{sec:filter_stability:existing_results} cannot apply (\Cref{ex:binary_observation_unstable_filter}).
\end{enumerate}
On the other hand, our main result \Cref{thm:HMM_continuous} for controlling the prediction risk $R_{T,k}(\bm{O}_H; \bm{O})$
readily applies to both examples,
further showcasing the benefits of treating
observation prediction separately from filter stability.
We start with our filter stable example.
\begin{myex}
\label{ex:exp_magnitude_hmm}
Consider the following time-invariant HMM model:
\begin{align}
    S_{t+1}=2+|S_t|+W_t,
    \quad O_t=e^{|S_t|}+V_t, \quad \E\abs{S_0}^2 < \infty,
    \label{eq:exp_magnitude_hmm}
\end{align}
where $W_t \sim \sfN(0,1)$,
$V_t \sim \operatorname{Unif}([0,1])$, and all
noises are mutually independent of each other, across time, and of $S_0$.
The state and observation spaces are $\R$ and $[1,\infty)$, respectively.
\end{myex}

From \Cref{thm:HMM_continuous}, a standard
calculation yields for $H \leq k \leq T$, 
\begin{align}
    R_{T,k}(\bm O_H;\bm O)
    \leq\frac{2H}{k}\log\bigl(\sqrt{m_0}+3(T+k-1)\bigr), \quad m_0 := \E S_0^2.
    \label{eq:exp_magnitude_prediction_risk}
\end{align}

Next, we establish filter stability of 
\Cref{ex:exp_magnitude_hmm} in KL divergence.
\begin{myprop}[KL divergence filter stability of \Cref{ex:exp_magnitude_hmm}]
\label{prop:exp_magnitude_filter_stability}
For the HMM \eqref{eq:exp_magnitude_hmm}, let $\mu,\nu$ be initial laws
with $\mu\ll\nu$. Then for $t \geq 1$,
\begin{align}
    \E^\mu\!\left[\KL{\pi_t^\mu}{\pi_t^\nu}\right]
    &\leq 2e^{-2(t-1)}.
    \label{eq:exp_magnitude_filter_kl}
\end{align}
\end{myprop}
\begin{proof}
We first claim that:
\begin{align}
    \E^\mu e^{-2|S_t|}\leq e^{-2t}, \quad t \geq 0. \label{eq:exp_magnitude_escape}
\end{align}
The inequality trivially holds when $t = 0$. 
Now since $S_1\geq2+W_0$ and $S_{t+1}\geq2+S_t+W_t$, induction gives
$S_t\geq2t+\sum_{j=0}^{t-1}W_j$ for $t\geq1$. Consequently for $t \geq 1$:
\begin{align*}
    \E^\mu e^{-2|S_t|}
    \leq\E^\mu e^{-2S_t}
    \leq e^{-4t}\E\exp\left(-2\sum_{j=0}^{t-1}W_j\right)
    =e^{-2t},
\end{align*}
which yields \eqref{eq:exp_magnitude_escape}.

Now, under either initialization, observing $O_t=y\geq1$ implies
\begin{align*}
    \abs{S_t} \in I(y) := [ \log(\max\{1, y - 1\}), \log{y}], \quad \abs{I(y)} = \log{y} - \log(\max\{1,y-1\}) =: d(y).
\end{align*}
Thus, we have, since $\sfP^\mu \ll \sfP^\nu$,
\begin{align*}
    \pi_t^\mu(\{ s \in \R \mid \abs{s} \in I(O_t) \}) = \pi_t^\nu(\{ s \in \R \mid \abs{s} \in I(O_t) \}) = 1, \quad \sfP^\mu \text{-a.e.}
\end{align*}
Recalling that $K(s, \rmd s')$ is the transition kernel for the Markov chain, by the joint convexity of KL
the following holds $\sfP^\mu$-a.e.:
\begin{align}
    \KL{\pi_{(t+1)-}^\mu}{\pi_{(t+1)-}^\nu} &= \KL{ \pi_t^\mu K }{ \pi_t^\nu K } \notag \\
    &\leq\iint
    \KL{\sfN(2+|s|,1)}{\sfN(2+|s'|,1)}
    \,\pi_t^\mu(\rmd s)\pi_t^\nu(\rmd s')\notag\\
    &=\frac12\iint (|s|-|s'|)^2
    \,\pi_t^\mu(\rmd s)\pi_t^\nu(\rmd s')
    \leq\frac12d(O_t)^2 \leq \frac{2}{O_t^2},
    \label{eq:exp_magnitude_predictor_kl}
\end{align}
where the last 
inequality holds since 
for $1\leq y\leq2$, $d(y)=\log y\leq\log2\leq2/y$, and for $y\geq2$, $d(y)=\log(1+1/(y-1))\leq1/(y-1)\leq2/y$.

Hence, the KL chain rule for
$(S_{t+1},O_{t+1})$ combined with \eqref{eq:exp_magnitude_predictor_kl} yields:
\begin{align*}
    \E^\mu\!\left[
    \KL{\pi_{t+1}^\mu}{\pi_{t+1}^\nu}\mid O_{0:t}\right]
    \leq\KL{\pi_{(t+1)-}^\mu}{\pi_{(t+1)-}^\nu} \leq \frac{2}{O_t^2}, \quad \sfP^\mu \text{-a.e.}
\end{align*}
Combining this with
$O_t\geq e^{|S_t|}$
and \eqref{eq:exp_magnitude_escape} 
yields:
\begin{align*}
    \E^\mu\!\left[\KL{\pi_{t+1}^\mu}{\pi_{t+1}^\nu}\right]
    \leq2\E^\mu O_t^{-2}
    \leq2\E^\mu e^{-2|S_t|}
    \leq2e^{-2t},\qquad t\geq0.
\end{align*}
\end{proof}

We now verify that the four sufficient conditions in
\Cref{sec:filter_stability:existing_results} do not hold for \Cref{ex:exp_magnitude_hmm}.

\paragraph{Observation localization \eqref{eq:observation_localization} does not hold.}
The observation map is $h(s)=e^{|s|}$. 
Since $h(r) = h(-r)$, taking $s=r$ and $s'=-r$
in \eqref{eq:observation_localization} would require the existence of a finite $b_0$ such that
$2r\leq b_0$ for every $r>0$.

\paragraph{Doeblin minorization \eqref{eq:classical_filter_mixing} does not hold.}
The transition kernel is $K(s,\cdot)=\sfN(2+|s|,1)$.
For every bounded interval $A$, $K(s,A)\to0$ as $|s|\to\infty$.
If \eqref{eq:classical_filter_mixing} held, this would force
$\lambda(A)=0$ for every bounded interval $A$, contradicting that
$\lambda$ is a probability measure on $\R$.

\paragraph{Dobrushin contraction \eqref{eq:dobrushin_overlap_coefficient} does not hold.}
The translates $K(0,\cdot)$ and $K(r,\cdot)$ become arbitrarily
separated as $r\to\infty$, so the overlap coefficient
\eqref{eq:dobrushin_overlap_coefficient} satisfies $\delta(K)=0$.
Moreover, $G(s,\cdot)=\operatorname{Unif}[e^{|s|},e^{|s|}+1]$,
and two such intervals can be disjoint, giving $\delta(G)=0$.
Consequently $(1-\delta(K))(2-\delta(G))=2$.

\paragraph{Discrete-time Conditional PI \eqref{eq:conditional_poincare_filter} does not hold.}
Consider the discrete-time analogue of
\eqref{eq:conditional_poincare_filter} with $Q=1$.
At every $t\geq1$, conditionally on $O_{0:t-1}$, the predictor
$\pi_{t-}^\nu$ has a strictly positive density,
because it is a mixture of unit-variance Gaussian densities.
After observing $O_t$, the density of $\pi_t^\nu$ is proportional to
\begin{align*}
    \rmd \pi_t^\nu(s) \propto \rmd \pi_{t-}^\nu(s)\mathbf1\{O_t-1\leq e^{|s|}\leq O_t\}.
\end{align*}
When $O_t > 2$, the support of $\pi_t^\nu$ consists of the two disjoint intervals
\begin{align*}
    I_-(y):=[-\log y,-\log(y-1)],
    \quad I_+(y):=[\log(y-1),\log y],
\end{align*}
each having strictly positive posterior mass. Choose a smooth function
$\varphi_y$ that is zero on $(-\infty,-\log(y-1)]$ and one on
$[\log(y-1),\infty)$.
Then on the event $O_t > 2$:
\begin{align*}
    \pi_t^\nu((\varphi_{O_t}')^2)=0,
    \quad
    \pi_t^\nu(\varphi_{O_t}^2)-\pi_t^\nu(\varphi_{O_t})^2
    =\pi_t^\nu(I_+(O_t))\pi_t^\nu(I_-(O_t))>0, \quad \sfP^\nu\text{-a.e.}
\end{align*}
As the event $O_t>2$ has positive probability under $\sfP^{\nu}$,
then \eqref{eq:conditional_poincare_filter}
cannot hold for any $c > 0$.

\begin{myex}
\label{ex:binary_observation_unstable_filter}
Consider the following time-invariant HMM model:
\begin{align}
    S_{t+1}=2\tanh(S_t)+W_t,
    \quad O_t=\mathbf{1}\{|S_t|\geq2\},
    \quad W_t \sim \operatorname{Unif}([-1/2,1/2]),
    \label{eq:binary_observation_unstable_filter}
\end{align}
where all noises are independent across time and independent of $S_0$.
\end{myex}
Assuming $\E S_0^2 < \infty$, 
a straightforward application of \Cref{thm:HMM_continuous} yields for \Cref{ex:binary_observation_unstable_filter}, for $H\leq k\leq T$,
\begin{align}
    R_{T,k}(\bm{O}_H;\bm{O})
    \lesssim \frac{H}{k}.
    \label{eq:binary_observation_prediction_risk}
\end{align}

On the other hand, the following result shows that \Cref{ex:binary_observation_unstable_filter} is not filter-stable in TV-distance.
\begin{myprop}[Lack of filter-stability for \Cref{ex:binary_observation_unstable_filter}]
For the HMM \Cref{ex:binary_observation_unstable_filter}, let
$\mu_p:=p\delta_2+(1-p)\delta_{-2}$ for $p \in (0, 1)$ be an initial distribution.
Then for any $p,q\in(0,1)$, we have:
\begin{align}
    \E^{\mu_p} \tvnorm{\pi_t^{\mu_p}-\pi_t^{\mu_q}}
    =|p-q|,
    \quad t\geq0. \label{eq:binary_observation_filter_separation}
\end{align}
\end{myprop}
\begin{proof}
First, the intervals $I_+:=[1,5/2]$ and $I_-:=[-5/2,-1]$ are
invariant under the dynamics. Indeed, for $s\in I_+$ and
$w\in[-1/2,1/2]$,
\begin{align*}
    1<2\tanh(1)-\frac12
    \leq2\tanh(s)+w\leq\frac52.
\end{align*}
Invariance of $I_-$ follows by symmetry. Since $2\in I_+$ and
$-2\in I_-$, the sign of $S_t$ equals that of $S_0$ at every time
under each initialization $\mu_p$.

We next show directly that each finite observation string has the same
probability when the initial state is $2$ or $-2$. For a Borel set
$A\subseteq\R$, write $-A:=\{-s:s\in A\}$. Oddness of $\tanh$,
symmetry of the state noise, and the even observation map imply
\begin{align*}
    K(-s,-A)=K(s,A),\qquad
    G(-s,\{b\})=G(s,\{b\}),\qquad b\in\{0,1\}.
\end{align*}
These two identities imply that:
\begin{align}
    \int_A K(s, \rmd s') G(s', \{b\}) = \int_{-A} K(-s, \rmd s') G(s', \{b\}). \label{eq:binary_observation_kernel_identity}
\end{align}
For $o=(o_0,\ldots,o_t)\in\{0,1\}^{t+1}$, define the joint
probabilities
\begin{align*}
    J_t^\pm(A;o)
    :=\sfP^{\delta_{\pm2}}(S_t\in A,\ O_{0:t}=o).
\end{align*}
We will show by induction that:
\begin{align}
    J_t^-(A;o)=J_t^+(-A;o),\quad t\geq0. \label{eq:binary_observation_kernel_induction}
\end{align}
At $t=0$, $J_0^-(A;o_0)=J_0^+(-A;o_0)$ because both initial
states produce $O_0=1$. 
Now we assume the identity holds for some $t \geq 0$.
The HMM recursion yields:
\begin{align*}
    J_{t+1}^\pm(A;(o,b))
    =\int J_t^\pm(\rmd s;o)\int_A K(s,\rmd s')G(s',\{b\}).
\end{align*}
Hence by the inductive hypothesis:
\begin{align*}
    J_{t+1}^+(A; (o, b)) &= \int J_t^+(\rmd s;o)\int_A K(s,\rmd s')G(s',\{b\}) \\
    &= \int J_t^+(\rmd s; o) \int_{-A} K(-s, \rmd s') G(s', \{b\}) && \text{[using \eqref{eq:binary_observation_kernel_identity}]}\\
    &= \int J_t^-(\rmd s; o) \int_{-A} K(s, \rmd s') G(s', \{b\}) && \text{[$J_t^+(A; o) = J_t^-(-A; o)$]}\\
    &= J_{t+1}^-(-A; (o, b)).
\end{align*}

Given \eqref{eq:binary_observation_kernel_induction}, taking $A=\R$ gives a common observation probability
\begin{align*}
    L_t(o):=\sfP^{\delta_2}(O_{0:t}=o)
    =\sfP^{\delta_{-2}}(O_{0:t}=o), \quad t \geq 0.
\end{align*}
Fix an observation string $o$ with $L_t(o)>0$. Since the initial state
under $\sfP^{\mu_p}$ equals $2$ with probability $p$ and $-2$ with
probability $1-p$, the law of total probability gives
\begin{align*}
    \sfP^{\mu_p}(S_t\in A,\ O_{0:t}=o)
    &=pJ_t^+(A;o)+(1-p)J_t^-(A;o),\\
    \sfP^{\mu_p}(O_{0:t}=o)&=L_t(o).
\end{align*}
Thus ordinary conditioning on the positive-probability event
$\{O_{0:t}=o\}$ yields
\begin{align*}
    \pi_t^{\mu_p}(A;o)
    :=\sfP^{\mu_p}(S_t\in A\mid O_{0:t}=o)
    =p\frac{J_t^+(A;o)}{L_t(o)}
     +(1-p)\frac{J_t^-(A;o)}{L_t(o)}.
\end{align*}
The probability measures $J_t^+(\cdot;o)/L_t(o)$ and
$J_t^-(\cdot;o)/L_t(o)$ do not depend on $p$ and, by invariance, are
supported on $I_+$ and $I_-$, respectively. Hence 
we have 
$\tvnorm{\frac{J_t^+(\cdot;o)}{L_t(o)}
            -\frac{J_t^-(\cdot;o)}{L_t(o)}} = 1$.
Hence we have:
\begin{align*}
    \tvnorm{\pi_t^{\mu_p}(\cdot;o)-\pi_t^{\mu_q}(\cdot;o)}
    =|p-q|\,
    \tvnorm{\frac{J_t^+(\cdot;o)}{L_t(o)}
            -\frac{J_t^-(\cdot;o)}{L_t(o)}}
    =|p-q|.
\end{align*}
This holds for every observation string having positive probability
under $\sfP^{\mu_p}$, and hence holds $\sfP^{\mu_p}$-a.s.
Taking expectations proves \eqref{eq:binary_observation_filter_separation}.
\end{proof}

\section{Proofs of Main Results}
\label{sec:proofs}

We now discuss the proofs of the main results presented in \Cref{sec:main_results}.

\subsection{Risk Decomposition through Mutual Information Analysis}
\label{sec:proofs:risk_decomposition}

We now present the main decomposition for our upper bounds, which
builds on and extends the mutual information decomposition analysis presented in
\citep{sharan2018prediction}.

Before we continue, we introduce one extra piece of notation which will
be utilized heavily in the sequel.
For $k \in \N_+$ and $\ell \in \N$ we define
\emph{block indices} $B_\ell^k := \{ \ell k, \ell k + 1, \dots, (\ell + 1) k - 1 \}$ for $\ell \in \N$,
so that $\sum_{t=k}^{T+k-1} a_t \leq \sum_{\ell=1}^{\ceil{T/k}} \sum_{t \in B_\ell^k} a_t$ for any non-negative sequence $\{a_t\}_{t \in \N}$.
Basic facts from information theory which are utilized
repeatedly in the following arguments are collected in \Cref{sec:appendix:facts}
for the reader's convenience.
The following result is our main average risk decomposition, and generalizes
\citet[Proposition 1]{sharan2018prediction}.

\begin{mylemma}[Main average risk decomposition]
\label{prop:main_decomposition}
For any \emph{lookahead parameter} $m \in \N_+$, we have:
\begin{align}
    R_{T,k}(\bm{Z}; \bm{Y}) \leq \frac{\min\{m,k\}}{T} \sum_{\ell=1}^{\ceil{T/k}} I( Y_{0:\ell k - 1}; Y_{\ell k + 1 : (\ell + 1)k - 1 + m} \mid Y_{\ell k}) + \frac{1}{T} \sum_{\ell=1}^{\ceil{T/k}} \sum_{t \in B_\ell^k} I(Z_t ; Y_{0:\ell k - 1} \mid Y_{\ell k : t+m}). \label{eq:main_decomposition}
\end{align}
\end{mylemma}
\begin{proof}
By both monotonicity (cf.~\Cref{fact:MI_monotonicity}) and 
the chain rule for MI, for $t \in B_\ell^k$,
\begin{align*}
    I( Z_t; Y_{0:\ell k - 1} \mid Y_{\ell k : t}) &\leq I( Z_t, Y_{t+1:t+m} ; Y_{0:\ell k - 1} \mid Y_{\ell k : t}) \\
    &= I( Y_{t+1:t+m} ; Y_{0:\ell k - 1} \mid Y_{\ell k : t} ) + I( Z_t ; Y_{0:\ell k-1} \mid Y_{\ell k : t+m} ) \\
    &=  \sum_{s=t+1}^{t+m} I( Y_{0:\ell k - 1}; Y_s \mid Y_{\ell k : s-1} ) + I( Z_t ; Y_{0:\ell k-1} \mid Y_{\ell k : t+m} ) .
\end{align*}
Now summing the first term above over $t \in B_\ell^k$,
\begin{align*}
    \sum_{t \in B_\ell^k} \sum_{s=t+1}^{t+m} I( Y_{0:\ell k - 1}; Y_s \mid Y_{\ell k : s-1} ) 
    &\leq \min\{m,k\} \sum_{s=\ell k + 1}^{(\ell+1)k -1 + m} I( Y_{0:\ell k - 1}; Y_s \mid Y_{\ell k : s-1} ) \\
    &= \min\{m,k\} I(Y_{0:\ell k - 1}; Y_{\ell k + 1: (\ell+1)k - 1+m} \mid Y_{\ell k}),
\end{align*}
where the inequality above is the key step:
letting $a_s := I( Y_{0:\ell k - 1}; Y_s \mid Y_{\ell k : s-1} )$, we have:
\begin{align*}
    \sum_{t \in B_\ell^k} \sum_{s=t+1}^{t+m} a_s = \sum_{s=\ell k + 1}^{(\ell+1)k-1+m} \abs{ \{ t \in B_\ell^k \mid t+1 \leq s \leq t+m \} } \cdot a_s \leq \min\{ m, k \} \sum_{s=\ell k + 1}^{(\ell+1)k-1+m} a_s.
\end{align*}
Hence we have:
\begin{align*}
    &\sum_{\ell=1}^{\ceil{T/k}} \sum_{t \in B_\ell^k} I(Z_t ; Y_{0:\ell k - 1} \mid Y_{\ell k : t}) \\
    &\leq \min\{m,k\} \sum_{\ell=1}^{\ceil{T/k}} I( Y_{0:\ell k - 1}; Y_{\ell k + 1: (\ell + 1)k - 1 + m} \mid Y_{\ell k}) + \sum_{\ell=1}^{\ceil{T/k}} \sum_{t \in B_\ell^k} I(Z_t ; Y_{0:\ell k - 1} \mid Y_{\ell k : t+m}).
\end{align*}
Next for $t \in B_\ell^k$ with $\ell \geq 1$, 
using \Cref{fact:uncondition_upper_bound}:
\begin{align*}
    I( Z_t ; Y_{0:t-k} \mid Y_{t-k+1:t} ) 
    = I( Z_t; Y_{0:t-k} \mid Y_{t-k+1:\ell k-1}, Y_{\ell k : t})
    \leq I(Z_t; Y_{0:\ell k - 1} \mid Y_{\ell k : t}).
\end{align*}
Combining all these calculations:
\begin{align*}
    T \cdot R_{T,k}(\bm{Z}; \bm{Y}) &= \sum_{t=k}^{T+k-1} I(Z_t; Y_{0:t-k} \mid Y_{t-k+1:t} ) \\
    &\leq \sum_{\ell=1}^{\ceil{T/k}} \sum_{t \in B_\ell^k} I(Z_t; Y_{0:t-k} \mid Y_{t-k+1:t} ) \\
    &\leq \sum_{\ell=1}^{\ceil{T/k}} \sum_{t \in B_\ell^k} I(Z_t; Y_{0:\ell k - 1} \mid Y_{\ell k : t}) \\
    &\leq \min\{m,k\} \sum_{\ell=1}^{\ceil{T/k}} I( Y_{0:\ell k - 1}; Y_{\ell k + 1: (\ell + 1)k - 1 + m} \mid Y_{\ell k}) + \sum_{\ell=1}^{\ceil{T/k}} \sum_{t \in B_\ell^k} I(Z_t ; Y_{0:\ell k - 1} \mid Y_{\ell k : t+m}).
\end{align*}
\end{proof}

With \Cref{prop:main_decomposition} in place, we now consider a few specializations
that will be utilized in the sequel.

\begin{myprop}[Next-$H$ observation prediction]
\label{prop:Y_prediction}
Suppose that 
$Y_t = (Y_t^{(1)}, Y_t^{(2)})$
is partitioned into two sets of coordinates (with $Y_t^{(2)}$ possibly being empty).
Fix $H \in \N_+$ and 
define the signal $\bm{Y}_{H}^{(1)} := \{ Y_{t+1:t+H}^{(1)} \}_{t \in \N}$. We have that:
\begin{align}
    R_{T,k}(\bm{Y}_H^{(1)}; \bm{Y}) \leq \frac{\min\{H,k\}}{T} \sum_{\ell=1}^{\ceil{T/k}} I( Y_{0:\ell k - 1}; Y_{\ell k + 1 : (\ell + 1)k - 1 + H} \mid Y_{\ell k}) . \label{eq:avg_risk_prediction}
\end{align}
\end{myprop}
\begin{proof}
We take $m=H$ and apply \Cref{prop:main_decomposition}.
Since $Z_t = Y_{t+1:t+H}^{(1)}$,
\begin{align*}
    I( Z_t; Y_{0:\ell k - 1} \mid Y_{\ell k : t + m}) = I( Y_{t+1:t+H}^{(1)}; Y_{0:\ell k - 1} \mid Y_{\ell k : t + H}) = 0,
\end{align*}
since $Y_{t+1:t+H}^{(1)}$ is $\sigma(Y_{\ell k : t + H})$-measurable.
\end{proof}

\begin{myprop}[Mutual information bound for HMM]
\label{prop:HMM}
Suppose that $(S_t, O_t)$ follows the HMM model \eqref{eq:HMM_model}.
Then, for any $t,k \in \N_+$,
\begin{align*}
    I( O_{0:t-1}; O_{t+1:t+k} \mid O_t) \leq I(S_{t-1}; S_t).
\end{align*}
Consequently, for any $H \in \N_+$, we have:
\begin{align*}
    R_{T,k}( \bm{O}_H; \bm{O} ) \leq \frac{\min\{H,k\}}{T} \sum_{\ell=1}^{\ceil{T/k}} I(S_{\ell k - 1}; S_{\ell k}), \quad \bm{O}_H := \{ O_{t+1:t+H} \}_{t \in \N}.
\end{align*}
\end{myprop}
\begin{proof}
We start with the fact $O_{0:t-1} \perp O_{t:t+k} \mid S_{t-1}$ which follows
from the HMM factorization,
and implies $O_{0:t-1} \perp O_{t+1:t+k} \mid (S_{t-1}, O_t)$
by \Cref{fact:weak_union}.
Hence we have from the conditional DPI (\Cref{fact:data_processing_inequality}),
\begin{align*}
    I(O_{0:t-1}; O_{t+1:t+k} \mid O_t) \leq I(S_{t-1} ; O_{t+1:t+k} \mid O_t).
\end{align*}
On the other hand we have
$S_{t-1} \perp O_{t+1:t+k} \mid (S_t, O_t)$, since
$\sfP( O_{t+1:t+k} \mid S_{t-1}, S_t, O_t) = \sfP( O_{t+1:t+k} \mid S_t)$
for a.e.\ $(S_{t-1}, S_t, O_t)$.
Hence again by the conditional DPI (\Cref{fact:data_processing_inequality}),
\begin{align*}
    I(S_{t-1} ; O_{t+1:t+k} \mid O_t) \leq I(S_{t-1}; S_t \mid O_t) .
\end{align*}
Now by \Cref{fact:uncondition_upper_bound},
\begin{align*}
    I(S_{t-1}; S_t \mid O_t) \leq I(S_{t-1}; S_t, O_t) = I(S_{t-1}; S_t) + I(S_{t-1}; O_t \mid S_t) = I(S_{t-1}; S_t),
\end{align*}
where the last equality holds since
$S_{t-1} \perp O_t \mid S_t$.
This shows the first inequality.
The second claimed inequality follows
immediately from \Cref{prop:Y_prediction}.
\end{proof}

\subsection{\texorpdfstring
  {Proofs of Upper Bounds in \Cref{sec:results:HMMs}
   and \Cref{sec:results:ctrl_HMMs}}
  {Proofs of Upper Bounds in Section \ref*{sec:results:HMMs}
   and Section \ref*{sec:results:ctrl_HMMs}}}

With the results of \Cref{sec:proofs:risk_decomposition} in place,
we are now able to prove the upper bounds described
in \Cref{sec:results:HMMs} and \Cref{sec:results:ctrl_HMMs}.
We first start with a generalized version of Ihara's 
classic bound~\cite{ihara1978capacity,polyanskiy2025information} 
on the channel capacity of non-Gaussian
additive channels, extended for diffeomorphism channels.

\begin{myprop}[Diffeomorphism channel capacity bound]
\label{lemma:mutual_information_diffeo_capacity_bound}
Let $(X, Y, f)$ be a regular diffeomorphism channel (cf.~\Cref{def:diffeo_channel}), and put $Z := f(X, Y)$.
Then we have:
\begin{align}
    I(Z; X) \leq \calC(Z; Y) + \E[\log(1/J_f(X,Y))].
    \label{eq:mutual_information_diffeo_capacity_bound}
\end{align}
\end{myprop}
\begin{proof}
By \Cref{fact:convolution_lower_bound_diffeo}, $\Law(Z)\ll\mu_q$
and $h(Z) \in \R$.
Next, for $\Law(X)$-a.e.\ $x$, define:
\begin{align*}
    a_f(x):=\E_Y[\log^+(1/J_f(x,Y))],
    \quad m_f(x):=\E_Y[\norm{f(x,Y)}^2].
\end{align*}
Both are finite a.e.\ and integrable with respect to $\Law(X)$, and the latter is also positive a.e.\ since
$y \mapsto f_x(y) = f(x, y)$ is a diffeomorphism.
Applying \Cref{fact:convolution_lower_bound_diffeo}
conditionally for a.e.\ $x$ yields
$h(Z \mid X = x) \in \R$.
The change-of-variables formula then yields
$\E_Y[ \log J_f(x, Y) ] = h(Z \mid X=x) - h(Y) \in \R$ for a.e.\ $x$.
Hence,
since both $m_f(x)$ and $a_f(x)$ are integrable w.r.t.\ $\Law(X)$,
\begin{align*}
    \E_Y[ \abs{ \log J_f(x, Y) } ] &= \E_Y[ \log J_f(x, Y) ] + 2 a_f(x) &&\text{[$\abs{a} = a + 2[a]_-$, $[a]_- := \max\{-a, 0\}$]} \\
    &= h(Z \mid X=x) - h(Y) + 2 a_f(x) \\
    &\leq \frac{1}{2} \log((2\pi e)^q) + \frac{q}{2} \log( m_f(x) ) - h(Y) + 2 a_f(x) &&\text{[using \Cref{fact:gaussian_maximum_entropy}]} \\
    &\leq \frac{1}{2} \log((2\pi e)^q) + \frac{q}{2} m_f(x) - h(Y) + 2 a_f(x) &&\text{[since $\log{x} \leq x$ for $x > 0$]} \\
    &< \infty.
\end{align*}
Hence we can write
$h(Z\mid X)=h(Y)+\E[\log J_f(X,Y)]\in\R$
and conclude the proof as follows:
\begin{align*}
    I(Z;X)
    &=h(Z)-h(Z\mid X) \\
    &=h(Z) - h(Y) - \E[\log J_f(X,Y)] \\
    &\leq \frac12\log\big((2\pi e)^q\det\Cov(Z)\big)
      -h(Y)-\E[\log J_f(X,Y)] &&\text{[using \Cref{fact:gaussian_maximum_entropy}]} \\
    &=\frac12\log\det\big(\Cov(Y)^{-1}\Cov(Z)\big)
      +\Delta_g(Y)-\E[\log J_f(X,Y)] &&\text{[using \Cref{fact:differential_entropy_to_KL}]} \\
    &=\calC(Z;Y) + \E[\log(1/J_f(X,Y))].
\end{align*}
\end{proof}

With the channel capacity bound \Cref{lemma:mutual_information_diffeo_capacity_bound} in place,
we now re-state and prove \Cref{thm:HMM_continuous}.
\HMMContinuous*
\begin{proof}
From \Cref{prop:HMM},
it suffices to control $I(S_t; S_{t+1})$.
Since $S_{t+1} = f_t(S_t, W_t)$ with 
$(S_t, W_t, f_t)$ a regular diffeomorphism channel (cf.~\Cref{def:diffeo_channel}),
\Cref{lemma:mutual_information_diffeo_capacity_bound} 
yields $I(S_t; S_{t+1}) \leq \calC(S_{t+1}; W_t) + \E[\log(1/J_{f_t}(S_t, W_t))]$, which finishes the proof.
\end{proof}

\begin{mylemma}[Noise propagation through integrator chains]
\label{prop:integrator_chain_propagation_diffeo}
Consider the Ctrl-HMM model $(S_t, A_t, O_t)$ described in \eqref{eq:ctrl_HMM_model}.
Fix a length $\ell \in \N_+$ and suppose that $S_t = (Q_t^1, \dots, Q_t^\ell) \in \R^{\ell n}$ where each $Q_t^i \in \R^n$, and that for $t \in \N$ the transition kernel
$\sfP_{S_{t+1}}( \cdot \mid S_t, A_t)$ is induced by the following 
$\ell$-length integrator chain:
\begin{subequations}
\begin{align}
    Q_{t+1}^{i} &= Q_t^{i} + M_t^i Q_t^{i+1}, \quad i \in \{1, \dots, \ell - 1\}, \\
    Q_{t+1}^{\ell} &= f_t(Z_t, W_t), \quad Z_t := (S_t, A_t),
\end{align}
\end{subequations}
where $M_t^i \in \R^{n \times n}$ is invertible
and $(Z_t, W_t, f_t)$ is a regular diffeomorphism
channel (cf.~\Cref{def:diffeo_channel}).
Suppose also that $\E\norm{S_\ell}^2<\infty$ when $\ell \geq 2$.
Then:
\begin{align}
    Q_t^i &\in \sigma(S_0, A_{0:t-\ell+i-1}, W_{0:t-\ell+i-1}),
    \quad i \in [\ell], \,\, t \in \N,
    \label{eq:integrator_chain_Qti_sigma_algebra_diffeo} \\
    Q_t^i &= g_t^i(H_t^i, W_{t-\ell+i-1}), \quad H_t^i := (S_0, A_{0:t-\ell+i-1}, W_{0:t-\ell+i-2}), \quad i \in [\ell], \,\, t \geq \ell, \label{eq:integrator_chain_Qti_decomposition_general_diffeo}
\end{align}
where the tuple $(H_t^i, W_{t-\ell+i-1}, g_t^i)$ is a regular diffeomorphism channel, and almost surely
\begin{align}
    J_{g_t^i}(H_t^i,W_{t-\ell+i-1})
    &= \abs{\det B_t^i}\,
       J_{f_{t-\ell+i-1}}(Z_{t-\ell+i-1},W_{t-\ell+i-1}),
    \label{eq:integrator_chain_Qti_jacobian_diffeo}
\end{align}
where the $B_t^i$ matrices are defined in
\eqref{eq:B_t_matrices}.
\end{mylemma}
\begin{proof}

For the first claim \eqref{eq:integrator_chain_Qti_sigma_algebra_diffeo},
we induct on $t$, simultaneously over all coordinates $i$.
At $t=0$, each $Q_0^i$ is a coordinate of $S_0$, so the claim holds.
Suppose it holds at time $t$.
For $i<\ell$, the induction hypothesis gives:
\begin{align*}
    Q_t^i \in \sigma(S_0,A_{0:t-\ell+i-1},W_{0:t-\ell+i-1}), \quad
    Q_t^{i+1} \in \sigma(S_0,A_{0:t-\ell+i},W_{0:t-\ell+i}).
\end{align*}
Since the first of these sigma-algebras is contained in the second,
the recursion $Q_{t+1}^i=Q_t^i+M_t^iQ_t^{i+1}$ implies
$Q_{t+1}^i\in\sigma(S_0,A_{0:t-\ell+i},W_{0:t-\ell+i})$, as required.
For $i=\ell$, the induction hypothesis implies that $S_t$
is $\sigma(S_0,A_{0:t-1},W_{0:t-1})$-measurable. Hence
$Q_{t+1}^{\ell}=f_t(Z_t,W_t)\in\sigma(S_0,A_{0:t},W_{0:t})$,
which completes the induction and establishes
\eqref{eq:integrator_chain_Qti_sigma_algebra_diffeo}.

For the second claim \eqref{eq:integrator_chain_Qti_decomposition_general_diffeo},
fix $t\geq\ell$ and first consider $i<\ell$.
Starting from $Q_t^i=Q_{t-1}^i+M_{t-1}^iQ_{t-1}^{i+1}$,
repeatedly substitute for $Q_{t-1}^{i+1},\dots,Q_{t-\ell+i}^{\ell}$ to obtain
\begin{align*}
    Q_t^i
    &= \sum_{j=0}^{\ell-i-1}
        \left(\prod_{r=0}^{j-1}M_{t-r-1}^{i+r}\right)Q_{t-j-1}^{i+j}
        + B_t^i Q_{t-\ell+i}^{\ell} \\
    &= \sum_{j=0}^{\ell-i-1}
        \left(\prod_{r=0}^{j-1}M_{t-r-1}^{i+r}\right)Q_{t-j-1}^{i+j}
        + B_t^i f_{t-\ell+i-1}(Z_{t-\ell+i-1},W_{t-\ell+i-1}).
\end{align*}
Here, the matrix products are ordered with increasing $r$ from left to right,
and an empty product equals $I_n$.
By \eqref{eq:integrator_chain_Qti_sigma_algebra_diffeo}, both $S_{t-\ell+i-1}$
and each $Q_{t-j-1}^{i+j}$ in the sum are measurable with respect to
$\sigma(S_0,A_{0:t-\ell+i-2},W_{0:t-\ell+i-2})$.
Thus, there are measurable functions $r_t^i$ and $z_t^i$ of
$H_t^i=(S_0,A_{0:t-\ell+i-1},W_{0:t-\ell+i-2})$ such that
\begin{align*}
    r_t^i(H_t^i)
    &= \sum_{j=0}^{\ell-i-1}
        \left(\prod_{r=0}^{j-1}M_{t-r-1}^{i+r}\right)Q_{t-j-1}^{i+j},
    \quad z_t^i(H_t^i)=Z_{t-\ell+i-1}.
\end{align*}
Define
\begin{align*}
    g_t^i(h,w):=r_t^i(h)+B_t^i f_{t-\ell+i-1}(z_t^i(h),w).
\end{align*}
This proves
\eqref{eq:integrator_chain_Qti_decomposition_general_diffeo} for $i<\ell$.
For $i=\ell$, we have $B_t^\ell=I_n$ and
$Q_t^\ell=f_{t-1}(Z_{t-1},W_{t-1})$.
Since $Z_{t-1}$ is $\sigma(H_t^\ell)$-measurable, the same definition
with $r_t^\ell=0$ and $z_t^\ell(H_t^\ell)=Z_{t-1}$ proves
\eqref{eq:integrator_chain_Qti_decomposition_general_diffeo} for $i=\ell$.

It remains to verify that $(H_t^i,W_{t-\ell+i-1},g_t^i)$ is a regular
diffeomorphism channel and to compute its Jacobian.
The fresh-innovation realization gives $H_t^i\perp W_{t-\ell+i-1}$, and
$W_{t-\ell+i-1}$ is sufficiently absolutely continuous by the regularity
of $(Z_{t-\ell+i-1},W_{t-\ell+i-1},f_{t-\ell+i-1})$.
Since $z_t^i(H_t^i)=Z_{t-\ell+i-1}$, for $\Law(H_t^i)$-a.e.\ $h$ the map
$w\mapsto f_{t-\ell+i-1}(z_t^i(h),w)$ is a diffeomorphism.
Each $B_t^i$ is invertible, so its composition with the affine map
$v\mapsto r_t^i(h)+B_t^iv$ is also a diffeomorphism.
Furthermore,
\begin{align*}
    \partial_w g_t^i(h,w)
    = B_t^i\,\partial_w f_{t-\ell+i-1}(z_t^i(h),w).
\end{align*}
Taking absolute determinants and evaluating at $(H_t^i,W_{t-\ell+i-1})$
gives \eqref{eq:integrator_chain_Qti_jacobian_diffeo}. Consequently,
\begin{align*}
    \E\left[\log^+\!\left(\frac{1}{J_{g_t^i}(H_t^i,W_{t-\ell+i-1})}\right)\right]
    &\leq \log^+\!\left(\frac{1}{\abs{\det B_t^i}}\right)
        + \E\left[\log^+\!\left(\frac{1}{J_{f_{t-\ell+i-1}}(Z_{t-\ell+i-1},W_{t-\ell+i-1})}\right)\right]
    <\infty.
\end{align*}
To conclude, we need to check the condition
$\E\norm{g_t^i(H_t^i,W_{t-\ell+i-1})}^2
=\E\norm{Q_t^i}^2<\infty$
for all $t \geq \ell$ and $i \in [\ell]$.
When $\ell=1$,
the regular diffeomorphism channel assumption for $(Z_t, W_t, f_t)$ directly gives
$\E\norm{S_t}^2=\E\norm{f_{t-1}(Z_{t-1},W_{t-1})}^2<\infty$
for every $t\geq1$.
When $\ell \geq 2$, 
our base case is that $\E\norm{S_\ell}^2 < \infty$, and
since $Q_{t+1}^i$ is a linear combination of coordinates of $S_t$ for $i < \ell$, and 
$\E\norm{Q_{t+1}^{\ell}}^2
=\E\norm{f_t(Z_t,W_t)}^2<\infty$ again by the 
channel assumption for $(Z_t, W_t, f_t)$, we have
$\E\norm{S_t}^2 < \infty$ for every $t \geq \ell$.
This verifies all the conditions in \Cref{def:diffeo_channel},
completing the proof.
\end{proof}

We next re-state and prove \Cref{thm:HMM_integrator_chain_diffeo}
involving HMMs in discrete-time
Brunovsky normal form.
\HMMIntegratorChainDiffeo*
\begin{proof}
By the transition kernel assumption and the HMM factorization,
we may realize the process using mutually independent innovations $W_{0:\infty}$,
independent of $S_0$ and the randomness used to generate observations.
Fix $t\geq\ell$ and $r\in\N_+$.
The HMM factorization gives $O_{0:t-1}\perp O_{t:t+r}\mid S_t$.
Since the observation kernel depends only on $Q_s^1$ at each time $s$,
we also have $O_{0:t-1}\perp S_t\mid Q_{0:t-1}^1$.
Thus, by \Cref{fact:uncondition_upper_bound}, the DPI
(\Cref{fact:data_processing_inequality}), and the chain rule for MI,
\begin{align}
    I(O_{0:t-1};O_{t+1:t+r}\mid O_t)
    &\leq I(O_{0:t-1};O_{t:t+r}) &&\text{[using \Cref{fact:uncondition_upper_bound}]} \nonumber \\
    &\leq I(O_{0:t-1};S_t) &&\text{[using DPI, since $O_{0:t-1}\perp O_{t:t+r}\mid S_t$]} \nonumber \\
    &\leq I(Q_{0:t-1}^1;S_t) &&\text{[using DPI, since $O_{0:t-1}\perp S_t\mid Q_{0:t-1}^1$]} \nonumber \\
    &=\sum_{i=1}^{\ell}I(Q_{0:t-1}^1;Q_t^i\mid Q_t^{1:i-1}) &&\text{[chain rule for MI]}, \label{eq:HMM_integrator_chain_diffeo_MI_bound_one}
\end{align}
where $Q_t^{1:i-1}:=(Q_t^1,\dots,Q_t^{i-1})$, with the tuple empty when $i=1$.

Embed this HMM into a controlled HMM with a constant action.
Then \Cref{prop:integrator_chain_propagation_diffeo} yields
\begin{align}
    Q_t^i &\in\sigma(S_0,W_{0:t-\ell+i-1}),
    \quad i\in[\ell],\,t\in\N,
    \label{eq:integrator_chain_HMM_sigma_algebra_diffeo} \\
    Q_t^i &=g_t^i(H_t^i,W_{t-\ell+i-1}),
    \quad H_t^i:=(S_0,W_{0:t-\ell+i-2}),
    \quad i\in[\ell],\,t\geq\ell,
    \label{eq:integrator_chain_HMM_decomposition_diffeo}
\end{align}
where $(H_t^i,W_{t-\ell+i-1},g_t^i)$ is a regular diffeomorphism channel and
\begin{align}
    J_{g_t^i}(H_t^i,W_{t-\ell+i-1})
    =\abs{\det B_t^i}\,
      J_{f_{t-\ell+i-1}}(S_{t-\ell+i-1},W_{t-\ell+i-1})
    \quad\text{a.s.}
    \label{eq:integrator_chain_HMM_jacobian_diffeo}
\end{align}
In particular, \eqref{eq:integrator_chain_HMM_sigma_algebra_diffeo} implies
\begin{align*}
    Q_{0:t-1}^1&\in\sigma(S_0,W_{0:t-\ell-1})\subseteq\sigma(H_t^i),
    \quad Q_t^{1:i-1}\in\sigma(H_t^i).
\end{align*}
Consequently,
we have $Q_{0:t-1}^1 \perp Q_t^i \mid (H_t^i, Q_t^{1:i-1})$,
and hence:
\begin{align*}
    I(Q_{0:t-1}^1;Q_t^i\mid Q_t^{1:i-1})
    &\leq I(H_t^i;Q_t^i\mid Q_t^{1:i-1}) && \text{[using conditional DPI, since $Q_{0:t-1}^1 \perp Q_t^i \mid (H_t^i, Q_t^{1:i-1})$]} \\
    &\leq I(H_t^i, Q_t^{1:i-1}; Q_t^i) && \text{[using \Cref{fact:uncondition_upper_bound}]} \\
    &= I(H_t^i; Q_t^i) && \text{[since $Q_t^{1:i-1}\in\sigma(H_t^i)$]}.
\end{align*}
Since $(H_t^i,W_{t-\ell+i-1},g_t^i)$ is a regular diffeomorphism channel,
we apply \Cref{lemma:mutual_information_diffeo_capacity_bound} to
\eqref{eq:integrator_chain_HMM_decomposition_diffeo} to obtain:
\begin{align*}
    I(H_t^i;Q_t^i)
    &\leq\calC(Q_t^i;W_{t-\ell+i-1})
        +\E[\log(1/{J_{g_t^i}(H_t^i,W_{t-\ell+i-1})})] \\
    &\stackrel{(a)}{=}\calC(Q_t^i;B_t^iW_{t-\ell+i-1})
        +\E[\log(1/{J_{f_{t-\ell+i-1}}(S_{t-\ell+i-1},W_{t-\ell+i-1})})],
\end{align*}
where (a) uses \eqref{eq:integrator_chain_HMM_jacobian_diffeo}
and the identity
\begin{align*}
    \calC(Q_t^i;B_t^iW_{t-\ell+i-1})
    =\calC(Q_t^i;W_{t-\ell+i-1})-\log\abs{\det B_t^i},
\end{align*}
which follows from \Cref{fact:capacity_under_invertible_linear_transform}.
Combining this with the preceding bound on
$I(Q_{0:t-1}^1;Q_t^i\mid Q_t^{1:i-1})$ 
from \eqref{eq:HMM_integrator_chain_diffeo_MI_bound_one} yields, for every $t \geq \ell$ and $r\in\N_+$,
\begin{align}
    I(O_{0:t-1};O_{t+1:t+r}\mid O_t) \leq\sum_{i=1}^{\ell}\left\{
        \calC(Q_t^i;B_t^iW_{t-\ell+i-1})
        +\E[\log(1/{J_{f_{t-\ell+i-1}}(S_{t-\ell+i-1},W_{t-\ell+i-1})})]
        \right\}.
    \label{eq:mutual_information_integrator_chain_bound_diffeo}
\end{align}
Finally, \Cref{prop:Y_prediction} yields:
\begin{align*}
    R_{T,k}(\bm{O}_H;\bm{O})
    \leq\frac{\min\{H,k\}}{T}\sum_{j=1}^{\ceil{T/k}}
        I(O_{0:jk-1};O_{jk+1:(j+1)k-1+H}\mid O_{jk}).
\end{align*}
Applying \eqref{eq:mutual_information_integrator_chain_bound_diffeo} 
and our assumption $\max\{\ell, H\} \leq k \leq T$ yields the final claim.
\end{proof}

Finally, we re-state and prove \Cref{thm:action_prediction_diffeo} for controlled HMMs.
\ActionPredictionRiskDiffeo*
\begin{proof}
By the transition kernel assumption and the controlled HMM factorization,
we may realize the process using mutually independent innovations $W_{0:\infty}$,
independent of $S_0$ and the randomness used to generate actions and observations.
Define the short-hand notation
$X_t:=(S_0,W_{0:t-1},A_{0:t-1})$, so that $S_t\in\sigma(X_t)$
and $W_t\perp(X_t,A_t)$.
From \Cref{prop:integrator_chain_propagation_diffeo},
\begin{align}
    Q_t^i&\in\sigma(X_{\max\{0,t-\ell+i\}}),
    \quad i\in[\ell],\,t\in\N,
    \label{eq:integrator_chain_action_sigma_diffeo}\\
    Q_t^i&=g_t^i(H_t^i,W_{t-\ell+i-1}),
    \quad H_t^i:=(X_{t-\ell+i-1},A_{t-\ell+i-1}),
    \quad i\in[\ell],\,t\geq\ell,
    \label{eq:integrator_chain_action_decomposition_diffeo}
\end{align}
where $(H_t^i,W_{t-\ell+i-1},g_t^i)$ is a regular diffeomorphism channel.
For $t\geq\ell$ and $r\in\N_+$, we use this to derive two conditional
independence statements:
\begin{align}
    O^{\mathrm{ctrl}}_{0:t-1}&\perp(S_t,A_{t-1})
        \mid(X_{t-\ell},A_{t-\ell:t-2}),
    \label{eq:action_past_cond_ind_diffeo}\\
    O^{\mathrm{ctrl}}_{0:t-1}&\perp O^{\mathrm{ctrl}}_{t:t+r}
        \mid(S_t,A_{t-1}).
    \label{eq:action_future_cond_ind_diffeo}
\end{align}
For \eqref{eq:action_past_cond_ind_diffeo}, we observe 
that $O^{\mathrm{ctrl}}_{0:t-1}$ 
is derived from $(Q^1_{0:t-1}, A_{0:t-2})$,
and furthermore by \eqref{eq:integrator_chain_action_sigma_diffeo}
we have
$Q^1_{0:t-1} \in \sigma(X_{t-\ell}) \subseteq \sigma(X_{t-\ell}, A_{t-\ell:t-2})$.
Hence, 
$\Law( O^{\mathrm{ctrl}}_{0:t-1} \mid X_{t-\ell}, A_{t-\ell:t-2} )$
only depends on independent randomness used to generate observations, which
$(S_t, A_{t-1})$ are independent of.
The statement \eqref{eq:action_future_cond_ind_diffeo} is immediate from the 
controlled HMM factorization~\eqref{eq:ctrl_HMM_model}.
We use this conditional independence 
structure with the conditional DPI (\Cref{fact:data_processing_inequality})
to bound:
\begin{align*}
    &I(O^{\mathrm{ctrl}}_{0:t-1};O^{\mathrm{ctrl}}_{t+1:t+r}\mid O^{\mathrm{ctrl}}_t) \\
    &\leq I(O^{\mathrm{ctrl}}_{0:t-1};S_t\mid O_t^{\mathrm{ctrl}}) && \text{[\eqref{eq:action_future_cond_ind_diffeo} + \Cref{fact:weak_union}} \implies O^{\mathrm{ctrl}}_{0:t-1} \perp O_{t+1:t+r}^{\mathrm{ctrl}} \mid (S_t, O_t^{\mathrm{ctrl}}) \text{]} \\
    &= I(O^{\mathrm{ctrl}}_{0:t-1}; S_t \mid A_{t-1}, O_t) \\
    &\leq I(O^{\mathrm{ctrl}}_{0:t-1}; S_t, O_t \mid A_{t-1}) &&\text{[\Cref{fact:uncondition_upper_bound}]} \\
    &= I(O^{\mathrm{ctrl}}_{0:t-1}; S_t \mid A_{t-1}) + I(O^{\mathrm{ctrl}}_{0:t-1}; O_t \mid S_t, A_{t-1}) &&\text{[chain rule for MI]} \\
    &= I(O^{\mathrm{ctrl}}_{0:t-1}; S_t \mid A_{t-1}) &&\text{[\eqref{eq:action_future_cond_ind_diffeo}} \implies O^{\mathrm{ctrl}}_{0:t-1} \perp O_t \mid (S_t, A_{t-1}) \text{]} \\
    &\leq I(X_{t-\ell},A_{t-\ell:t-2};S_t\mid A_{t-1}) &&\text{[\eqref{eq:action_past_cond_ind_diffeo} + \Cref{fact:weak_union}} \implies O^{\mathrm{ctrl}}_{0:t-1} \perp S_t \mid (X_{t-\ell}, A_{t-\ell:t-2}, A_{t-1}) \text{]} \\
    &\leq I(X_{t-\ell},A_{t-\ell:t-1};S_t). &&\text{[\Cref{fact:uncondition_upper_bound}]}
\end{align*}

Now write $Q_t^{1:i-1}:=(Q_t^1,\dots,Q_t^{i-1})$, with the tuple empty when $i=1$.
The chain rule yields:
\begin{align*}
    I(X_{t-\ell},A_{t-\ell:t-1};S_t)
    =\sum_{i=1}^{\ell}I(X_{t-\ell},A_{t-\ell:t-1};Q_t^i\mid Q_t^{1:i-1}).
\end{align*}
We bound each coordinate term by its diffeomorphism-channel capacity plus
the information that subsequent actions reveal about its noise.
To proceed, we observe that for $i \geq 2$,
knowing
\begin{align*}
    (X_{t-\ell},A_{t-\ell:t-1},Q_t^{1:i-1})
\end{align*}
allows us to recover $W_{t-\ell:t-\ell+i-2}$ a.s.\ via
\eqref{eq:integrator_chain_action_decomposition_diffeo}.
Indeed, $H_t^1=(X_{t-\ell},A_{t-\ell})$ is known, so $Q_t^1$ determines
$W_{t-\ell}$ by inverting $w\mapsto g_t^1(H_t^1,w)$.
After recovering the noises through $W_{t-\ell+j-2}$, the history
$H_t^j=(X_{t-\ell+j-1},A_{t-\ell+j-1})$ is known.
Since $w\mapsto g_t^j(H_t^j,w)$ is a diffeomorphism almost surely,
$Q_t^j$ then determines $W_{t-\ell+j-1}$.
This proves the recovery claim by induction over $j\in\{1,\dots,i-1\}$.
Consequently, for any random variable $V$ and $i \geq 2$,
\begin{align}
    I(W_{t-\ell:t-\ell+i-2};V
      \mid X_{t-\ell},A_{t-\ell:t-1},Q_t^{1:i-1})=0. \label{eq:action_prediction_risk_zero_MI_with_noise}
\end{align}
We therefore have for $i \geq 2$:
\begin{align*}
    I(X_{t-\ell},A_{t-\ell:t-1};Q_t^i\mid Q_t^{1:i-1})
    &\stackrel{(a)}{=}I(X_{t-\ell},A_{t-\ell:t-1};Q_t^i\mid Q_t^{1:i-1})
      +I(W_{t-\ell:t-\ell+i-2};Q_t^i
        \mid X_{t-\ell},A_{t-\ell:t-1},Q_t^{1:i-1})\\
    &\stackrel{(b)}{=}I(X_{t-\ell},A_{t-\ell:t-1},W_{t-\ell:t-\ell+i-2};Q_t^i\mid Q_t^{1:i-1})\\
    &\stackrel{(c)}{=}I(X_{t-\ell+i-1},A_{t-\ell+i-1:t-1};Q_t^i\mid Q_t^{1:i-1})\\
    &\stackrel{(d)}{=}I(X_{t-\ell+i-1},A_{t-\ell+i-1};Q_t^i\mid Q_t^{1:i-1})
      +I(A_{t-\ell+i:t-1};Q_t^i\mid X_{t-\ell+i-1},A_{t-\ell+i-1})\\
    &\,\,=\,\, I(H_t^i; Q_t^i \mid Q_{t}^{1:i-1}) + I(A_{t-\ell+i:t-1};Q_t^i\mid H_t^i)\\
    &\stackrel{(e)}{\leq} I(H_t^i; Q_t^i) + I(A_{t-\ell+i:t-1};Q_t^i\mid H_t^i).
\end{align*}
Here, 
(a) uses the identity \eqref{eq:action_prediction_risk_zero_MI_with_noise},
(b) uses the chain rule, and (c) regroups the same variables using
$X_{t-\ell+i-1}=(S_0,W_{0:t-\ell+i-2},A_{0:t-\ell+i-2})$,
(d) uses the chain rule and
$Q_t^{1:i-1} \in \sigma(X_{t-\ell+i-1})$
from 
\eqref{eq:integrator_chain_action_sigma_diffeo}, and
(e) follows from
\Cref{fact:uncondition_upper_bound} and
$Q_t^{1:i-1} \in \sigma(X_{t-\ell+i-1}) \subseteq \sigma(H_t^i)$.
Furthermore for $i=1$, by the chain rule:
\begin{align*}
    I(X_{t-\ell}, A_{t-\ell:t-1} ; Q_t^1 ) &= I(X_{t-\ell}, A_{t-\ell}; Q_t^1) + I( A_{t-\ell+1:t-1}; Q_t^1 \mid X_{t-\ell}, A_{t-\ell} ) \\
    &= I(H_t^1; Q_t^1) + I(A_{t-\ell+1:t-1}; Q_t^1 \mid H_t^1),
\end{align*}
so we actually have for all $i \in [\ell]$,
\begin{align*}
    I(X_{t-\ell},A_{t-\ell:t-1};Q_t^i\mid Q_t^{1:i-1}) \leq I(H_t^i; Q_t^i) + I(A_{t-\ell+i:t-1};Q_t^i\mid H_t^i).
\end{align*}
Since $(H_t^i,W_{t-\ell+i-1},g_t^i)$ is a regular diffeomorphism
channel, \Cref{lemma:mutual_information_diffeo_capacity_bound} 
followed by \Cref{fact:capacity_under_invertible_linear_transform}
yield:
\begin{align*}
    I(H_t^i;Q_t^i) &\leq\calC(Q_t^i;W_{t-\ell+i-1})
      +\E[\log(1/J_{g_t^i}(H_t^i,W_{t-\ell+i-1}))] \\
    &=\calC(Q_t^i;B_t^iW_{t-\ell+i-1})
      +\E[\log(1/J_{f_{t-\ell+i-1}}(Z_{t-\ell+i-1},W_{t-\ell+i-1}))].
\end{align*}
Combining our intermediate bounds thus far yields:
\begin{align}
    I(O^{\mathrm{ctrl}}_{0:t-1};O^{\mathrm{ctrl}}_{t+1:t+r}\mid O_t^{\mathrm{ctrl}})
    &\leq\sum_{i=1}^{\ell}\Big\{\calC(Q_t^i;B_t^iW_{t-\ell+i-1})
      +\E[\log(1/J_{f_{t-\ell+i-1}}(Z_{t-\ell+i-1},W_{t-\ell+i-1}))]\Big\}\nonumber\\
    &\qquad\quad+\sum_{i=1}^{\ell}
      I(A_{t-\ell+i:t-1};Q_t^i\mid X_{t-\ell+i-1},A_{t-\ell+i-1}).
    \label{eq:action_information_intermediate_diffeo}
\end{align}

It remains to control the last term on the RHS of
\eqref{eq:action_information_intermediate_diffeo}.
Recall that, given $H_t^i=(X_{t-\ell+i-1},A_{t-\ell+i-1})$,
\eqref{eq:integrator_chain_action_decomposition_diffeo} expresses $Q_t^i$
as a diffeomorphism of $W_{t-\ell+i-1}$.
Thus, each of these variables is a measurable function of the other
and the conditioning history. Applying the conditional DPI in both directions gives
\begin{align*}
    I(A_{t-\ell+i:t-1};Q_t^i\mid H_t^i) = I(A_{t-\ell+i:t-1};W_{t-\ell+i-1}\mid H_t^i).
\end{align*}
Now, by the chain rule:
\begin{align*}
    I(W_{t-\ell:t-1};A_{t-\ell:t-1}\mid X_{t-\ell})
    &\,\,=\,\,\sum_{i=1}^{\ell}
      I(W_{t-\ell+i-1};A_{t-\ell:t-1}\mid X_{t-\ell},W_{t-\ell:t-\ell+i-2})\\
    &\stackrel{(a)}{=}\sum_{i=1}^{\ell}
      \underbrace{I(W_{t-\ell+i-1};A_{t-\ell:t-\ell+i-1}
        \mid X_{t-\ell},W_{t-\ell:t-\ell+i-2})}_{=0}\\
    &\qquad+\sum_{i=1}^{\ell}
      I(W_{t-\ell+i-1};A_{t-\ell+i:t-1}\mid X_{t-\ell+i-1},A_{t-\ell+i-1})\\
    &\,\,=\,\,\sum_{i=1}^{\ell}
      I(W_{t-\ell+i-1};A_{t-\ell+i:t-1}\mid X_{t-\ell+i-1},A_{t-\ell+i-1}).
\end{align*}
Above, (a) splits the actions at time $t-\ell+i-1$ and regroups the conditioning:
\begin{align*}
    \sigma(X_{t-\ell},W_{t-\ell:t-\ell+i-2},A_{t-\ell:t-\ell+i-1})
    =\sigma(X_{t-\ell+i-1},A_{t-\ell+i-1}).
\end{align*}
The marked terms vanish because $W_{t-\ell+i-1} \perp (X_{t-\ell+i-1},A_{t-\ell+i-1})$ under the fresh-innovation realization.
Combining this identity with \eqref{eq:action_information_intermediate_diffeo} yields:
\begin{align}
    I(O^{\mathrm{ctrl}}_{0:t-1};O^{\mathrm{ctrl}}_{t+1:t+r}\mid O_t^{\mathrm{ctrl}})
    &\leq\sum_{i=1}^{\ell}\Big\{\calC(Q_t^i;B_t^iW_{t-\ell+i-1})
      +\E[\log(1/J_{f_{t-\ell+i-1}}(Z_{t-\ell+i-1},W_{t-\ell+i-1}))]\Big\}\nonumber\\
    &\qquad\quad+I(W_{t-\ell:t-1};A_{t-\ell:t-1}\mid X_{t-\ell}).
    \label{eq:action_information_block_diffeo}
\end{align}

It remains to bound the term
$I(W_{t-\ell:t-1};A_{t-\ell:t-1}\mid X_{t-\ell})$
from \eqref{eq:action_information_block_diffeo}.
The action $A_{t-\ell}$ is generated before 
the innovations $W_{t-\ell:t-1}$,
so independence of future innovations gives
\begin{align*}
    I(W_{t-\ell:t-1};A_{t-\ell}\mid X_{t-\ell})=0.
\end{align*}
Consequently, the chain rule yields
\begin{align*}
    I(W_{t-\ell:t-1};A_{t-\ell:t-1}\mid X_{t-\ell})
    &=I(W_{t-\ell:t-1};A_{t-\ell}\mid X_{t-\ell})
      +\sum_{s=t-\ell+1}^{t-1}
        I(W_{t-\ell:t-1};A_s\mid X_{t-\ell},A_{t-\ell:s-1})\\
    &=\sum_{s=t-\ell+1}^{t-1}
        I(W_{t-\ell:t-1};A_s\mid X_{t-\ell},A_{t-\ell:s-1}).
\end{align*}
For each $s\in\{t-\ell+1,\dots,t-1\}$, the state-dependent policy and
independence of future innovations give
$A_s\perp(X_s,W_{s:t-1})\mid S_s$.
Since $S_s$ is a function of $X_s$, it follows that
\begin{align*}
    I(S_s;A_s)
    &=I(X_s,W_{s:t-1};A_s)\\
    &=I(X_{t-\ell},A_{t-\ell:s-1};A_s)
      +I(W_{t-\ell:t-1};A_s\mid X_{t-\ell},A_{t-\ell:s-1}).
\end{align*}
The first equality uses the chain rule and
$I(X_s,W_{s:t-1};A_s\mid S_s)=0$.
The second equality regroups $(X_s,W_{s:t-1})$ as
$(X_{t-\ell},A_{t-\ell:s-1},W_{t-\ell:t-1})$ and applies the chain rule again.
Summing over $s$ and using the preceding expansion of the block mutual information,
\begin{align*}
    \sum_{s=t-\ell+1}^{t-1}I(S_s;A_s)
    &=\sum_{s=t-\ell+1}^{t-1}I(X_{t-\ell},A_{t-\ell:s-1};A_s)+\sum_{s=t-\ell+1}^{t-1}
      I(W_{t-\ell:t-1};A_s\mid X_{t-\ell},A_{t-\ell:s-1})\\
    &=\sum_{s=t-\ell+1}^{t-1}I(X_{t-\ell},A_{t-\ell:s-1};A_s)
      +I(W_{t-\ell:t-1};A_{t-\ell:t-1}\mid X_{t-\ell})\\
    &\geq I(W_{t-\ell:t-1};A_{t-\ell:t-1}\mid X_{t-\ell}).
\end{align*}
Substituting this inequality into \eqref{eq:action_information_block_diffeo} yields:
\begin{align}
    &I(O^{\mathrm{ctrl}}_{0:t-1};O^{\mathrm{ctrl}}_{t+1:t+r}\mid O_t^{\mathrm{ctrl}})\nonumber\\
    &\quad\leq\sum_{i=1}^{\ell}\Big\{\calC(Q_t^i;B_t^iW_{t-\ell+i-1})
      +\E[\log(1/J_{f_{t-\ell+i-1}}(Z_{t-\ell+i-1},W_{t-\ell+i-1}))]\Big\} +\sum_{s=t-\ell+1}^{t-1}I(S_s;A_s).
    \label{eq:action_information_bound_diffeo}
\end{align}

Now apply \Cref{prop:Y_prediction} with $\bm{Y}=\bm{O}^{\mathrm{ctrl}}$.
Indeed, since $O_{t+j}^{\mathrm{ctrl}}=(A_{t+j-1},O_{t+j})$,
the target $A_{t:t+H-1}$ consists exactly of the first coordinates
of $O^{\mathrm{ctrl}}_{t+1:t+H}$.
Thus,
\begin{align*}
    R_{T,k}(\bm{A}_H;\bm{O}^{\mathrm{ctrl}})
    &\leq\frac{\min\{H,k\}}{T}\sum_{j=1}^{\ceil{T/k}}
      I(O^{\mathrm{ctrl}}_{0:jk-1};O^{\mathrm{ctrl}}_{jk+1:(j+1)k-1+H}
        \mid O_{jk}^{\mathrm{ctrl}})\\
    &\leq\frac{\min\{H,k\}}{T}\sum_{j=1}^{\ceil{T/k}}
      \bigg[\sum_{i=1}^{\ell}\Big\{\calC(Q_{jk}^i;B_{jk}^iW_{jk-\ell+i-1})
        +\E[\log(1/J_{f_{jk-\ell+i-1}}(Z_{jk-\ell+i-1},W_{jk-\ell+i-1}))]\Big\}\\
    &\qquad\qquad\qquad\qquad\qquad+\sum_{s=jk-\ell+1}^{jk-1}I(S_s;A_s)\bigg].
\end{align*}

To complete the proof, first consider $\ell=1$:
the sum over $s$ is empty, $B_t^1=I_n$, and $Q_t^1=S_t$; hence no bound on the information in the action kernel is needed in this case.
When $\ell\geq2$ and $\sfA$ is finite, each of the $\ell-1$ terms satisfies
$I(S_s;A_s)\leq\log\abs{\sfA}$.
For the continuous action model, $(S_s,\eta_s,\pi_s)$ is a regular
diffeomorphism channel with output $A_s$.
Hence \Cref{lemma:mutual_information_diffeo_capacity_bound} gives
\begin{align*}
    I(S_s;A_s)\leq\calC(A_s;\eta_s)
      +\E[\log(1/J_{\pi_s}(S_s,\eta_s))].
\end{align*}
The claim now follows.
\end{proof}

\subsection{\texorpdfstring
  {Proofs of Lower Bounds in \Cref{sec:results:HMMs} and \Cref{sec:results:ctrl_HMMs}}
  {Proofs of Lower Bounds in Section \ref*{sec:results:HMMs} and \ref*{sec:results:ctrl_HMMs}}}

We now re-state and prove 
our lower bound result \Cref{thm:lower_bound_worst_case}.

\LowerBound*
\begin{proof}
Set $\mathsf{G}:=\{0,\dots,N-1\}$,
let $\{X_t\}_{t\in\N}$ be iid uniform on $\mathsf{G}$, and set $S_t:=(X_t,X_{t+1})$.
Independently, draw iid $E_t\sim\mathrm{Bern}(p_k)$
with $p_k := 1/(k+1)$ and define:
\begin{align*}
    O_t=(D_t,Z_t),\qquad D_t:=X_{t+1}-X_t \pmod N,\qquad
    Z_t:=\begin{cases}X_t&\text{if }E_t=1,\\\bullet&\text{if }E_t=0.\end{cases}
\end{align*}
The process $(S_t, O_t)$ is an HMM
with $\abs{\sfS} = N^2$,
and the Markov chain $\bm{S}$ is strictly
stationary.
Furthermore, since $S_{0:t}$ depends on $X_{0:t+1}$ and $S_{t+2:\infty}$ depends on $X_{t+2:\infty}$, these two state sequences are independent.
Thus $\phi(2;\bm{S})=0$
and $\tau(\e; \bm{S}) \leq 2$.

We first show that for any $x_{t+1} \in \sfG$,
\begin{align}
    \KL{ \sfP(O_{t+1:t+H} \mid X_{t+1}=x_{t+1})}{ \sfP(O_{t+1:t+H}) } = (1 - q_k^H) \log{N}, \quad q_k := 1 - p_k. \label{eq:lower_bound_intermediate_KL}
\end{align}
To do this, we compute for $x_{t+1} \in \sfG$
and $o_{t+1:t+H} := \{ (d_{t+\ell}, z_{t+\ell}) \}_{\ell=1}^{H} \in \mathrm{supp}( \sfP( O_{t+1:t+H} \mid X_{t+1} = x_{t+1}))$,
\begin{align*}
    \sfP( O_{t+1:t+H} = o_{t+1:t+H} \mid X_{t+1} = x_{t+1}) = \sfP( D_{t+1:t+H} = d_{t+1:t+H}, Z_{t+1:t+H} = z_{t+1:t+H} \mid X_{t+1}=x_{t+1}).
\end{align*}
First, if $z_{t+1:t+H} = \bullet^H$,
then we have:
\begin{align*}
    \sfP( D_{t+1:t+H} = d_{t+1:t+H}, Z_{t+1:t+H} = \bullet^H \mid X_{t+1}=x_{t+1}) =
    \sfP( D_{t+1:t+H} = d_{t+1:t+H}, Z_{t+1:t+H} = \bullet^H ) ,
\end{align*}
since if
$Z_{t+1:t+H} = \bullet^H$, then
the future values of $D_{t+1:t+H}$ 
have the same distribution independent of 
whether or not
$X_{t+1}$ is known.
Next, when $z_{t+1:t+H} \neq \bullet^H$,
observe that we can reconstruct $x_{t+1}$ from
$o_{t+1:t+H}$, since letting $\ell \in [H]$
be such that $z_{t+\ell} \neq \bullet$,
\begin{align*}
    z_{t+\ell} - \sum_{u=t+1}^{t+\ell-1} d_u = x_{t+1} \pmod N.
\end{align*}
Hence, $\sfP( O_{t+1:t+H} = o_{t+1:t+H} \mid X_{t+1}=x_{t+1}') = 0$ for all $x_{t+1}' \neq x_{t+1}$, and therefore:
\begin{align*}
    \sfP( O_{t+1:t+H}=o_{t+1:t+H}) = 
    \frac{1}{N} \sum_{i=0}^{N-1} \sfP( O_{t+1:t+H}=o_{t+1:t+H} \mid X_{t+1} = i ) = 
    \frac{1}{N} \sfP( O_{t+1:t+H}=o_{t+1:t+H} \mid X_{t+1} = x_{t+1} ).
\end{align*}
Therefore:
\begin{align*}
    &\KL{ \sfP(O_{t+1:t+H} \mid X_{t+1}=x_{t+1})}{ \sfP(O_{t+1:t+H}) } \\
    &= \sum_{o_{t+1:t+H} \in \mathrm{supp}(\sfP(O_{t+1:t+H} \mid X_{t+1}=x_{t+1}))} \sfP(O_{t+1:t+H} = o_{t+1:t+H} \mid X_{t+1}=x_{t+1}) \log\frac{\sfP(O_{t+1:t+H} = o_{t+1:t+H} \mid X_{t+1}=x_{t+1})}{\sfP(O_{t+1:t+H} = o_{t+1:t+H}) } \\
    &= \sfP( Z_{t+1:t+H} \neq \bullet^H \mid X_{t+1} = x_{t+1}) \cdot \log{N} \\
    &= (1 - q_k^H) \log{N}.
\end{align*}

Now, define the event for $t \geq k$:
\begin{align*}
    A_t:=\{\exists s\in\{0,\dots,t-k\} \mid E_s=1\}
    \cap\{E_{t-k+1}=\cdots=E_t=0\},
    \qquad \Pr(A_t)=(1-q_k^{t-k+1})q_k^k.
\end{align*}
Observe that on $A_t^c$, we have that:
\begin{align*}
    \sfP( O_{t+1:t+H} \mid O_{0:t} ) = \sfP( O_{t+1:t+H} \mid O_{t-k+1:t} ).
\end{align*}
To analyze the behavior on $A_t$, 
for each realization $o_{0:t}$ in $A_t$, let $x_{t+1}' \equiv x_{t+1}'(o_{0:t})$ be such that
$\sfP( X_{t+1} = x'_{t+1}(o_{0:t}) \mid O_{0:t} = o_{0:t}) = 1$.
We then have on $A_t$:
\begin{align*}
    \sfP( O_{t+1:t+H} \mid O_{0:t} ) = \sfP( O_{t+1:t+H} \mid X_{t+1} = x_{t+1}'), \quad \sfP( O_{t+1:t+H} \mid O_{t-k+1:t} ) = \sfP( O_{t+1:t+H} ).
\end{align*}
Putting these two cases together:
\begin{align*}
    &\E[ \KL{ \sfP( O_{t+1:t+H} \mid O_{0:t})}{ \sfP(O_{t+1:t+H} \mid O_{t-k+1:t})} ] \\
    &= \E[ \KL{ \sfP( O_{t+1:t+H} \mid O_{0:t})}{ \sfP(O_{t+1:t+H} \mid O_{t-k+1:t})} \ind\{ A_t \} ] \\
    &= \E[ \KL{ \sfP( O_{t+1:t+H} \mid X_{t+1} = x'_{t+1})}{ \sfP(O_{t+1:t+H})} \ind\{ A_t \} ] \\
    &= (1-q_k^H) \log{N} \cdot  \Pr( A_t ) \\
    &= (1-q_k^H) (1-q_k^{t-k+1}) q_k^k \log{N},
\end{align*}
where the second to last equality uses 
\eqref{eq:lower_bound_intermediate_KL}.
Therefore,
\begin{align*}
    R_{T,k}(\bm{O}_H; \bm{O}) &= \frac{1}{T} \sum_{t=k}^{T+k-1} \E \left[ \KL{\sfP( O_{t+1:t+H} \mid O_{0:t} )}{ \sfP(O_{t+1:t+H} \mid O_{t-k+1:t}) } \right] \\
    &= (1-q_k^H) q_k^k \log{N} \cdot \frac{1}{T} \sum_{t=k}^{T+k-1} (1 - q_k^{t-k+1}) \\
    &\geq (1-q_k^H) q_k^k \log{N} \cdot \frac{1}{k}\sum_{j=1}^{k} (1-q_k^j) = (1-q_k^H) q_k^{2k} \log{N},
\end{align*}
where the last inequality holds since $T \geq k$ and $j \mapsto 1-q_k^j$ 
is an increasing sequence.
Now we finish by observing the elementary inequalities:
\begin{align*}
    q_k^k = \left(1 + \frac{1}{k}\right)^{-k} \geq e^{-1}, \quad 1-q_k^H \geq \frac{1}{2} \min\left\{1, \frac{H}{k}\right\}.
\end{align*}

\end{proof}

Next, we re-state and prove \Cref{thm:action_prediction_lower_bound}.
\ActionPredictionriskLowerBound*
\begin{proof}
Define $p_k:=1/(k+1)$ and $q_k:=1-p_k$.
Let $B,C$ be independent $\Unif(\{-1, +1\})$ random variables,
$E_t \sim \mathrm{Bern}(p_k)$, and
$W_t \sim \Unif([-1/2,1/2]^2)$, 
with all these random variables mutually independent of each other and across time.
Consider the state $S_t=(S_{t,1},S_{t,2}) \in \R^2$, initialized at $S_0=(4B,4C)$, and the following update rules:
\begin{align*}
    A_t &= (\sgn(S_{t,1}), E_t\sgn(S_{t,2})), \\
    S_{t+1} &= (A_{t,1}, \sgn(S_{t,2})+A_{t,2}) + W_t, \\
    O_t &= \begin{cases}
        (\sgn(S_{t,1}),\sgn(S_{t,2})), & \norm{S_t}_\infty>3, \\
        (0,0), & \text{otherwise}.
    \end{cases}
\end{align*}
Here $\sgn(0) \equiv 1$, and
$\sfA=\{-1,1\}\times\{-1,0,1\}$.
This is a Ctrl-HMM satisfying the assumptions of \Cref{thm:action_prediction_diffeo}
with $\ell=1$ and $n=2$: the state update has additive noise independent of
$(S_t,A_t)$, and the noise $W_t$ is sufficiently absolutely continuous (cf.~\Cref{def:noise_regularity}),
and hence it is clear that $((S_t, A_t), W_t, f_t)$ is a regular diffeomorphism channel (cf.~\Cref{def:diffeo_channel}) with
$f_t((s, a), w) := (a_1, \sgn(s_2) + a_2) + w$.

We now claim that $\sgn(S_{t,1})=B$ and $\sgn(S_{t,2})=C$ for every $t\geq0$ almost surely.
The claim holds at $t=0$ because $S_0=(4B,4C)$.
For the induction step, suppose it holds at time $t$.
The action and state update rules then give
\begin{align*}
    A_t=(B,E_tC), \qquad S_{t+1}=(B,(1+E_t)C)+W_t.
\end{align*}
Since $B,C\in\{-1,1\}$, $E_t\in\{0,1\}$, and $\norm{W_t}_\infty\leq1/2$ almost surely,
\begin{align*}
    B S_{t+1,1}=1+B W_{t,1}\geq\frac12,
    \qquad C S_{t+1,2}=1+E_t+C W_{t,2}\geq\frac12.
\end{align*}
Thus the signs remain $B$ and $C$ at time $t+1$, completing the induction.

Moreover, $\norm{S_0}_\infty=4>3$, whereas the displayed state update gives
$\norm{S_{t+1}}_\infty\leq5/2<3$ for every $t\geq0$ almost surely.
Consequently,
\begin{align*}
    S_t &= (B,(1+E_{t-1})C)+W_{t-1}, \quad t\geq1, \\
    A_t &= (B,E_tC), \quad O_0=(B,C), \quad O_t=(0,0), \quad t\geq1.
\end{align*}
We now record a key consequence of these update
rules, which is that for $0 \leq s \leq t$,
\begin{align*}
    H(B, C \mid A_{s:t}) = q_k^{t-s+1} \log{2}.
\end{align*}
This holds due to the following:
observe that $A_{s:t}$ always reveals $B$,
and reveals $C$ as well unless $E_{s:t} = 0$;
when $E_{s:t} = 0$, which happens with probability $q_k^{t-s+1}$, then $C \mid A_{s:t}$
is $\Unif(\{-1, +1\})$.

We now compute $R_{T,k}(\bm{A}_H; \bm{O})$.
For every $t\geq k$, the full observation history reveals $(B,C)$,
whereas $O_{t-k+1:t}$ is identically zero.
Consequently,
\begin{align*}
    I(A_{t:t+H-1};O_{0:t-k}\mid O_{t-k+1:t}) &= I(A_{t:t+H-1}; B, C) \\
    &= H(B, C) - H(B, C \mid A_{t:t+H-1}) \\
    &= \log{4} - q_k^H \log{2} = (2 - q_k^H) \log{2} \geq \log{2},
\end{align*}
and therefore we have:
\begin{align*}
     R_{T,k}(\bm A_H;\bm O) \geq \log{2}.
\end{align*}

We next compute $R_{T,k}(\bm{A}_H; \bm{O}^{\mathrm{ctrl}})$. For every $t \geq k$,
the information present in
$O_{0:t-k}^{\mathrm{ctrl}}$ consists of $(B, C)$ and the actions $A_{0:t-k-1}$.
On the other hand, the information in 
$O_{t-k+1:t}^{\mathrm{ctrl}}$ consists of
only the actions $A_{t-k:t-1}$.
Therefore:
\begin{align*}
    I(A_{t:t+H-1};O^{\mathrm{ctrl}}_{0:t-k}\mid O^{\mathrm{ctrl}}_{t-k+1:t}) &\,\,=\,\, I( A_{t:t+H-1}; B, C, A_{0:t-k-1} \mid A_{t-k:t-1} ) \\
    &\stackrel{(a)}{=} I( A_{t:t+H-1}; B, C \mid A_{t-k:t-1} ) 
    + I( A_{t:t+H-1}; A_{0:t-k-1} \mid B, C, A_{t-k:t-1} ) \\
    &\stackrel{(b)}{=} I( A_{t:t+H-1}; B, C \mid A_{t-k:t-1} ) \\
    &\,\,=\,\, H(B, C \mid A_{t-k:t-1} ) - H(B, C \mid A_{t-k:t+H-1}) \\
    &\,\,=\,\, q_k^k \log{2} - q_k^{k+H} \log{2} = q_k^k(1 - q_k^H) \log{2},
\end{align*}
where (a) follows from the chain rule for MI
and (b) holds since
each $A_{s:t} = f_{s,t}(B, C, E_{s:t})$
for some measurable $f_{s,t}$,
and hence since $E_{0:\infty}$ are all independent,
we have 
$A_{t:t+H-1} \perp A_{0:t-k-1} \mid (B, C, A_{t-k:t-1})$.
To finish, we have the bounds $q_k^k=(1+1/k)^{-k}\geq e^{-1}$ and $p_k \geq 1/(2k)$,
and therefore since $H\leq k$:
\begin{align*}
    \frac{H}{2ek}
    \leq Hp_k q_k^k 
    \leq Hp_k q_k^{H-1}
    \stackrel{(a)}{\leq} 1-q_k^H=p_k\sum_{j=0}^{H-1}q_k^j
    \leq Hp_k\leq\frac{H}{k},
\end{align*}
where (a) follows since each of the $H$ summands in $\sum_{j=0}^{H-1}q_k^j$ is at least $q_k^{H-1}$.
Hence $H/(2e^2k)\leq q_k^k(1-q_k^H)\leq H/k$,
showing that $R_{T,k}(\bm{A}_H; \bm{O}^{\mathrm{ctrl}}) \asymp H/k$.
\end{proof}

\subsection{Exponential Convergence for Kalman Filters}

The remainder of this section is devoted to the proof of
\Cref{thm:LDS_avg_risk}.

\subsubsection{Controlling Average Risk via the Thompson Metric}

For $t \geq k$, we define the following matrices:
\begin{align}
    \Gamma_t := \Cov(O_{t+1:t+H} \mid O_{0:t}), \quad \Gamma_t^{(k)} := \Cov(O_{t+1:t+H} \mid O_{t-k+1:t}), \label{eq:LDS_obs_cov}
\end{align}
which we note are \emph{deterministic} covariance matrices
(i.e., they do not depend on the specific realization of
$O_{0:t}$ nor $O_{t-k+1:t}$, respectively).
We first verify that
both $\Gamma_t$ and $\Gamma_t^{(k)}$ are positive definite.
First, we write:
\begin{align*}
    O_{t+1:t+H}=(C_{t+1}S_{t+1},\dots,C_{t+H}S_{t+H})+V_{t+1:t+H}.
\end{align*}
The future observation noise $V_{t+1:t+H}$ is independent of
$(S_{t+1:t+H},O_{0:t})$ and has covariance $\calV_{t+1,H}\succ0$.
Consequently, for either
$\calF_t=\sigma(O_{0:t})$ or $\calF_t=\sigma(O_{t-k+1:t})$,
\begin{align*}
    \Cov(O_{t+1:t+H}\mid\calF_t)
    &=\Cov((C_{t+1}S_{t+1},\dots,C_{t+H}S_{t+H})\mid\calF_t)+\calV_{t+1,H}\succcurlyeq\calV_{t+1,H}\succ0.
\end{align*}
Thus $\Gamma_t$ and $\Gamma_t^{(k)}$
both have full rank.

\begin{myprop}
\label{prop:LDS_risk_decomp_exact}
For $t \geq k$, let
$\Gamma_t$ and $\Gamma_t^{(k)}$ be as defined in
\eqref{eq:LDS_obs_cov}.
We have that:
\begin{align*}
    R_{T,k}(\bm{O}_H; \bm{O}) = \frac{1}{2T}\sum_{t=k}^{T+k-1} \log \frac{\det(\Gamma_t^{(k)})}{\det(\Gamma_t)}.
\end{align*}
\end{myprop}
\begin{proof}
We know that both
\begin{align*}
    \Law( O_{t+1:t+H} \mid O_{0:t} ), \quad \Law( O_{t+1:t+H} \mid O_{t-k+1:t})
\end{align*}
are Gaussian distributions in $\R^{Hp}$.
Furthermore, since both $\Gamma_t, \Gamma_t^{(k)}$
are positive definite, we may
use the Gaussian KL divergence formula to compute:
\begin{align*}
    &\E[ \KL{\sfP(O_{t+1:t+H} \mid O_{0:t})}{ \sfP(O_{t+1:t+H} \mid O_{t-k+1:t}) } ] \\
    &\quad =
\frac{1}{2}
\left[
\Tr\left((\Gamma_t^{(k)})^{-1}\Gamma_t\right)
-Hp
+\log\frac{\det(\Gamma_t^{(k)})}{\det(\Gamma_t)}
+\E\norm{ \E[O_{t+1:t+H} \mid O_{0:t}] - \E[ O_{t+1:t+H} \mid O_{t-k+1:t} ] }_{(\Gamma_t^{(k)})^{-1}}^2
\right].
\end{align*}
Put $Z_t := O_{t+1:t+H}$.
We have that by the tower property
\begin{align*}
    \E[ \ip{\E[ Z_t \mid O_{0:t}]}{ \E[ Z_t \mid O_{t-k+1:t}]}_{(\Gamma_t^{(k)})^{-1}} ] &= \E\norm{ \E[Z_t \mid O_{t-k+1:t}] }^2_{(\Gamma_t^{(k)})^{-1}},
\end{align*}
and therefore by the law of total covariance (i.e., $\E[ \Cov(X \mid \calF) ] = \Cov(X) - \Cov(\E[X \mid \calF])$),
\begin{align*}
    \E\norm{ \E[O_{t+1:t+H} \mid O_{0:t}] - \E[ O_{t+1:t+H} \mid O_{t-k+1:t} ] }_{(\Gamma_t^{(k)})^{-1}}^2 &= \E\norm{ \E[Z_t \mid O_{0:t}] }^2_{(\Gamma_t^{(k)})^{-1}} - \E\norm{ \E[Z_t \mid O_{t-k+1:t}] }^2_{(\Gamma_t^{(k)})^{-1}} \\
    &= Hp - \Tr( \Gamma_t (\Gamma_t^{(k)})^{-1} ).
\end{align*}
Plugging this expression into the Gaussian
KL divergence formula above yields the result.
\end{proof}

Now we define:
\begin{align}
    P_t
    := \Cov(S_{t+1} \mid O_{0:t}), \quad
    P_t^{(k)}
    := \Cov(S_{t+1} \mid O_{t-k+1:t}), \label{eq:LDS_state_cov_cond_obs}
\end{align}
where $P_t^{(k)}$ is defined for $t \geq k$, and
where both covariances are deterministic matrices that do not depend on the realization of
$O_{0:t}$ and $O_{t-k+1:t}$, respectively.
Both $P_t$ and $P_t^{(k)}$ can be computed using standard Kalman filter Riccati recursions, which we now review.

Suppose that at some arbitrary time 
$t \in \N$, our
belief over $S_t$  \emph{before observing $O_t$} is $\sfN( \mu_t, \Gamma_t )$. Now, we observe observation $O_t$, and we want to
(a) incorporate $O_t$ to update our belief about $S_t$, and (b) advance our belief about $S_t \to S_{t+1}$;
together (a) and (b) yield
our new belief $\sfN( \mu_{t+1}, \Gamma_{t+1})$ over $S_{t+1}$ \emph{before observing $O_{t+1}$}.
These are precisely the two fundamental updates in Kalman filtering. Ignoring the mean update since we only need to track covariances, the covariance is updated as:
\begin{align}
    \Gamma_{t+1} &= \sfR_t(\Gamma_t), \nonumber\\
    \sfR_t(P) &:= A_t P A_t^\T - A_t P C_t^\T (C_t P C_t^\T + \calV_t)^{-1} C_t P A_t^\T + \calW_t,
    \quad P \in \calS^n_{\geq 0}. \label{eq:riccati}
\end{align}
Here, $\sfR_t(\cdot)$ is the discrete-time Riccati operator at time $t \in \N$.
For $t,\ell\in\N$, write
\begin{align}
    \sfF_{t,\ell} := \sfR_{t+\ell-1}\circ\cdots\circ\sfR_t
    \quad(\ell\geq1),\qquad \sfF_{t,0}:=\mathrm{Id}.
    \label{eq:riccati_composition}
\end{align}
These maps are continuous on $\calS^n_{\geq0}$, since $\calV_t\succ0$.
We use this update rule to derive both $P_t$ and $P_t^{(k)}$.
To start, $P_t$ uses the prior distribution over $S_0$ before observing $O_0$, which is $\sfN(0, \Gamma_0)$, and applies the Riccati updates at times $0,\ldots,t$: $P_t = \sfF_{0,t+1}(\Gamma_0)$.
On the other hand, $P_t^{(k)}$ uses the prior distribution over $S_{t-k+1}$ before observing $O_{t-k+1}$ and applies the Riccati updates at times $t-k+1,\ldots,t$: $P_t^{(k)} = \sfF_{t-k+1,k}(\Sigma_{t-k+1})$,
where $\Sigma_t := \Cov(S_t)$ for $t \in \N$.
One particular equivalent expression for the Riccati operator
which is valid when the input $P \succ 0$ 
comes from the matrix inversion lemma:
\begin{align}
    \sfR_t(P) = A_t ( P^{-1} + C_t^\T \calV_t^{-1} C_t)^{-1} A_t^\T + \calW_t, \quad P \in \calS^{n}_{> 0}. \label{eq:riccati_matrix_inversion_lemma}
\end{align}
This will be useful in the sequel.

We next define a metric over positive
semidefinite matrices, which we will use to measure discrepancies between $P_t$ and $P_t^{(k)}$. We remark that under our assumptions,
the state covariances are not necessarily positive definite, and can be supported on lower-dimensional subspaces, as illustrated by the following example.
\begin{rmk}
The state covariances $P_t$ and $P_t^{(k)}$ need only be positive semidefinite under
\Cref{assmp:time_varying_kalman_filter}.
For instance, define $u := 1/\sqrt{2} \cdot \ind$ and $\Pi_u := uu^\T$.
Consider the time-invariant system with $n=p=2$:
\begin{align*}
    A_t = \Pi_u,\qquad
    \calW_t =\Pi_u,\qquad
    C_t=I_2,\qquad \calV_t=I_2,\qquad \Gamma_0=I_2.
\end{align*}
For $m=1$, the controllability, observability, and
input-output matrix are:
\begin{align*}
    \euC_{t,1}=\Pi_u,\qquad
    \euO_{t,1}=I_2,\qquad \euT_{t,1}=0_{2\times2}.
\end{align*}
Hence the matrices from \Cref{assmp:time_varying_kalman_filter} are:
\begin{align*}
    M_{t,1}=\Pi_u,\qquad \Omega_{t,1}=I_2,\qquad
    \Upsilon_{t,1}=\Pi_u,\qquad
    M_{t,1}\Omega_{t,1}^{-1}M_{t,1}^\T=\Pi_u.
\end{align*}
Therefore \Cref{assmp:time_varying_kalman_filter} holds with $m=1$ and $\eta=1$.
The conditional uncertainty lies along $\operatorname{span}\{u\}$:
$P_t=a_t\Pi_u$ for every $t\geq0$, and
$P_t^{(k)}=a_t^{(k)}\Pi_u$ for every $t\geq k\geq1$, with
$a_t,a_t^{(k)}>0$.
\end{rmk}

To define this metric, we start with the Thompson metric over $\calS^n_{>0}$~\cite{thompson1963certain,levy2016contraction}:
\begin{align}
    \rmd_\infty(A,B)
    := \opnorm{\log(A^{-1/2}BA^{-1/2})},
    \quad A,B\in\calS^n_{>0}. \label{eq:thompson_metric}
\end{align}
For positive semidefinite matrices, we use the extension
\begin{align}
    \rmd_\infty(A,B)
    :=\inf\{\delta\geq0 \mid e^{-\delta}A\preccurlyeq B\preccurlyeq e^\delta A\},
    \quad A,B\in\calS^n_{\geq0},
    \label{eq:thompson_metric_psd}
\end{align}
with $\inf\varnothing=+\infty$. This agrees with \eqref{eq:thompson_metric}
when $A,B\succ0$. 
One key property of the Thompson metric is that it is invariant under congruence:
\begin{align}
    \rmd_\infty( M A M^\T, M B M^\T ) = \rmd_\infty(A, B), \quad A, B \in \calS^n_{\geq 0}, \,\, M \in \mathrm{GL}_n, \label{eq:thompson_congruence}
\end{align}
where $\mathrm{GL}_n$ denotes the space of $n \times n$ invertible matrices.
Furthermore it is straightforward to check that
for every $h>0$,
\begin{align}
    \rmd_\infty(A+hI,B+hI)\leq\rmd_\infty(A,B),
    \label{eq:thompson_regularization}
\end{align}
which we will utilize in the sequel.

\begin{myprop}
\label{prop:LDS_risk_decomp}
Let $P_t, P_t^{(k)}$ be as defined in \eqref{eq:LDS_state_cov_cond_obs}.
We have:
\begin{align*}
    R_{T,k}(\bm{O}_H;\bm{O})
    \leq
    \frac{\min\{Hp,n\}}{2T}
    \sum_{t=k}^{T+k-1}
    \rmd_\infty(P_t,P_t^{(k)}).
\end{align*}
\end{myprop}
\begin{proof}
Define the future noise $\e_{t,H} \in \R^{pH}$ by its $p$-dimensional blocks:
\begin{align*}
    [\varepsilon_{t,H}]_i
    :=C_{t+i}\sum_{j=1}^{i-1}\Phi(t+i,t+j+1)W_{t+j}+V_{t+i},
    \qquad i\in[H],
\end{align*}
where the sum is zero for $i=1$. 
Then we have:
\begin{align*}
    O_{t+1:t+H}
    =
    \euO_{t+1,H} S_{t+1}
    +
    \varepsilon_{t,H},
    \qquad
    \Lambda_{t,H}
    :=
    \Cov(\varepsilon_{t,H}) = \euT_{t+1,H}\euT_{t+1,H}^\T+\calV_{t+1,H}.
\end{align*}
Since $\calV_{t+1,H}\succ0$, we have $\Lambda_{t,H}\succ0$.
Furthermore,
$\varepsilon_{t,H}$ depends only on
$V_{t+1:t+H}$ and $W_{t+1:t+H-1}$,
and is therefore independent of
$(S_{t+1},O_{0:t})$. Hence,
\begin{align*}
    \Cov(O_{t+1:t+H}\mid O_{0:t})
    =
    \euO_{t+1,H} P_t\euO_{t+1,H}^\T+\Lambda_{t,H}, \quad
    \Cov(O_{t+1:t+H}\mid O_{t-k+1:t})
    =
    \euO_{t+1,H} P_t^{(k)}\euO_{t+1,H}^\T+\Lambda_{t,H}.
\end{align*}
By \Cref{prop:LDS_risk_decomp_exact}
and Sylvester's determinant theorem,
defining $J_{t,H}
    :=
    \euO_{t+1,H}^\T\Lambda_{t,H}^{-1}\euO_{t+1,H}
    \in\R^{n\times n}$, 
\begin{align*}
    R_{T,k}(\bm{O}_H;\bm{O})
    &=
    \frac{1}{2T}
    \sum_{t=k}^{T+k-1}
    \log
    \frac{
        \det(\euO_{t+1,H} P_t^{(k)}\euO_{t+1,H}^\T+\Lambda_{t,H})
    }{
        \det(\euO_{t+1,H} P_t\euO_{t+1,H}^\T+\Lambda_{t,H})
    }\\
    &=
    \frac{1}{2T}
    \sum_{t=k}^{T+k-1}
    \log
    \frac{
        \det(
            \Lambda_{t,H}^{-1/2}
            \euO_{t+1,H} P_t^{(k)}
            \euO_{t+1,H}^\T
            \Lambda_{t,H}^{-1/2}
            +I_{pH}
        )
    }{
        \det(
            \Lambda_{t,H}^{-1/2}
            \euO_{t+1,H} P_t
            \euO_{t+1,H}^\T
            \Lambda_{t,H}^{-1/2}
            +I_{pH}
        )
    }\\
    &=
    \frac{1}{2T}
    \sum_{t=k}^{T+k-1}
    \log
    \frac{
        \det(J_{t,H}^{1/2}P_t^{(k)}J_{t,H}^{1/2}+I_n)
    }{
        \det(J_{t,H}^{1/2}P_tJ_{t,H}^{1/2}+I_n)
    }.
\end{align*}
Let $\delta_t := \rmd_\infty(P_t,P_t^{(k)})$,
and assume that $\delta_t$ is finite for all $t \in \{k, \dots, T+k-1\}$ (otherwise there is nothing to prove).
Since
$
    \sigma(O_{t-k+1:t})
    \subseteq
    \sigma(O_{0:t})$,
conditioning on $O_{0:t}$ provides at least as much information about
$S_{t+1}$ as conditioning on $O_{t-k+1:t}$.
Formally, by the conditional law of total covariance,
\begin{align*}
    P_t^{(k)}
    &=
    \Cov(S_{t+1}\mid O_{t-k+1:t})\\
    &=
    \E[
        \Cov(S_{t+1}\mid O_{0:t})
        \mid O_{t-k+1:t}
    ]
    +
    \Cov(
        \E[S_{t+1}\mid O_{0:t}]
        \mid O_{t-k+1:t}
    )\\
    &\succcurlyeq
    \Cov(S_{t+1}\mid O_{0:t})
    =
    P_t,
\end{align*}
where we used that
$\Cov(S_{t+1}\mid O_{0:t})=P_t$
is deterministic.
By \eqref{eq:thompson_metric_psd}, we also have
$P_t^{(k)}\preccurlyeq e^{\delta_t}P_t$.
Hence,
\begin{align*}
    P_t
    \preccurlyeq
    P_t^{(k)}
    \preccurlyeq
    e^{\delta_t}P_t.
\end{align*}
Define
\begin{align*}
    M_t
    :=
    J_{t,H}^{1/2}P_tJ_{t,H}^{1/2},
    \qquad
    M_t^{(k)}
    :=
    J_{t,H}^{1/2}P_t^{(k)}J_{t,H}^{1/2}.
\end{align*}
Using
$M_t^{(k)}\preccurlyeq e^{\delta_t}M_t$,
we have
\begin{align*}
    \log
    \frac{\det(M_t^{(k)}+I_n)}
         {\det(M_t+I_n)}
    &\leq
    \log
    \frac{\det(e^{\delta_t}M_t+I_n)}
         {\det(M_t+I_n)}
    =
    \sum_{i=1}^{\rank(M_t)}
    \log
    \left(
        \frac{
            1+e^{\delta_t}\lambda_i(M_t)
        }{
            1+\lambda_i(M_t)
        }
    \right)
    \leq
    \rank(M_t)\delta_t,
\end{align*}
where the last inequality uses
$\frac{1+e^\delta\lambda}{1+\lambda}
    \leq e^\delta$
which holds for non-negative $\delta,\lambda$.
Finally,
\begin{align*}
    \rank(M_t)
    \leq
    \rank(J_{t,H})
    \leq
    \rank(\euO_{t+1,H})
    \leq
    \min\{Hp,n\}.
\end{align*}
Substituting this bound into the preceding display gives
\begin{align*}
    R_{T,k}(\bm{O}_H;\bm{O})
    \leq
    \frac{\min\{Hp,n\}}{2T}
    \sum_{t=k}^{T+k-1}
    \rmd_\infty(P_t,P_t^{(k)}),
\end{align*}
as claimed.
\end{proof}

\subsubsection{Convergence of Discrete-Time Riccati Operators in Thompson Metric}

Writing $P_t, P_t^{(k)}$ in terms of the Riccati compositions, and setting
$s=t-k+1$, yields the following identity:
\begin{align}
    \rmd_\infty(P_t,P_t^{(k)})
    =\rmd_\infty\bigl(\sfF_{0,t+1}(\Gamma_0),\sfF_{s,k}(\Sigma_s)\bigr)
    =\rmd_\infty\bigl(\sfF_{s,k}(\sfF_{0,s}(\Gamma_0)),\sfF_{s,k}(\Sigma_s)\bigr).
    \label{eq:thompson_riccati_decomposition}
\end{align}
Therefore, from \Cref{prop:LDS_risk_decomp}, our problem reduces to controlling
contraction of the composition of Riccati operators $\sfR_t$.
To proceed, we first state some key
properties of the Thompson metric.
\begin{mylemma}[{\citet[Thm.~4.4]{lee2008invariant}}]
\label{lemma:thompson_contraction}
Consider a general operator
over positive definite matrices:
$$
    \sfF(P) := M(P^{-1} + \Omega)^{-1} M^\T + \Upsilon, \quad P \succ 0.
$$
If $\Omega \succ 0$ and $\Upsilon\succ0$, then we have
for positive definite $X, Y$:
\begin{align*}
    \rmd_\infty(\sfF(X), \sfF(Y)) \leq \frac{\lambda_{\max}( M \Omega^{-1} M^\T)}{\lambda_{\min}(\Upsilon) + \lambda_{\max}(M \Omega^{-1} M^\T)} \rmd_\infty(X, Y).
\end{align*}
\end{mylemma}

Now we consider the covariance update for a more general time-varying LDS system (and hence we use state $Z_t$ and observation $Y_t$ to avoid notation
clash with $S_t, O_t$):
\begin{align*}
    Z_{t+1} &= F_t Z_t + \eta_t, \\
    Y_t &= G_t Z_t + \xi_t,
\end{align*}
where we assume that $(\eta_t, \xi_t)$ satisfies:
\begin{align*}
    \cvectwo{\eta_t}{\xi_t} \sim \sfN\left( 0, Q_{t,(\eta,\xi)} \right), \quad Q_{t,(\eta,\xi)} := \bmattwo{\Sigma_{t,\eta\eta}}{\Sigma_{t,\eta\xi}}{\Sigma_{t,\eta\xi}^\T}{\Sigma_{t,\xi\xi}}.
\end{align*}
Here we require only $Q_{t,(\eta,\xi)}\succcurlyeq0$ and
$\Sigma_{t,\xi\xi}\succ0$.
As usual, the noise vectors $(\eta_t, \xi_t)$ are assumed to be independent across time and of the initial state.
Again from Kalman filtering, the covariance $\Gamma_t$ of the belief of $Z_t$ before observing $Y_t$ is advanced to the covariance $\Gamma_{t+1}$ of the belief of $Z_{t+1}$ before observing $Y_{t+1}$ by
$\Gamma_t \to \Gamma_{t+1} = \sfR(\Gamma_t; F_t, G_t, Q_{t,(\eta,\xi)})$
with:
\begin{align}
    &\sfR(\Gamma; F_t, G_t, Q_{t,(\eta,\xi)})
    := F_t \Gamma F_t^\T + \Sigma_{t,\eta\eta}  - (F_t \Gamma G_t^\T + \Sigma_{t,\eta\xi})
        (G_t \Gamma G_t^\T + \Sigma_{t,\xi\xi})^{-1}
        (G_t \Gamma F_t^\T + \Sigma_{t,\eta\xi}^\T) \nonumber \\
    &\quad\quad\quad\quad = (F_t - \Sigma_{t,\eta\xi} \Sigma_{t,\xi\xi}^{-1} G_t)
        (\Gamma^{-1} + G_t^\T \Sigma_{t,\xi\xi}^{-1} G_t)^{-1} (F_t - \Sigma_{t,\eta\xi} \Sigma_{t,\xi\xi}^{-1} G_t)^\T
        + \Sigma_{t,\eta\eta}
        - \Sigma_{t,\eta\xi} \Sigma_{t,\xi\xi}^{-1} \Sigma_{t,\eta\xi}^\T,
        \label{eq:riccati_matrix_inversion}
\end{align}
where the equality \eqref{eq:riccati_matrix_inversion} follows from the matrix inversion lemma for $\Gamma\succ0$.
Note that this covariance update can be applied separately at each time $t$; in particular
$\sfR_t(\Gamma)$ from \eqref{eq:riccati} satisfies
\begin{align*}
    \sfR_t(\Gamma)=\sfR(\Gamma;A_t,C_t,\mathrm{blkdiag}(\calW_t,\calV_t)).
\end{align*}

\begin{myprop}[Thompson metric limits]
\label{prop:thompson_metric_limits}
Let $\{A_k\}_{k \geq 0}$
and $\{B_k\}_{k \geq 0}$ be two $\calS^n_{\geq 0}$-valued sequences,
and suppose both sequences converge:
$\lim_{k \to \infty} A_k = A_\infty$
and $\lim_{k \to \infty} B_k = B_\infty$
with $A_\infty, B_\infty \in \calS^n_{\geq 0}$.
Suppose that for every $k \in \N$, we have
$\rmd_\infty(A_k, B_k) \leq d_0$ for some $d_0 \geq 0$.
Then, we have $\rmd_\infty(A_\infty, B_\infty) \leq d_0$.
\end{myprop}
\begin{proof}
By the order characterization \eqref{eq:thompson_metric_psd}, for every $k$,
$e^{-d_0}A_k\preccurlyeq B_k\preccurlyeq e^{d_0}A_k$.
Since the positive semidefinite cone is closed, taking $k\to\infty$ gives
$e^{-d_0}A_\infty\preccurlyeq B_\infty\preccurlyeq e^{d_0}A_\infty$.
Applying \eqref{eq:thompson_metric_psd} again yields the claim.
\end{proof}

\begin{myprop}[Riccati is non-expansive]
\label{prop:riccati_nonexpansive}
For every $t\in\N$, we have
\begin{align*}
    \rmd_\infty(\sfR_t(X),\sfR_t(Y))\leq\rmd_\infty(X,Y),
    \qquad X,Y\in\calS^n_{\geq0}.
\end{align*}
\end{myprop}
\begin{proof}
For positive definite inputs, the matrix inversion lemma gives
\begin{align*}
    \sfR_t(\Gamma)=A_t(\Gamma^{-1}+C_t^\T\calV_t^{-1}C_t)^{-1}A_t^\T+\calW_t, \qquad \Gamma \succ 0.
\end{align*}
We define a smoothed version of this map for $\e>0$:
\begin{align*}
    \sfR_{t,\e}(\Gamma)
    :=A_t\bigl(\Gamma^{-1}+C_t^\T\calV_t^{-1}C_t+\e I_n\bigr)^{-1}A_t^\T
    +\calW_t+\e I_n.
\end{align*}
From \Cref{lemma:thompson_contraction},
\begin{align*}
    \rmd_\infty(\sfR_{t,\e}(X),\sfR_{t,\e}(Y))\leq\rmd_\infty(X,Y),
    \qquad X,Y\succ0.
\end{align*}
For each $\Gamma\succ0$, $\sfR_{t,\e}(\Gamma)\to\sfR_t(\Gamma)$ as $\e\to0^+$
by continuity.
Passing to the limit as $\e\to0^+$ with
\Cref{prop:thompson_metric_limits}
gives the claimed inequality for positive definite $(X, Y)$.

For $X,Y\succcurlyeq0$,
apply this conclusion to $X+hI_n,Y+hI_n$
for $h > 0$:
\begin{align*}
    \rmd_\infty\left( \sfR_t(X+hI_n), \sfR_t(Y+hI_n) \right) \leq \rmd_\infty(X+hI_n, Y+hI_n) \leq \rmd_\infty(X, Y),
\end{align*}
where the last inequality follows
from \eqref{eq:thompson_regularization}.
Passing to the limit as $h\to0^+$ with
\Cref{prop:thompson_metric_limits}
gives the claimed inequality for PSD $(X, Y)$.
\end{proof}

\Cref{prop:riccati_nonexpansive} states that each Riccati operator is
\emph{non-expansive}, but does not establish a strict contraction.
To obtain a uniform strict contraction, we adapt the block-update argument
of \cite{levy2016contraction} to each length-$m$ window and use
\Cref{assmp:time_varying_kalman_filter}.

\begin{mylemma}[Time-varying block update]
\label{lemma:riccati_properties}
Suppose that \Cref{assmp:time_varying_kalman_filter} holds for $(m,\eta)$.
For every $t\in\N$, the following hold:
\begin{enumerate}[label=(\alph*)]
    \item \emph{Riccati contraction:}
    For $X,Y\in\calS^n_{\geq0}$, we have
    \begin{align}
        \rmd_\infty(\sfF_{t,m}(X),\sfF_{t,m}(Y))
        \leq\rho\,\rmd_\infty(X,Y),
        \qquad \rho:=\frac{\eta}{1+\eta}.
        \label{eq:rho_m_definition}
    \end{align}
    \item \emph{Distance upper bound:}
    For any $X,Y\in\calS^n_{\geq0}$, we have
    \begin{align}
        \rmd_\infty(\sfF_{t,m}(X),\sfF_{t,m}(Y))
        \leq\log\left(\frac{1}{1-\rho}\right).
        \label{eq:distance_upper_bound}
    \end{align}
\end{enumerate}
\end{mylemma}
\begin{proof}
We adapt the block realization of \citep[Sec.\ 3]{levy2016contraction}
to time-varying coefficients, allowing singular covariance outputs.
We set up an equivalent state-space realization for the observation process $\bm{O}$ which will be utilized in the proof.
For every $s\in\N$, we realize $W_s=\calW_s^{1/2}\zeta_s$ with
$\zeta_s\sim\sfN(0,I_n)$ independent
both across time and of $S_0$ and the observation noises.
Fix an arbitrary starting time $t\in\N$. We define the corresponding block
observations $O_t^m$, standardized process noise $\bar{W}_t^m$, and observation noise $V_t^m$ as:
\begin{align*}
    O_t^m&:=(O_t,O_{t+1},\ldots,O_{t+m-1})\in\R^{pm},\\
    \bar W_t^m&:=(\zeta_t,\zeta_{t+1},\ldots,\zeta_{t+m-1})\in\R^{nm},\\
    V_t^m&:=(V_t,V_{t+1},\ldots,V_{t+m-1})\in\R^{pm}.
\end{align*}
With this notation, we have the following block state-space model:
\begin{subequations}\label{eq:blocked_LDS}
\begin{align}
    S_{t+m}&=\Phi(t+m,t)S_t+\euC_{t,m}\bar W_t^m,
    \label{eq:blocked_LDS_state}\\
    O_t^m&=\euO_{t,m}S_t+\euT_{t,m}\bar W_t^m+V_t^m.
    \label{eq:blocked_LDS_obs}
\end{align}
\end{subequations}
The covariance of the block noise is
\begin{align*}
    Q_{t,m}
    :=\Cov\left(\cvectwo{\euC_{t,m}\bar W_t^m}
        {\euT_{t,m}\bar W_t^m+V_t^m}\right)
    =\bmattwo{\euC_{t,m}\euC_{t,m}^\T}
        {\euC_{t,m}\euT_{t,m}^\T}
        {\euT_{t,m}\euC_{t,m}^\T}
        {\euT_{t,m}\euT_{t,m}^\T+\calV_{t,m}}.
\end{align*}
Given a Gaussian prior with covariance $\Gamma$ over $S_t$, conditioning on
$O_t^m$ and advancing to $S_{t+m}$ gives the covariance
$\sfR(\Gamma;\Phi(t+m,t),\euO_{t,m},Q_{t,m})$.
Alternatively, we can condition on the same observations \emph{sequentially} and
apply $\sfR_t,\ldots,\sfR_{t+m-1}$. Hence
\begin{align*}
    \sfF_{t,m}(\Gamma)
    =\sfR(\Gamma;\Phi(t+m,t),\euO_{t,m},Q_{t,m}).
\end{align*}
Using the matrix inversion equality \eqref{eq:riccati_matrix_inversion},
we can write, for $\Gamma\succ0$,
\begin{align}
    \sfF_{t,m}(\Gamma)
    =M_{t,m}(\Gamma^{-1}+\Omega_{t,m})^{-1}M_{t,m}^\T+\Upsilon_{t,m}.
    \label{eq:R_m_matrix_inversion_equality}
\end{align}

\paragraph{Part (a):}
We apply \Cref{lemma:thompson_contraction} after normalizing and regularizing
the output of \eqref{eq:R_m_matrix_inversion_equality}.
For $\e>0$, put:
\begin{align*}
    D_\e:=\Upsilon_{t,m}+\e I_n\succ0,\qquad
    \widehat M_\e:=D_\e^{-1/2}M_{t,m},
\end{align*}
and define for $\Gamma\succ0$,
\begin{align*}
    \widehat{\sfF}_\e(\Gamma)
    :=D_\e^{-1/2}\bigl(\sfF_{t,m}(\Gamma)+\e I_n\bigr)D_\e^{-1/2}
    =\widehat M_\e(\Gamma^{-1}+\Omega_{t,m})^{-1}\widehat M_\e^\T+I_n.
\end{align*}
\Cref{assmp:time_varying_kalman_filter} gives:
\begin{align*}
    \widehat M_\e\Omega_{t,m}^{-1}\widehat M_\e^\T
    \preccurlyeq\eta D_\e^{-1/2}\Upsilon_{t,m}D_\e^{-1/2}
    \preccurlyeq\eta I_n.
\end{align*}
Thus, by congruence invariance of the Thompson metric (cf.~\eqref{eq:thompson_congruence}) and
\Cref{lemma:thompson_contraction}, for $X,Y\succ0$,
\begin{align*}
    \rmd_\infty\bigl(\sfF_{t,m}(X)+\e I_n,\sfF_{t,m}(Y)+\e I_n\bigr)
    =\rmd_\infty\bigl(\widehat{\sfF}_\e(X),\widehat{\sfF}_\e(Y)\bigr)
    \leq\frac{\eta}{1+\eta}\rmd_\infty(X,Y)
    =\rho\,\rmd_\infty(X,Y).
\end{align*}
Passing to the limit as $\e\to0^+$
with \Cref{prop:thompson_metric_limits}
proves (a) for positive definite inputs $(X, Y)$.

For $X,Y\succcurlyeq0$,
apply this conclusion to $X+hI_n,Y+hI_n$:
\begin{align*}
    \rmd_\infty\left( \sfF_{t,m}(X+hI_n), \sfF_{t,m}(Y+hI_n) \right) \leq \rho\,\rmd_\infty(X + hI_n, Y + hI_n) \leq \rho\,\rmd_\infty(X, Y),
\end{align*}
where the last inequality follows from
\eqref{eq:thompson_regularization};
passing to the limit as $h\to0^+$ with
\Cref{prop:thompson_metric_limits} now yields
(a) for general PSD $(X, Y)$.

\paragraph{Part (b):}
For $\Gamma\succ0$, since $\Omega_{t,m}\succ0$, we have
\begin{align*}
    (\Gamma^{-1}+\Omega_{t,m})^{-1}\preccurlyeq\Omega_{t,m}^{-1}.
\end{align*}
Consequently, \eqref{eq:R_m_matrix_inversion_equality} and
\Cref{assmp:time_varying_kalman_filter} give
\begin{align*}
    \Upsilon_{t,m}
    \preccurlyeq\sfF_{t,m}(\Gamma)
    \preccurlyeq\Upsilon_{t,m}+M_{t,m}\Omega_{t,m}^{-1}M_{t,m}^\T
    \preccurlyeq(1+\eta)\Upsilon_{t,m}.
\end{align*}
By continuity, these bounds also hold for $\Gamma\succcurlyeq0$.
Therefore, for any $X,Y\succcurlyeq0$,
\begin{gather*}
    \left.
    \begin{aligned}
        \sfF_{t,m}(X)&\preccurlyeq(1+\eta)\Upsilon_{t,m}
            \preccurlyeq(1+\eta)\sfF_{t,m}(Y),\\
        \sfF_{t,m}(Y)&\preccurlyeq(1+\eta)\Upsilon_{t,m}
            \preccurlyeq(1+\eta)\sfF_{t,m}(X)
    \end{aligned}
    \right\}
    \implies (1+\eta)^{-1}\sfF_{t,m}(X)
        \preccurlyeq\sfF_{t,m}(Y)
        \preccurlyeq(1+\eta)\sfF_{t,m}(X).
\end{gather*}
The order characterization \eqref{eq:thompson_metric_psd} now yields
\begin{align*}
    \rmd_\infty(\sfF_{t,m}(X),\sfF_{t,m}(Y))
    \leq\log(1+\eta)=\log\left(\frac{1}{1-\rho}\right).
\end{align*}
\end{proof}

\begin{mycorollary}
\label{corollary:riccati_contraction}
Suppose that \Cref{assmp:time_varying_kalman_filter} holds for $(m,\eta)$.
For every $t,k\in\N$, we have
\begin{align*}
    \rmd_\infty(\sfF_{t,k}(X),\sfF_{t,k}(Y))
    \leq\rho^{\floor{k/m}}\rmd_\infty(X,Y),
    \qquad X,Y\in\calS^n_{\geq0},
\end{align*}
where $\rho=\eta/(1+\eta)$ is as in \eqref{eq:rho_m_definition}.
\end{mycorollary}
\begin{proof}
Write $k=mq+r$, where $q:=\floor{k/m}$ and $r:=k\bmod m$.
By \Cref{prop:riccati_nonexpansive}, followed by
\Cref{lemma:riccati_properties}, property (a), applied to the $q$ consecutive
blocks starting at $t,t+m,\ldots,t+(q-1)m$,
\begin{align*}
    \rmd_\infty(\sfF_{t,k}(X),\sfF_{t,k}(Y))
    &=\rmd_\infty\bigl(\sfF_{t+qm,r}(\sfF_{t,qm}(X)),
        \sfF_{t+qm,r}(\sfF_{t,qm}(Y))\bigr)\\
    &\leq\rmd_\infty(\sfF_{t,qm}(X),\sfF_{t,qm}(Y))\\
    &\leq\rho^q\rmd_\infty(X,Y).
\end{align*}
\end{proof}

\subsubsection{Proof of \Cref{thm:LDS_avg_risk} and \Cref{prop:time_varying_kalman_sufficient_conditions}}

We start with the proof of \Cref{thm:LDS_avg_risk}.
\begin{proof}[Proof of \Cref{thm:LDS_avg_risk}]
We start with the inequality from \Cref{prop:LDS_risk_decomp}:
\begin{align*}
    R_{T,k}(\bm{O}_H;\bm{O})
    \leq
    \frac{\min\{Hp,n\}}{2T}
    \sum_{t=k}^{T+k-1}
    \rmd_\infty(P_t,P_t^{(k)}).
\end{align*}
Since $k\geq m$, put $s=t-k+1$ and $X_s:=\sfF_{0,s}(\Gamma_0)$.
Then $P_t=\sfF_{s,k}(X_s)$ and $P_t^{(k)}=\sfF_{s,k}(\Sigma_s)$.
Invoking \Cref{corollary:riccati_contraction} for the remaining $k-m$ updates
starting at $s+m$, we obtain
\begin{align*}
    \rmd_\infty(P_t,P_t^{(k)})
    &=\rmd_\infty\bigl(\sfF_{s+m,k-m}(\sfF_{s,m}(X_s)),
        \sfF_{s+m,k-m}(\sfF_{s,m}(\Sigma_s))\bigr)\\
    &\leq\rho^{\floor{(k-m)/m}}
        \rmd_\infty\bigl(\sfF_{s,m}(X_s),\sfF_{s,m}(\Sigma_s)\bigr).
\end{align*}
Now \Cref{lemma:riccati_properties}, property (b), gives
\begin{align*}
    \rmd_\infty\bigl(\sfF_{s,m}(X_s),\sfF_{s,m}(\Sigma_s)\bigr)
    \leq\log\left(\frac{1}{1-\rho}\right).
\end{align*}
Hence:
\begin{align*}
    R_{T,k}(\bm{O}_H;\bm{O})
    \leq\frac12\min\{Hp,n\}\rho^{\floor{(k-m)/m}}
        \log\left(\frac{1}{1-\rho}\right).
\end{align*}
\end{proof}

We next transition to the proof of \Cref{prop:time_varying_kalman_sufficient_conditions}.
\begin{proof}[Proof of \Cref{prop:time_varying_kalman_sufficient_conditions}]
The coefficient bounds imply that
$\Phi(t+m,t)$, $\euO_{t,m}$, $\euC_{t,m}$, $\euT_{t,m}$,
$\calV_{t,m}$, and $\calV_{t,m}^{-1}$ are uniformly bounded in operator norm.
Moreover, $(\euT_{t,m}\euT_{t,m}^\T+\calV_{t,m})^{-1}
\preccurlyeq\calV_{t,m}^{-1}$, so $\sup_t\opnorm{M_{t,m}}<\infty$.
The uniform observability and controllability assumptions therefore give
constants $\alpha,\beta>0$ such that, for every $t$,
\begin{align*}
    \Omega_{t,m}
    \succcurlyeq
    \frac{\euO_{t,m}^\T\euO_{t,m}}
         {\opnorm{\euT_{t,m}}^2+\opnorm{\calV_{t,m}}}
    \succcurlyeq\alpha I_n, \qquad 
    \Upsilon_{t,m}
    \succcurlyeq
    \frac{\euC_{t,m}\euC_{t,m}^\T}
         {1+\opnorm{\euT_{t,m}}^2\opnorm{\calV_{t,m}^{-1}}}
    \succcurlyeq\beta I_n.
\end{align*}
Therefore, $\eta_m\leq(\alpha\beta)^{-1}
\sup_t\opnorm{M_{t,m}}^2<\infty$.
Furthermore, since $\Upsilon_{t,m}$ is invertible,
 $M_{t,m}\Omega_{t,m}^{-1}M_{t,m}^\T
\preccurlyeq\eta_m\Upsilon_{t,m}$ for every $t$
by the definition of $\eta_m$, proving the claim.
\end{proof}

\section{Additional Experiment Details}
\label{sec:appendix:experiments}

We provide additional details on the numerical methods and evaluation used in \Cref{sec:experiments}, as well as supporting details and additional experiments for each family of experiments.

\subsection{Prediction and Evaluation Methods}
\label{sec:appendix:experiments:kl}

\subsubsection{Evaluation Settings and Statistical Summaries}
\label{sec:appendix:experiments:filter_params}

We describe the parameters and additional information regarding the evaluations performed in \Cref{sec:experiments}. \Cref{tab:appendix:filter_kl} provides an overview of the main evaluation settings discussed below.

\begin{table}[!htbp]
    \centering
    \small
    \setlength{\tabcolsep}{4pt}
    \renewcommand{\arraystretch}{1.12}
    \renewcommand{\tabularxcolumn}[1]{m{#1}}
    \begin{tabularx}{\linewidth}{@{}>{\raggedright\arraybackslash}m{.18\linewidth}*{3}{>{\raggedright\arraybackslash}X}@{}}
    \toprule
    & \multicolumn{2}{c}{Observation prediction} & \\
    \cmidrule(lr){2-3}
    Setting: & Oscillator / radial & Dubins / pendulum & Action prediction \\
    \midrule
    Evaluation data & $256$ trajectories & $64$ trajectories & $1{,}024$ encounters \\
    Target indices & $[T,2T]$; $T=150,1000,10000$ & $[30,150]$ / $[100,150]$ & $29,49,\ldots,149$; before capture\\
    KL reference & Full observation history & Full observation history & Same model, $k=30$ \\
    PF particles $M$ & $32{,}768$ & $524{,}288$ & --- \\
    KL draws $L$ & $32{,}768$ & $32{,}768$ & $512$ \\
    Main summary method & Arithmetic mean & Interquartile mean & Arithmetic mean \\
    Main uncertainty bands & $95\%$ history-bootstrap intervals & Trajectory interquartile ranges & $95\%$ encounter-bootstrap intervals \\
    \bottomrule
    \end{tabularx}
    \caption{\textbf{Evaluation settings for \Cref{sec:experiments}.}
    The observation prediction studies in \Cref{sec:experiments:inverse_scaling,sec:experiments:nonlinear} use ten rounded, equally spaced target indices in the indicated intervals.
    In the observation columns, $M$ and $L$ apply only to PF comparisons.
    The oscillator population curves in \Cref{fig:inverse_context_scaling,fig:noise_forgetting,fig:appendix:pf_plateau} are computed analytically.
    The noise comparison in \Cref{fig:noise_forgetting} uses only the exact oscillator population risk \eqref{eq:oscillator_risk} and the numerical estimate of radial population risk \eqref{eq:radial_system_risk}.}
    \label{tab:appendix:filter_kl}
\end{table}

For each study, we match the evaluation targets and histories across all methods and contexts.
Additionally, we utilize $64$-bit floating-point arithmetic ({\tt float64}) for all calculations with the exception of the action networks, which utilize {\tt float32} as is standard for neural networks.

In the observation prediction experiments, we average the target scores within each trajectory. The inverse scaling cases (\Cref{sec:experiments:inverse_scaling}) use the arithmetic mean across all evaluated trajectories, while the non-linear experiments (\Cref{sec:experiments:nonlinear}) retain the middle $32$ of the $64$ sorted trajectory scores separately for each metric, method, and context. We additionally report the full arithmetic mean metrics for the non-linear experiments in \Cref{fig:appendix:nonlinear_all_trajectory}.

For open-loop action prediction (\Cref{sec:experiments:open_loop_action}), each encounter represents one sampled initial condition from which we roll out expert trajectories under the 14 different noise realizations discussed in \Cref{sec:experiments:action}. At each context length, we aggregate the target score as
$\bar s=\frac1N\sum_{i=1}^N\frac1{n_{i}}\sum_{j=1}^{n_{i}}s_{ij}$,
where $N$ counts the eligible trajectories, $n_{i}$ counts eligible targets within each trajectory $i$, and $s_{ij}$ represents one target score. 

For the arithmetic means estimated from trajectories in \Cref{fig:inverse_context_scaling,fig:appendix:nonlinear_all_trajectory}, we use $2,000$ bootstrap resamples of the whole trajectories and show the $95\%$ percentile interval for each context length. In contrast, the action prediction results show $2{,}000$ bootstrap resamples of each encounter while the interquartile-mean results instead show the interquartile range (IQR).

\FloatBarrier

\subsubsection{Filtering Methods and Initialization}
\label{sec:appendix:experiments:filter_settings}

The oscillator studies use a KF and a PF while the radial, pendulum, and Dubins comparisons use an EKF and a PF.
We compute each forecast independently for each window length $k$ using matched initializations, and each filter processes only the retained observations.
To help address the issue of particle-weight degeneracy in the standard PF, we resample when the effective sample size $(\sum_m w_m^2)^{-1}$ falls below $M/2$. Particle counts are given in \Cref{tab:appendix:filter_kl}.

\paragraph{Oscillator and radial particle.}
At each filter start $a=t-k$, the oscillator filters are initialized from $\sfN(0,(1+a\sigma^2)I_2)$ while the radial filters use the unconditional radial law at time $a$ and a uniform bearing. 

\paragraph{Pendulum.} Each filter is initialized at its first observed angle with zero velocity mean and covariance $\operatorname{diag}(.08^2I_3,9I_3)$, in angle--velocity order.
We use the same observation-based initialization rule at every window start to avoid separately estimating the pendulum’s time-dependent joint state distribution.
Each filter's predictors use the dynamics and noise parameters defined in \eqref{eq:experiments:pendulum}.

\paragraph{Dubins.}
The Dubins filters receive positions but no expert actions. Instead, they propagate the zero-turning dynamics with position/heading diffusion amplitudes $(\sigma_{xy},\sigma_\theta)=(.01,.5)$, compared with the simulator's $(.005,.1)$.
The filters are initialized from the first two position observations with headings estimated from the displacement and positions given by the second observation. The initialized variances are given as $\pi^2/3$ and $.005^2$, respectively, which accounts for the significant uncertainty of the heading initialization.

\subsubsection{Action-Prediction Model and Training}
\label{sec:appendix:experiments:action_model}

The GRU context encoding and normalized target time are passed through a shared network with seven $256$-unit layers with SiLU activations. Then, two autoregressive action heads each containing two $64$-unit hidden layers parameterize the evader distribution and the pursuer distribution conditional on the evader action, respectively.

\paragraph{Action distributions.}
We write the normalized angular velocity controls as $u=\omega^e/\omega_{\max}$ and $v=\omega^p/\omega_{\max}$, where $\omega_{\max}=3\,\mathrm{rad/s}$, and let $q_e^h$ and $q_{p\mid e}^h$ denote the evader and conditional pursuer laws in \eqref{eq:action_prediction_pursuit_evader_factorization} in these normalized coordinates with encoded context $h$. Both the evader and conditional pursuer laws have atom masses $\alpha_a^h$ and $\beta_a^h(u)$ on $\mathcal A:=\{-1+j/128 \mid j=0,\ldots,256\}$ and continuous components with masses $\alpha_c^h$ and $\beta_c^h(u)$ and normalized densities $f_e^h$ and $f_{p\mid e}^h$, respectively. Additionally, the masses satisfy $\alpha_c^h+\sum_{a\in\calA}\alpha_a^h=1$ and $\beta_c^h(u)+\sum_{a\in\calA}\beta_a^h(u)=1$. The continuous components use an eight-bin rational-quadratic spline~\cite{durkan2019neural}. This gives the evader and conditional pursuer laws:
\begin{equation}
    \begin{aligned}
        q_e^h(u) =
        \begin{cases}
            \alpha_a^h, & u=a\in\calA,\\[2pt]
            \alpha_c^h f_e^h(u), & u\notin\calA,
        \end{cases}\qquad
        q_{p\mid e}^h(v\mid u) =
        \begin{cases}
            \beta_a^h(u), & v=a\in\calA,\\[2pt]
            \beta_c^h(u)f_{p\mid e}^h(v\mid u), & v\notin\calA.
        \end{cases}
    \end{aligned}
\end{equation}
These expressions give probability masses at atoms and probability densities elsewhere.

\paragraph{Training.}
We train with Adam using batches of $8{,}192$, a maximum of $640{,}000$ updates, and global gradient-norm clipping at $1$. The learning rate follows cosine decay from $10^{-3}$ to $3\times10^{-5}$ over $160{,}000$ updates, and then remains fixed for the rest of the iterations. We evaluate context-averaged validation NLL every $4{,}096$ updates and select the checkpoint with the lowest value.

\subsubsection{KL Computation}
\label{sec:appendix:experiments:population_kl}
\label{sec:appendix:experiments:filter_kl}
\label{sec:appendix:experiments:action_kl}

Recall that at a given observation target $O_t$, we define the full-history and last-$k$ predictive densities $p_t=\sfP(O_t\mid O_{0:t-1})$ and $p_{t,k}=\sfP(O_t\mid O_{t-k:t-1})$. The general formulation for the KL risk considered in the experiments is given in \eqref{eq:experiments:time_average}. We estimate the population risk $\E[\KL{p_t}{p_{t,k}}]$ for the oscillator and radial dynamics, while the filter risks instead use each method's own full-history forecast as the reference. Furthermore, action prediction replaces the full-history reference with the last-$30$ forecast.

\paragraph{Population risk.}
For the oscillator, the predictive laws are Gaussian. Hence with $\Gamma_{t,k}=\Var(O_t\mid O_{t-k:t-1})$, the scalar, one-step case of \Cref{prop:LDS_risk_decomp_exact} yields
\begin{equation}
    R_{T,k}^{\mathrm{osc},(n)}
    =\frac{1}{2n}\sum_{j=1}^n\log\frac{\Gamma_{t_j,k}}{\Gamma_{t_j,t_j}},
    \label{eq:appendix:oscillator_population_kl}
\end{equation}
and can be evaluated from the Kalman covariance recursion without any sampling.
Specifically for $0\leq k\leq t$, with $k=0$ denoting an empty history, the Kalman variance updates give
\begin{align*}
   \Gamma_{t,k}=\Var(O_t\mid O_{t-k:t-1})=\begin{cases}
   2+t\sigma^2,&k=0,1,\\
   2+2\sigma^2-\frac{1}{\Gamma_{t-2,k-2}},&2\leq k\leq t
   \end{cases}.
\end{align*}
When $\sigma=0$, the above simplifies to\begin{align*}
  \Gamma_{t,k}=1+\frac{1}{1+\floor{k/2}},
\end{align*}
where each recursive step incorporates one informative observation every two steps;
this yields \eqref{eq:oscillator_risk}.

For the radial model, we estimate the population KL using the difference between estimated predictive entropies. Given exact Bayesian forecasts, the last-$k$ history is contained in the full history, and hence the tower property gives
$\E\left[p_t(o)\mid O_{t-k:t-1}\right]=p_{t,k}(o)$. Expanding the KL and applying this identity yields
\begin{align*}
    \E[\KL{p_t}{p_{t,k}}]=\E[h(p_{t,k})-h(p_t)],
\end{align*}
where $h$ denotes the differential entropy.

We approximate both predictive observation densities with a Rao--Blackwellized particle filter (RBPF) which samples $32$ radial paths and represents the conditional bearing law on $G=2048,4096,8192$ points for $T=150,1000,10000$, respectively. The increased angular resolution with $T$ helps resolve the increasingly concentrated conditional bearing distributions in the radial dynamics.

At each observation radius, we represent the predictive density's angular dependence using a Fourier expansion through the 192nd harmonic,
denoted as $\hat{p}_{192}$, for efficient density evaluation.
We compute the Fourier coefficients by taking a discrete Fourier transform of the RBPF's predicted bearing probabilities averaged using normalized radial-particle weights on the $G$-point angular grid. We then multiply the bearing coefficients by the analytic Fourier coefficients of the Gaussian observation kernel and evaluate the truncated Fourier series to obtain $\hat{p}_{192}$.
Defining $u(\theta):=(\cos\theta,\sin\theta)^\T$ and the observation as $o=ru(\theta)$, where $r\geq 0$ is the radius and $\theta$ is the angle, we evaluate $h(p)$ as
\begin{align*}
    h(p)\approx-\int_{0}^\infty \int_{0}^{2\pi} \hat p_{192}(ru(\theta))\log\hat p_{192}(ru(\theta))r\,\rmd \theta\, \rmd r,
\end{align*}
which integrates over possible next observations. For the radial integral over $r$, 
we use 32-point Gauss–Hermite quadrature centered at radius \(1\) with scale \(0.1\), while we use a periodic trapezoidal rule with \(512\) angles for the angular integral over $\theta$.
For each history and target time, 
we use this procedure to compute
$h(p_{t,k})-h(p_t)$.
We then average these (signed) differences over the ten targets within each history and equally over the $256$ histories, giving the estimator in \eqref{eq:radial_system_risk}.

We verify the quadrature sensitivity to parameters by increasing the Gauss-Hermite rule to $48$ radial nodes and $1024$ angles while holding distributions fixed; this refinement changes the averaged KL estimate by less than $10^{-14}$ nats in our numerical checks.
Separately, we increase the radial particle count of the Rao-Blackwellized filter to $64$ particles and double the bearing-grid size, which led to a change of at most $4.17\times 10^{-7}$ nats across tested horizons and noise levels.

\paragraph{Gaussian and particle filters.}
Next, we consider the KL computation for the KF, EKF, and PF.
For a fixed filter $F$, trajectory $i$, and target time $t$, we write $q_t=q_t^{F,(i)}$ and $q_{t,k}=q_{t,k}^{F,(i)}$ for the predictive densities of $O_t$ based on the full history $O_{0:t-1}$ and the last $k$ observations $O_{t-k:t-1}$, respectively.
For Gaussian (i.e., KF and EKF) forecasts $q_t=\sfN(\mu_t,\Sigma_t)$ and $q_{t,k}=\sfN(\mu_{t,k},\Sigma_{t,k})$ in observation dimension $p$, we use the Gaussian KL formula:
\begin{align}
    \KL{q_t}{q_{t,k}}
    =\frac12\left[\operatorname{tr}(\Sigma_{t,k}^{-1}\Sigma_t)-p
    +\log\frac{\det\Sigma_{t,k}}{\det\Sigma_t}
    +(\mu_{t,k}-\mu_t)^\T\Sigma_{t,k}^{-1}(\mu_{t,k}-\mu_t)\right].
    \label{eq:appendix:gaussian_filter_kl}
\end{align}
For PF forecasts, we instead utilize a weighted predictive mixture:
\begin{align}
    q_{t,k}(o)&=\sum_{m=1}^M w_{k,m}\varphi_d(o;c_{k,m},C),\qquad \sum_{m=1}^{M} w_{k,m}=1,\nonumber\\
    \widehat{\mathrm{KL}}_L(q_t\,\|\,q_{t,k})
    &=\frac1L\sum_{\ell=1}^L\log\frac{q_t(X_\ell)}{q_{t,k}(X_\ell)},
    \qquad X_\ell\overset{\mathrm{i.i.d.}}{\sim}q_t.
    \label{eq:appendix:mixture_kl_mc}
\end{align}
Here $\varphi_d(\cdot;\mu,\Sigma)$ is a $d$-dimensional Gaussian density, $w_{k,m}$ is the normalized particle weight, $c_{k,m}$ is the predicted observation from particle $m$, and $C$ is the noise covariance within each component.
In all cases, $C$ contains observation noise and, in the pendulum and Dubins cases, 
process noise at the final prediction transition.
Additionally, the particle count $M$ controls the particle approximation, while $L$ controls Monte Carlo integration of the KL between the resulting forecasts.

\paragraph{Action forecasts.}
For each fitted model, we compare the last-$k$ action forecast with its last-$30$ forecast at the same target time, using the KL risk defined in \eqref{eq:action_kl}.

Using the normalized action laws and mixture weights defined in \Cref{sec:appendix:experiments:action_model}, we compute the pursuer marginal for encoded context $h$ by averaging over the predicted evader action:
\begin{align}
    \bar q_p^h(v)
    =\sum_{a\in\calA}\alpha_a^h q_{p\mid e}^h(v\mid a)
    +\alpha_c^h\int_{-1}^1 f_e^h(u)q_{p\mid e}^h(v\mid u)\,\rmd u,
    \label{eq:appendix:action_marginal_density}
\end{align}
where we sum the atom contributions exactly and evaluate the integral by Gauss--Legendre quadrature, with $128$ nodes per spline input bin (eight bins).
For each role, we estimate KL from the last-$30$ marginal to the last-$k$ marginal, $\KL{q^{h_{30}}}{q^{h_{k}}}$, using \eqref{eq:appendix:mixture_kl_mc} with $L=512$ draws from the last-$30$ laws.
Additionally, we verify the model's sensitivity to quadrature node count by increasing the number of nodes from $64$ to $128$, which changes the mean KL by at most $4.93\times 10^{-6}$ nats over 32 validation pairs per model.

\subsection{Observation Prediction Experiments}
\label{sec:appendix:experiments:observation_prediction}

\subsubsection{Simulation Details and Visualizations}
\label{sec:appendix:experiments:oscillator_radial}
\label{sec:appendix:experiments:example_trajectories}
\label{sec:appendix:experiments:nonlinear}

\begin{figure}[!bht]
    \centering
    \includegraphics[width=0.87\linewidth]{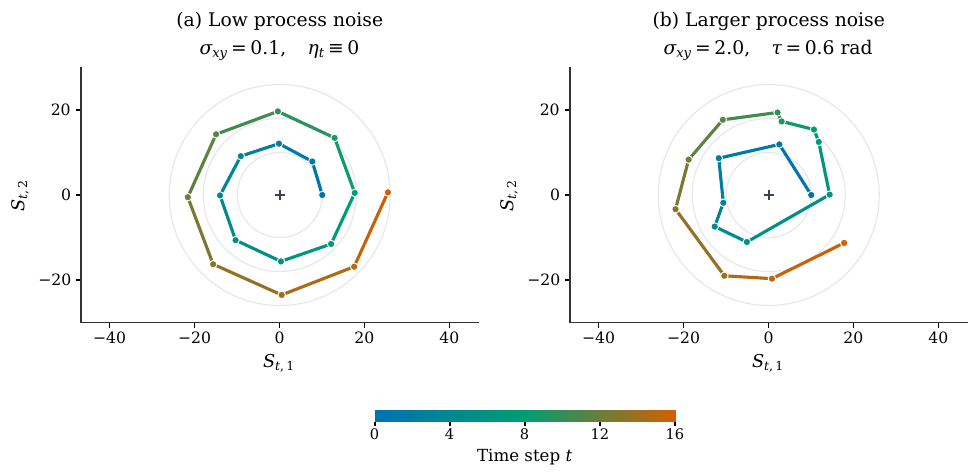}
    \caption{\textbf{Radial-particle dynamics.} Trajectories with varying noise: (a) $\sigma_{xy}=0.1$ and $\eta_t\equiv0$; (b) $\sigma_{xy}=2.0$ and $\eta_t\sim\sfN(0,\tau^2)$ with $\tau=0.6\,\mathrm{rad}$. Both paths share the initial state and standardized noise draws. Colors indicate time ($t=0,\ldots,16$).
    }
    \label{fig:appendix:radial_dynamics}
\end{figure}

\begin{figure}[!bp]
    \centering
    \includegraphics[width=.87\linewidth]{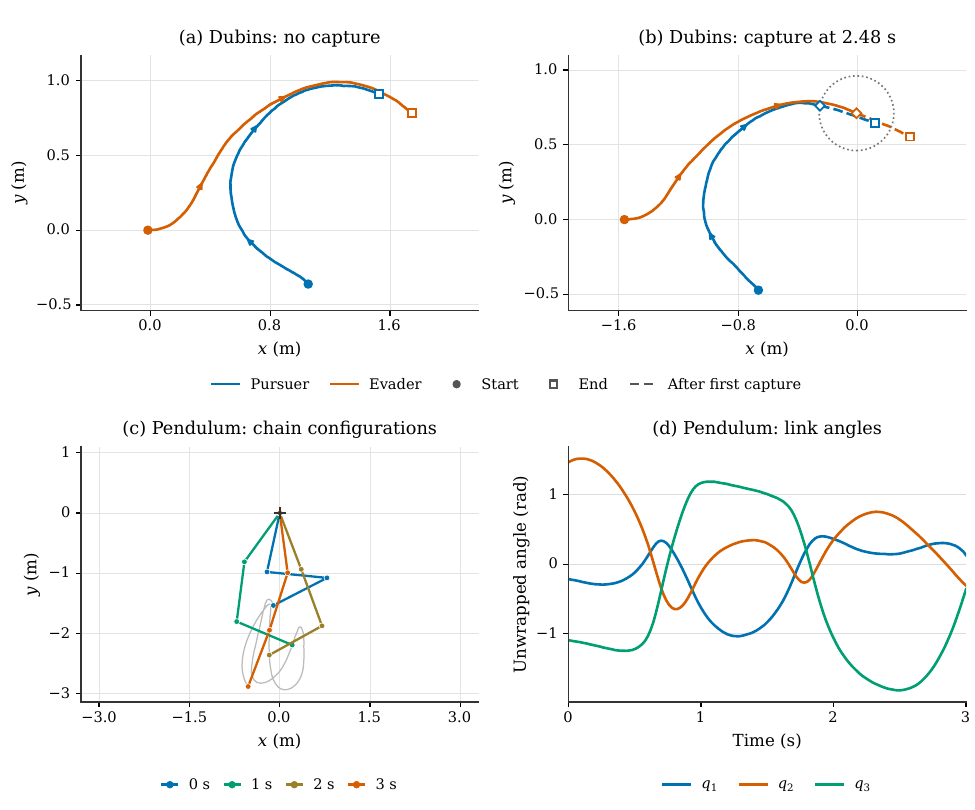}
    \caption{\textbf{Example non-linear trajectories.}
    (a,b) Dubins encounters without and with capture.
    Circles and squares mark initial and final states; diamonds mark first capture, the dotted circle shows the $0.25\,\mathrm{m}$ capture radius, and dashed curves continue after capture.
    (c) Three-link pendulum configurations at $0,1,2,3\,\mathrm{s}$, with the distal-mass path in gray.
    (d) Corresponding unwrapped absolute link angles.}
    \label{fig:appendix:nonlinear_trajectory_examples}
\end{figure}

\Cref{fig:appendix:radial_dynamics,fig:appendix:nonlinear_trajectory_examples} illustrate the radial-particle dynamics as well as some example trajectories of the Dubins pursuit--evasion and three-link pendulum systems defined in \Cref{sec:experiments}.
We note that in the radial-particle case, since the process and observation noise are isotropic, compensating for the known $45^\circ$ rotation provides an exact change of coordinates that preserves KL behavior.

\FloatBarrier

\subsubsection{All-Trajectory Results}
\label{sec:appendix:experiments:nonlinear_observation_pred_mean}

\begin{figure}[!htbp]
    \centering
    \includegraphics[width=.9\linewidth]{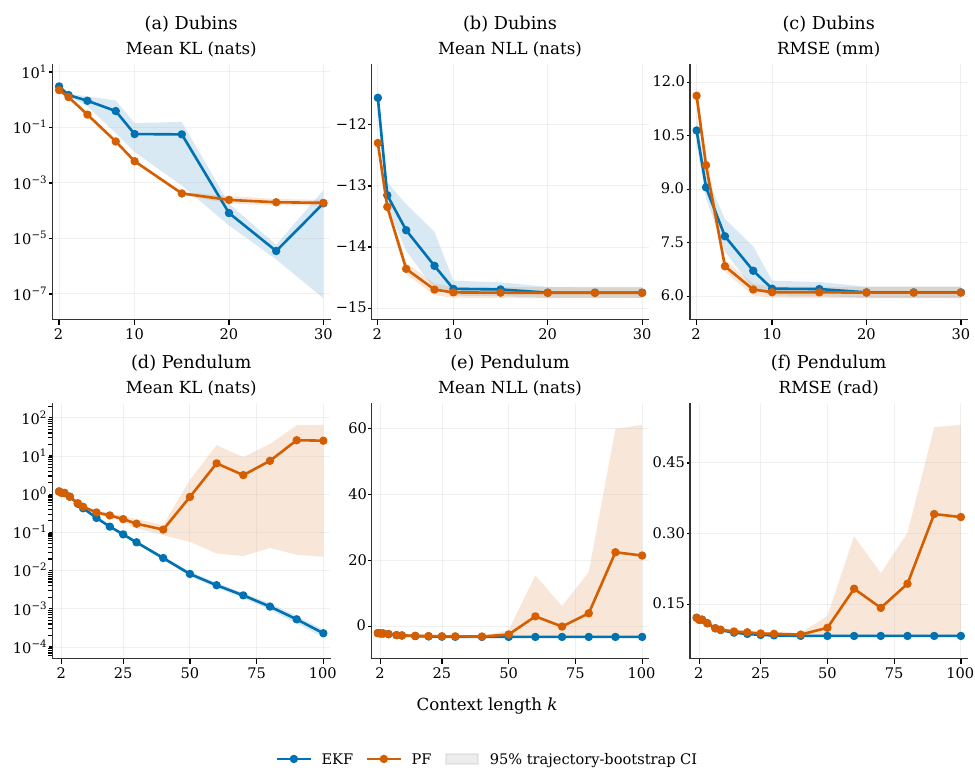}
    \caption{\textbf{All-trajectory observation-prediction results.} Arithmetic-mean KL and NLL and pooled RMSE for Dubins (top) and pendulum (bottom), using the same trajectories, targets, and full-history references as \Cref{fig:nonlinear_observation_prediction}. Shading shows pointwise $95\%$ intervals from $2{,}000$ whole-trajectory bootstrap resamples.}
    \label{fig:appendix:nonlinear_all_trajectory}
\end{figure}

In \Cref{fig:appendix:nonlinear_all_trajectory}, we show the arithmetic-mean metrics for the Dubins and pendulum problems explored in \Cref{sec:experiments:nonlinear}. We observe significantly higher evaluation metrics in the pendulum case at larger context lengths $k$, which stem from a few trajectories with PF filter failures, leading to large finite prediction errors.

\subsubsection{PF Finite Particle Plateau}
\label{sec:appendix:experiments:particle_floor}

\begin{figure}[!htbp]
    \centering
    \includegraphics[width=\linewidth]{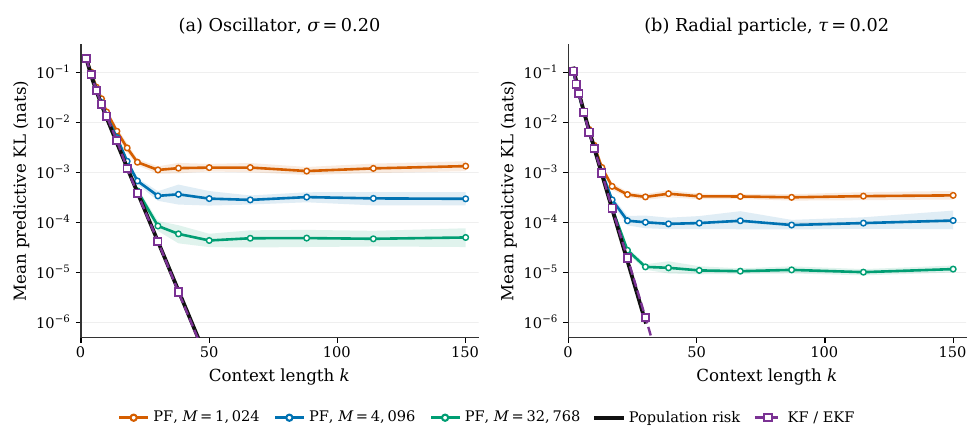}
    \caption{\textbf{Finite-particle PF plateaus.} Mean KL between independently run full-history and last-$k$ PF forecasts at the same particle count $M$ for (a) the oscillator and (b) the radial particle. Black curves show population risk, exact in (a) and numerically estimated in (b). Purple curves compare KF (a) and EKF (b) forecasts with their own full-history forecasts. PF results average three repeats per history and $256$ histories. Shading shows pointwise $95\%$ intervals from $2{,}000$ whole-history bootstrap resamples, preserving forecast pairing.
    }
    \label{fig:appendix:pf_plateau}
\end{figure}

In \Cref{fig:appendix:pf_plateau}, we demonstrate that independently initialized PFs can produce different finite mixtures given identical observation histories.
Here, increasing particle count improves but does not eliminate the PF particle approximation error.

\FloatBarrier

\subsection{Action Prediction and Closed-Loop Evaluation}
\label{sec:appendix:experiments:action_prediction}

\subsubsection{Expert Sensitivity}
\label{sec:appendix:experiments:expert_sensitivity}

We sample $8{,}000$ state--time pairs and evaluate the unsmoothed expert control as well as the heading-averaged expert's sensitivity to Gaussian state perturbations using the RMSE between the expert commands at unperturbed states and those at $32$ independently perturbed states. \Cref{tab:appendix:expert_sensitivity} reports the resulting controller sensitivity to position and heading state perturbations.

\begin{table}[!htbp]
    \centering
    \small
    \begin{tabular}{@{}rrrr@{}}
    \toprule
    Position SD (mm) & Heading SD (deg) & Original expert & Heading-averaged expert \\
    \midrule
    $.9$ & $0$ & $.4961$ & $.0553$ \\
    $0$ & $.036$ & $.1795$ & $.0090$ \\
    $.9$ & $.036$ & $.5049$ & $.0557$ \\
    \bottomrule
    \end{tabular}
    \caption{Expert sensitivity on a fixed original-expert state cohort. Each state's perturbations are applied independently to the corresponding state coordinates. Joint action RMSE (rad/s) averages squared errors equally over perturbations, both actions, cases, and encounters before taking the square root.}
    \label{tab:appendix:expert_sensitivity}
\end{table}

\FloatBarrier

\subsubsection{Non-Smoothed Expert Results}
\label{sec:appendix:experiments:non_smoothed}

\begin{figure}[!htbp]
    \centering
    \includegraphics[width=0.9\linewidth]{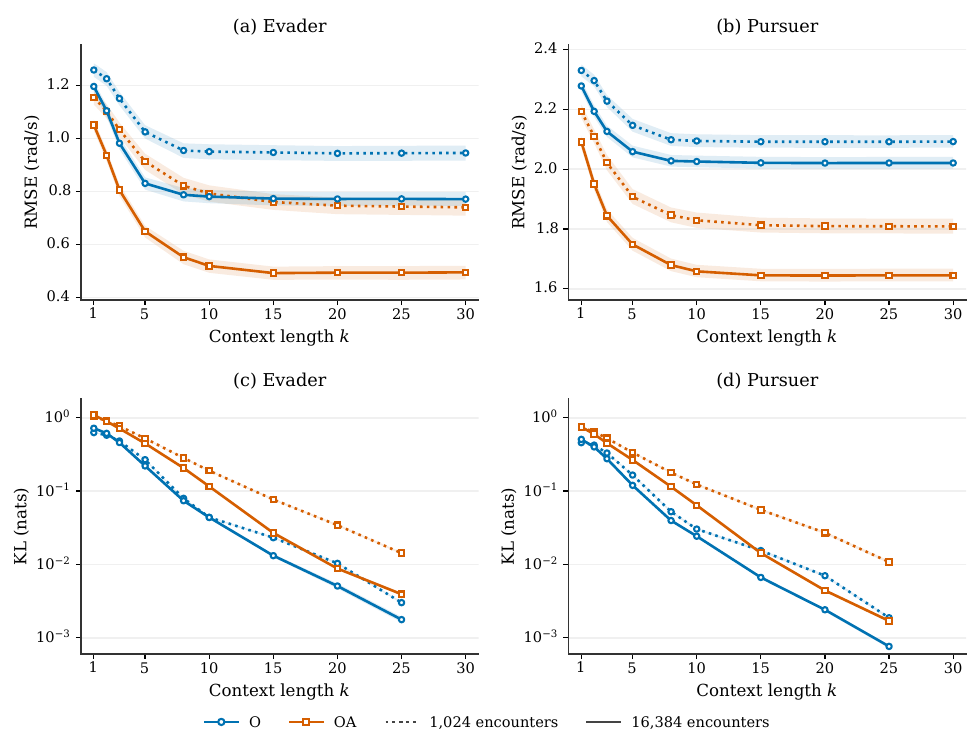}
    \caption{\textbf{Non-smoothed expert: action prediction and context sensitivity.} Top: marginal-mean action RMSE. Bottom: marginal KL relative to each trained model's $k=30$ predictor, integrating out predicted evader action for the pursuer. O uses observations; OA also uses previous executed actions. Dotted and solid curves use $1{,}024$ and $16{,}384$ training initializations. Shading shows pointwise $95\%$ encounter-bootstrap intervals over $1{,}024$ shared test encounters for one fitted seed. Context length and RMSE use linear axes; KL uses a logarithmic axis. The exact-zero $k=30$ KL endpoints are omitted.}
    \label{fig:appendix:non_smoothed_action_prediction}
    \medskip
    \includegraphics[width=0.9\linewidth]{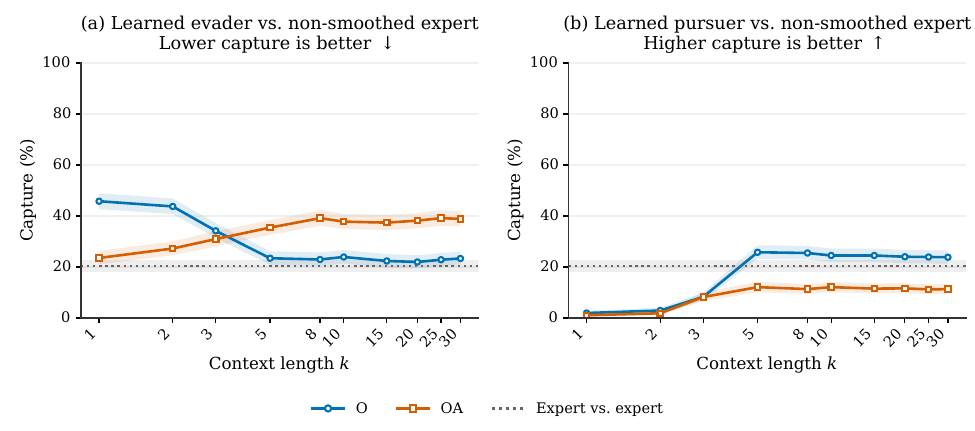}
    \caption{\textbf{Non-smoothed expert: behavior cloning closed-loop capture.} Learned evader (left) or pursuer (right), trained on $16{,}384$ initializations, against the non-smoothed full-state expert. Shading shows pointwise $95\%$ intervals from encounter-bootstrap resampling of $1{,}024$ paired test encounters. The dotted line and gray band show the expert vs.\ expert reference.}
    \label{fig:appendix:non_smoothed_action_capture}
\end{figure}

In addition to the smoothed action expert case shown in \Cref{sec:experiments:action}, we employ similar prediction models to learn the original, non-smoothed expert control using endpoint atoms and a continuous spline to represent the corresponding action distributions. In \Cref{fig:appendix:non_smoothed_action_prediction,fig:appendix:non_smoothed_action_capture}, we show the RMSE and KL of the models trained on the non-smoothed expert and the resulting closed-loop performance, respectively.
Compared with the smoothed results in \Cref{sec:experiments:action}, the non-smoothed results show higher RMSE and similar KL decay with context length. In closed-loop behavior cloning, we see that action conditioning benefits evasion only at short context lengths in both cases, while improving pursuer capture only in the smoothed case.

\FloatBarrier

\end{document}